\pdfoutput=1

\documentclass[10pt,twocolumn,letterpaper]{article}

\usepackage[pagenumbers]{cvpr}

\usepackage{microtype}

\makeatletter
\renewcommand{\paragraph}{\@startsection{paragraph}{4}{\z@}%
  {-4pt plus -1pt minus -1pt}{-0.25em}%
  {\normalfont\normalsize\bfseries}}
\makeatother

\usepackage{xspace}
\newcommand{\dataset}{SPINventory\xspace}
 \usepackage{multirow}   %
\usepackage{makecell}   %
\usepackage{array}      %
\usepackage{tabularx}   %
\usepackage{colortbl}   %
\usepackage{stfloats}  %
\usepackage{float}  %
\usepackage{needspace}  %
\usepackage{placeins}  %
\usepackage{pifont}
\usepackage{xcolor}
\usepackage{algorithm}      %
\usepackage{algpseudocode}
\usepackage{longtable}

\newcommand{\cmark}{\textcolor{green!60!black}{\ding{51}}}
\newcommand{\xmark}{\textcolor{red}{\ding{55}}}
\definecolor{cvprblue}{rgb}{0.21,0.49,0.74}
\usepackage[pagebackref,breaklinks,colorlinks,allcolors=cvprblue]{hyperref}

\title{\dataset: A Dataset for Subpart Instance Segmentation}

\expandafter\ifx\csname iflatexml\endcsname\relax
  \expandafter\newif\csname iflatexml\endcsname
\fi
\iflatexml
\author{Zhuoheng Li\\University of Colorado Boulder \and Danna Gurari\\University of Colorado Boulder}
\else
\author{%
Zhuoheng Li \quad Danna Gurari\\[4pt]
{\normalsize University of Colorado Boulder}
}
\fi

\begin{document}
\maketitle
\raggedbottom
\begin{abstract}
Subpart instance segmentation entails recognizing and segmenting every instance belonging to predefined subpart categories within an object.  We introduce \dataset, the first dataset with exhaustive subpart instance segmentation annotations for natural images. It contains 111,468 instances across 9,170 images and 171 subpart categories. We first characterize \dataset and then benchmark 26 models representing four model families on it: open-vocabulary instance segmentation, object decomposition, interactive segmentation, and segmentation-free instance recognition models.  Our results reveal that existing models struggle to distinguish individual subpart instances, even when provided with ground-truth category labels or spatial cues.
\iftoggle{cvprfinal}{\dataset is available at \href{https://andy-lzh.github.io/spinventory/}{\nolinkurl{andy-lzh.github.io/spinventory}}.}{We will publicly share \dataset to facilitate community progress.}
\end{abstract}

\section{Introduction}\label{sec:intro}
Objects often contain \textit{multiple instances of the same subpart}, such as a bicycle's two wheels each having their own tire, rim, and hub. Identifying these individual instances could enable richer understanding of objects and support a wide range of applications, from precise image editing and robotic manipulation to interactive visual exploration and editing.  

Yet publicly-available datasets advancing subpart segmentation in natural images are limited in their support for distinguishing instances. For example, SPIN~\cite{myers2024spin} groups multiple instances of the same subpart category into one mask as \emph{semantic} segmentations. Two other datasets, ADE20K~\cite{zhou2019semantic} and PartImageNet++ (PIN++)~\cite{li2024partimagenetpp}, lack exhaustive annotation of every instance of each subpart category.  This limits model training by reducing the number and diversity of annotated examples, while potentially teaching models to overlook valid instances missing from the ground truth.  It can also undermine evaluation, since correctly predicted but unannotated instances may be penalized as false positives.

\begin{figure}[t!]
    \centering
    \includegraphics[width=0.95\linewidth]{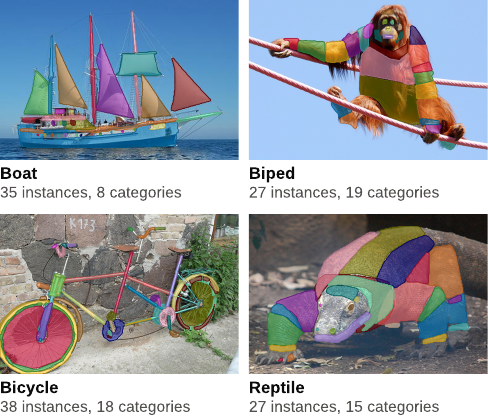}
   \caption{Examples of subpart instances in \dataset{}.}
   \label{fig:dataset-examples}
\end{figure}

To address these gaps, we introduce the \textit{first dataset with exhaustive subpart instance segmentations for predefined categories} in natural images. It extends SPIN~\cite{myers2024spin} by refining its semantic masks into instance segmentations using a three-stage pipeline that combines automatic instance proposals, human verification, and manual correction. The resulting dataset contains 111,468 subpart instance segmentations across 9,170 images, spanning 171 subpart categories within 10 object categories. We call this dataset \textbf{\dataset}, reflecting its role as a \textbf{S}ub\textbf{P}art \textbf{IN}stance In\textbf{ventory}. Examples of annotated images are shown in Figure~\ref{fig:dataset-examples}. 

We next provide the \textit{first large-scale quantitative evaluation for subpart instance segmentation}, benchmarking 26 models across four families---open-vocabulary instance segmentation, object decomposition, interactive segmentation, and segmentation-free instance recognition---to assess both instance segmentation performance and the underlying capabilities needed to perform the task.  While all models perform poorly, we find that fine-tuning on \dataset{} improves performance, with most gains achieved using relatively little training data. Our analysis also reveals that smaller and thinner subparts are particularly challenging, models struggle even when tasked only with counting and pointing to subpart instances, and spatial guidance via accurate bounding boxes offers a promising direction for achieving good subpart instance segmentations. 

We expect our dataset and benchmarking to inspire more scalable subpart instance annotation methods, data-efficient training strategies, and architectures that better recognize, count, and locate subpart instances. Success in these directions could benefit applications requiring understanding and interacting with individual object components, including robotics, assistive technologies, and equipment inspection and repair.  Such advances could also enable image retrieval, image editing, visual question answering, and augmented reality to operate at finer-grained levels.  %
\section{Related work}\label{sec:related}

\paragraph{Image datasets with object decompositions.}\label{sec:related_datasets}
Numerous datasets decompose objects into their constituent parts, with most focusing on a single level of decomposition to parts~\cite{chen2014detect,he2022partimagenet,jia2020fashionpedia,ramanathan2023paco}. A few extend to deeper layers of the hierarchy by locating subparts (i.e., parts of parts) and beyond. Some provide segmentations \emph{without semantic labels}, including the pioneering Berkeley dataset~\cite{martin2001database} and the large-scale SA-1B dataset~\cite{kirillov2023segment}.  Our work instead targets the more challenging task of providing segmentations \emph{with category labels}, making it most closely related to SPIN~\cite{myers2024spin}, ADE20k~\cite{zhou2019semantic}, and PartImageNet++~\cite{li2024partimagenetpp}.  Our work complements these datasets by being the first to systematically annotate every instance of each predefined subpart category, supporting more reliable model training and quantitative evaluation.

\paragraph{Models for analyzing subpart instances.}\label{sec:related_models}
Mirroring the limitations of existing datasets, no computer vision models have been quantitatively evaluated at scale for subpart instance segmentation.  To assess the capabilities and limitations of existing approaches on our new benchmark, we evaluate \emph{four categories of models} that offer complementary capabilities relevant to this task.  None directly support subpart instance segmentation as is, requiring task-specific adaptations for evaluation.  The first category, \textit{open-vocabulary instance segmentation models}~\cite{sun2023going,li2024partglee,miao2025langhops,carion2025sam,lai2024lisa,li2025sam3i,yuan2026instructsam,zhang2026setcon}, accepts natural language prompts specifying arbitrary categories (e.g., names, descriptions, or instructions).  We provide ground truth category labels as prompts. The second category is \textit{object decomposition models}, which segment objects and their parts, allowing pixel to belong to two semantic categories across object hierarchy levels. We apply repeated inference passes to extend their predictions to the deeper subpart level. The third category, \textit{interactive segmentation models}~\cite{kirillov2023segment,ravi2024sam,ke2023segment}, use spatial prompts rather than semantic labels to guide what it segments.  We provide visual cues derived from the ground truth subpart masks (i.e., centroids and bounding boxes) to assess how well these models can recover accurate segmentations from incomplete spatial cues. Finally, we evaluate \textit{segmentation-free models} that instead predict the number of subpart instances (i.e., counting)~\cite{bai2025qwen3vltechnicalreport} and identify every subpart instance with a point~\cite{deitke2025molmo,clark2026molmo2,clark2026molmopoint}.  Experimental results reveal all models from the four categories perform poorly at the subpart instance level, underscoring that \dataset offers a challenging problem for the research community. %
\section{\dataset{} Dataset}\label{sec:dataset}
We now introduce \dataset{}, the first dataset providing exhaustive annotations of the instances for predefined subpart categories in natural images.

\subsection{Dataset creation}\label{sec:dataset_construction}

\paragraph{Data source.}
We build on the publicly available SPIN~\cite{myers2024spin} dataset, which provides semantic segmentations for subparts. The annotations are for the ImageNet~\cite{deng2009imagenet} images, and extend the part segmentation dataset PartImageNet~\cite{he2022partimagenet}. We use 9,170 images containing 82,090 semantic masks across 171 subpart categories.\footnote{We excluded the Quadruped object category due to consistently low-quality annotations as well as seven subpart categories due to particularly onerous annotation demands (e.g., Biped-Head-Teeth).}

\begin{figure*}[t]
    \centering
    \includegraphics[width=\textwidth]{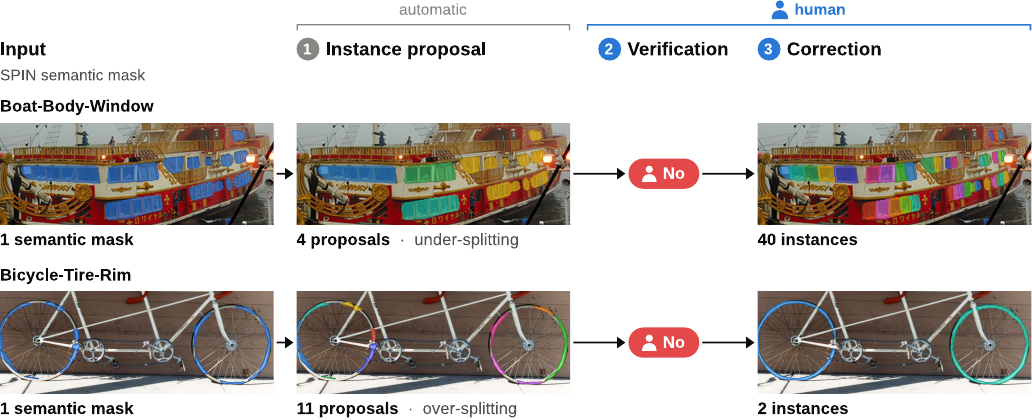}
    \caption{\textbf{From semantic masks to subpart instances.} Reviewers reject under- and over-split proposals, which are then corrected.}
    \label{fig:pipeline_examples}
\end{figure*}

\paragraph{Annotation pipeline.}
We developed an annotation pipeline to refine SPIN's \textit{semantic} segmentations into \textit{instance} segmentations, by differentiating instances of the same subpart category as needed.  It consists of three sequential stages, exemplified in Figure~\ref{fig:pipeline_examples}: automatic proposal of subpart instances, human verification, and human correction.

\emph{Stage 1: (Automatic) Instance proposal.}
We automatically generate candidate instance segmentations by either retaining semantic masks as single instances or splitting them into multiple instances, reducing manual annotation effort to verifying and correcting proposed instances as needed.  For 60 subpart categories identified as typically occurring once per object (e.g., a biped's nose), we bypass automatic analysis and retain their semantic masks as single-instance proposals, given ImageNet's restriction to one prominent object per image.  Consequently, 52,755 semantic masks go through automated analysis, while 29,335 are retained directly as single-instance proposals.

Our key idea for automatically generating candidate instance masks from semantic segmentations is that disconnected regions \emph{far apart} are likely to represent distinct physical instances (e.g., separate tires of a car), while disconnected regions \textit{near one another} likely belong to the same instance (e.g., parts of a tire separated by an occluding object). We implement a two-step approach to capture this idea, by first separating disconnected regions into candidate instances followed by merging those close together.  For the first step, we use connected-component analysis~\cite{Rosenfeld1970Connectivity} (4-connectivity) to divide each semantic mask into regions whose pixels are linked by an unbroken path.  Each region becomes a candidate instance, except those smaller than 1\% of the largest region which are discarded as annotation artifacts.  For the second step, we use DBSCAN~\cite{Ester1996DBSCAN} to group nearby regions based on the proximity of their centers, clustering regions with centroids having radius $\epsilon=\max(\sqrt{A_{\max}},10)$ pixels, where $A_{\max}$ denotes the area of the largest region. 

\emph{Stage 2: (Human) Verification.}
We next checked the quality of all generated instance proposals with human verification, checking that every subpart instance is correctly identified and segmented. This required satisfying two conditions: (1) each instance is represented by exactly one mask, and (2) each mask accurately covers the pixels belonging to that instance. Potential errors included \emph{under-splitting}, where multiple instances are grouped into one mask; \emph{over-splitting}, where one instance is divided into multiple masks; and \textit{inaccurate mask boundaries}. 

We developed an annotation interface that presents the original image next to a variant where the proposed instance masks are overlaid, each highlighted with a distinct color and bounding box. For each image--category pair, annotators answered a single yes/no question: \emph{Do the overlays correctly mark all the [subpart] instances on the [part] of the [object]?} Instructions illustrated both straightforward and challenging cases, including that partially visible instances must be annotated (e.g., a bicycle wheel mostly out of the image), and disconnected regions belonging to the same instance should be grouped together (e.g., a monkey's arm split in two by an occluding tree).  Proposals that passed verification were accepted into the dataset unchanged.

\emph{Stage 3: (Human) Correction.}
We finally manually corrected proposals that failed the verification stage.  Corrections addressed two types of errors: \emph{instance identification errors}, where masks incorrectly combine multiple instances or divide one instance into several, and \emph{mask delineation errors}, where masks omit pixels belonging to an instance or include pixels not belonging to the instance. 

To support these corrections, we used CVAT~\cite{cvat}, an open-source annotation tool that enables annotators to split, merge, and redraw masks.  We hosted CVAT on an AWS EC2 instance, created an account for each annotator, and set up the interface to show the images with the automatic proposals generated in Stage 1.  Annotators received written instructions and video tutorials demonstrating how to correct each type of error. For example, they were instructed to split masks covering multiple instances, merge disconnected regions belonging to the same instance (e.g., fragments of an occluded tire), and use brush or polygon tools to complete incomplete masks.  Corrected annotations replaced the rejected proposals. 

\begin{figure}[t]
    \centering
    \includegraphics[width=\linewidth]{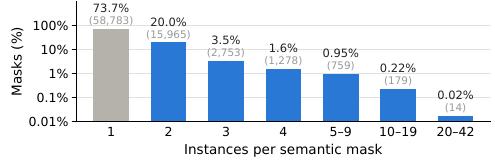}
    \caption{\textbf{Instances per semantic mask in \dataset{}.} Percentage (and number) of instances within the 79,731 semantic masks}
    \label{fig:instance_histogram}
\end{figure}

\paragraph{Annotation collection.}
We applied this annotation pipeline to SPIN~\cite{myers2024spin}. In the \emph{automatic proposal stage}, we generated from SPIN's 82,090 semantic masks 108,602 candidate instance masks, 45,803 of which resulted from splitting semantic masks into multiple instances. During \emph{human verification}, four annotators collectively reviewed all 108,602 candidate instances. They accepted 78,730 (72.5\%) as is, including 28,174 produced by automatic splitting. The remaining 29,872 candidate instances proceeded to \emph{human correction}, where five annotators added 10,244 instances missed due to under-splitting, merged 3,729 instances created by over-splitting, refined the masks of 9,769 instances, and removed 468 candidate instances whose assigned subpart categories were incorrect; additionally, 3,181 instances were removed due to technical issues. This culminated in 111,468 instances in 9,170 images---78,730 accepted in verification and 32,738 from correction---with as many as 42 instances of one subpart category in a single image (Figure~\ref{fig:instance_histogram}).

We supported the collection of high quality human annotations by recruiting crowdworkers from Amazon Mechanical Turk who had at least a 95\% approval rating on prior tasks, a history of successfully completing similar segmentation tasks with our team, and a perfect score on a stage-specific qualification test with 10 examples spanning straightforward and challenging cases. During annotation collection, we released tasks in batches of one subpart category at a time to reduce cognitive load, randomly audited submitted work, and provided targeted feedback when recurring errors were identified. We also held regular drop-in office hours throughout the process to answer annotators' questions. 

Altogether, human annotators devoted approximately 448 person-hours ($\sim$11 40-hour work weeks) to dataset creation, with 112 hours for verification and 336 for correction. By avoiding manual splitting for the 12,781 correctly split proposals, our automatic stage reduced estimated human effort by approximately 30\%, from 640 to 448 person-hours.\footnote{We estimate the additional 192 hours using an average correction time of 68 seconds per semantic mask.}

\paragraph{Dataset splits.}
We adopted the training, validation, and test splits used for SPIN~\cite{myers2024spin}, which allocate 85\%, 5\%, and 10\% of the images, respectively.  

\subsection{Dataset Analysis}\label{sec:dataset_analysis}
We now characterize \dataset{} and show how it compares to the two publicly-availabe datasets that provide subpart instance segmentations\footnote{We identify subpart instances as third-level segmentation masks (i.e., subparts), treating each unique mask ID as a separate instance.}: PIN++~\cite{li2024partimagenetpp} and ADE20K~\cite{zhou2019semantic}. 

We report three \textbf{global statistics} for each dataset in Table~\ref{tab:dataset_characterization}: the number of images, subpart categories, and subpart instances.  While \dataset{} contains only slightly more images than PIN++ and approximately twice as many as in ADE20K, it contains substantially more subpart instances: 6.5 times as many as in PIN++ and 3.4 times as many as ADE20K.  This differences is even greater on the 3,604 images shared by \dataset{} and PIN++~\cite{li2024partimagenetpp}, where \dataset contains approximately 257 times as many instances (47,808 versus 186), largely because PIN++ lacks subpart annotations for 60 of the shared PartImageNet~\cite{he2022partimagenet} part categories. Even on the 107 shared images where PIN++ annotates subparts, \dataset{} contains 8.8 times as many instances (1,643 versus 186). Altogether, we attribute such differences in part to \dataset{} being the first to provide exhaustive subpart category coverage, systematically annotating every instance of each subpart category.

\begin{table}[h!]
\captionsetup{font=footnotesize,justification=raggedright,singlelinecheck=false}
\caption{Global characteristics of three datasets' subpart instances.}\label{tab:dataset_characterization}
\centering
\footnotesize
\begingroup
\setlength{\tabcolsep}{1.8pt}
\renewcommand{\arraystretch}{1.20}
\begin{tabular*}{\columnwidth}{@{\extracolsep{\fill}}lrrrc@{}}
\toprule
\textbf{Dataset} &
\textbf{\# Instances} &
\textbf{\# Images} &
\textbf{\# Categories} &
\textbf{Exhaustive} \\
\midrule
PIN++~\cite{li2024partimagenetpp} & 17,160 & 8,326 & 111 & \xmark \\
ADE20K~\cite{zhou2019semantic} & 32,963 & 4,442 & 480 & \xmark \\
\addlinespace[2pt]
\textbf{\dataset{}} & \textbf{111,468} & 9,170 & 171 & \cmark \\
\bottomrule
\end{tabular*}
\endgroup
\end{table}
 
\begin{figure}[t]
    \centering
    \begin{minipage}[t]{\columnwidth}
        \centering
        \includegraphics[width=\linewidth]{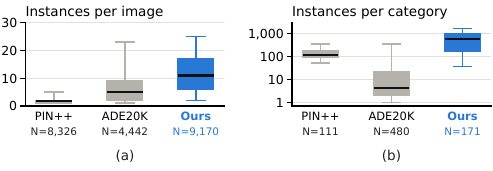}
        \caption{\textbf{Subpart instance counts.}}
        \label{fig:subpart_counts}
    \end{minipage}\hfill
    \begin{minipage}[t]{\columnwidth}
        \centering
        \includegraphics[width=\linewidth]{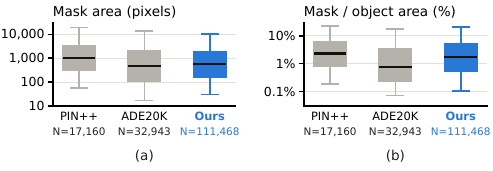}
        \caption{\textbf{Size of subpart instances.}}
        \label{fig:subpart_scale_comparison}
    \end{minipage}
\end{figure}

We next compare \textbf{subpart instance counts per image} across the three datasets; a boxplot showing aggregate statistics are provided in Figure~\ref{fig:subpart_counts}(a).  On average (i.e., mean), \dataset{} contains 12.2 subpart instances per image, compared to 2.1 for PIN++ and 7.4 for ADE20K---approximately 5.8 and 1.6 times as many, respectively.  \dataset also exhibits greater variability, with an interquartile range (25th--75th percentiles) that is 1.6 and 11 times wider than those of ADE20K and PIN++, respectively (6--17 versus 2--9 ADE20K and 1--2 instances). We attribute this variability in part to differences across subpart categories, with an average of two eyes per biped compared to seven windows per boat.\footnote{Means for all 171 subpart categories are in the supplementary materials.} Another contributing factor is the proportion of parts that have subparts annotated: 83.8\% of parts in \dataset{} have at least one subpart compared to only 11.7\% in ADE20K~\cite{zhou2019semantic} and 3.6\% in PIN++~\cite{li2024partimagenetpp}.  Together, these findings highlight how \dataset{} can facilitate developing models to recognize substantially more subpart instances per image, across a broader range of instance counts. 

We also examine the \textbf{number of instances per subpart category}; box plots are provided in Figure~\ref{fig:subpart_counts}(b). On average, \dataset{} contains more instances per subpart category, with a mean of 651.9 compared to 68.7 for ADE20K and 154.6 for PIN++. More importantly, 75\% of subpart categories in \dataset contain at least 173 instances, compared to only 93 for PIN++ and 2 for ADE20K, demonstrating \dataset{} provides substantially greater representation even for less frequently annotated categories. These findings highlight how \dataset{} supports training and evaluating models with more examples per subpart category, an important foundation for improving model performance.

We finally analyze the \textbf{size of subpart instances}, measured as their absolute pixel area and relative area within their parent objects. Results are shown in Figures~\ref{fig:subpart_scale_comparison}(a) and (b), respectively. We find similarly small instances across all three datasets, with median absolute areas ranging from 459 to 971 pixels, median relative areas occupying 0.77\% to 2.34\% of the parent objects, and similar interquartile ranges for both measures.  Consequently, \dataset{} complements existing datasets by providing substantially more training and evaluation of similarly sized subparts---6.5 and 3.4 times as many as PIN++~\cite{li2024partimagenetpp} and ADE20K~\cite{zhou2019semantic}, respectively.

 \Needspace{6\baselineskip}
\section{Benchmarking}\label{sec:benchmarking_results}
We now describe our evaluation of 26 models.

\subsection{Open-vocabulary instance segmentation}\label{sec:exp_ovl}
We first evaluate models that locate and segment every instance of a specified subpart category in an image, including recognizing when none are present. 

\paragraph{Models.} 
We evaluate 11 zero-shot methods.  Ten are open-weight, with three SAM3-based models accepting \emph{noun-phrases}  (e.g., ``arm'' or ``biped arm'')~\cite{carion2025sam,meta_sam31,li2025sam3i} and seven open-weight models accepting \emph{instructions} (e.g., ``Segment every beak of the bird's head in this image'')~\cite{bai2025qwen3vltechnicalreport,yuan2026instructsam,zhang2026setcon,sa2va,zhou2026samtok,rasheed2024glamm,lai2024lisa}. We also evaluate OpenAI's proprietary GPT-6 Astra~\cite{openai2026gpt6astra}, which accepts instructions.  While the open-weight models are queried on all 171 subpart categories, whether present or absent, Astra is evaluated only on categories known to be present due to its high API cost.

\paragraph{Evaluation metrics.} 
We use three complementary metrics to assess prediction quality: \emph{mAP}~\cite{lin2014microsoft} and \emph{F1} evaluate instance segmentation performance while \emph{gIoU}~\cite{Rezatofighi_2018_CVPR} evaluates semantic segmentation performance.  Together, they distinguish failures to locate subparts from failures to separate individual instances. We also measure inference speed to assess computational efficiency and so practical applicability.

\paragraph{Open-weight model results.}
Results are shown in Table~\ref{tab:exp_open_vocab}. While all models perform poorly, \emph{specialized segmentation models offer advantages compared to general-purpose models}. Specifically, SAM3-based models using simple noun-phrase prompts consistently produce higher quality segmentation results than models relying on more elaborate instructions, while also requiring less inference time. We also find that \emph{improving subpart localization remains a fundamental challenge}, with even the top-performing SAM3-based models achieving only approximately 55\% gIoU, despite this metric evaluating semantic segmentation without requiring instance separation.

\paragraph{Proprietary results.}
To fairly compare OpenAI's proprietary GPT-6 Astra~\cite{openai2026gpt6astra} with the open-weight models, we evaluate their performance on the same subset of image--instance pairs where the target category is known to be present.  Astra achieves comparable instance segmentation performance to the leading open-weight model, SAM3~\cite{carion2025sam}, with F1 scores of 32.1\% and 32.8\%, respectively, and mAP scores of 12.8\% and 11.3\%, respectively.  Yet, Astra nearly doubles semantic segmentation performance (37.0\% versus 19.1\% gIoU).\footnote{This advantage comes at a substantial computational cost: it is 200 times slower, requiring $\sim$30 seconds per query compared to 0.15 for SAM3.} Altogether, these findings reveal a persistent gap across open-weight and proprietary models: advances in semantic segmentation have not been matched by comparable progress on the more challenging task of distinguishing individual subpart instances.

\begin{table}[t]
  \caption{Open-vocabulary subpart instance segmentation on the \dataset{} test split. s/pair: seconds per image--subpart pair. }\label{tab:exp_open_vocab}
  \centering
  \begingroup
  \footnotesize
  \setlength{\tabcolsep}{2pt}
  \renewcommand{\arraystretch}{1.10}
  \begin{tabular*}{\columnwidth}{@{\extracolsep{\fill}}lrrrr@{}}
    \toprule
    Method & mAP (\%) $\uparrow$ & F1 (\%) $\uparrow$ & gIoU (\%) $\uparrow$ & s/pair $\downarrow$ \\
    \midrule
    \multicolumn{5}{@{}l}{\textcolor{black!65}{\emph{Noun-phrase prompts}}} \\
    SAM3~\cite{carion2025sam} & 9.0 & 29.6 & 54.9 & 0.12 \\
    SAM3.1~\cite{meta_sam31} & 8.5 & 28.6 & 55.7 & 0.12 \\
    SAM3-I~\cite{li2025sam3i} & 9.1 & 29.3 & 55.5 & 0.12 \\
    \midrule
    \multicolumn{5}{@{}l}{\textcolor{black!65}{\emph{Instruction-following prompts}}} \\
    Qwen3-VL$\rightarrow$SAM3~\cite{bai2025qwen3vltechnicalreport} & 7.7 & 26.3 & 52.7 & 0.15 \\
    InstructSAM~\cite{yuan2026instructsam} & 3.1 & 8.7 & 43.2 & 0.45 \\
    SetCon~\cite{zhang2026setcon} & 2.9 & 10.7 & 21.5 & 1.59 \\
    Sa2VA~\cite{sa2va} & 1.1 & 6.0 & 11.1 & 0.77 \\
    SAMTok~\cite{zhou2026samtok} & 1.4 & 8.5 & 19.8 & 1.30 \\
    GLaMM~\cite{rasheed2024glamm} & 1.2 & 5.5 & 8.7 & 1.64 \\
    LISA~\cite{lai2024lisa} & 0.3 & 2.3 & 6.5 & 0.81 \\
    \bottomrule
  \end{tabular*}
  \endgroup
\end{table}

\paragraph{Impact of subpart size.}
We next examine how \emph{segmentation performance relates to subpart size}, grouping instances into five ranges of absolute area (i.e., number of mask pixels). Results are shown in Table~\ref{tab:exp_ap_size}(a). Across all models, performance increases with instance size. For example, SAM3~\cite{carion2025sam} achieves 2.3\% mAP on instances smaller than 64 pixels and 18.8\% on instances of at least 4,096 pixels. A similar trend is observed for the fine-tuned model, with SAM3-FT~\cite{carion2025sam} reaching 6.8\% mAP on the smallest instances and 34.1\% on the largest. These findings suggest that small subpart size contributes to poor performance.

\paragraph{Impact of subpart thickness.}
We also examine how \emph{segmentation performance relates to subpart thickness}, measured as the minor-axis length of an equivalent ellipse derived from the instance's second-order moments. Results across five thickness ranges are shown in Table~\ref{tab:exp_ap_size}(b). Performance improves with greater thickness, largely plateauing beyond 32 pixels, suggesting that subpart thinness is also a factor behind poor subpart instance segmentation performance.

\begin{table}[t]
  \caption{Subpart mAP (\%) by instance (a) area and (b) thickness. $^\diamond$Queried only on subparts present in the image.}
  \label{tab:exp_ap_size}
  \centering
  \footnotesize
  \setlength{\tabcolsep}{2.5pt}
  \begin{tabular*}{\columnwidth}{@{\extracolsep{\fill}}lrrrrr@{}}
    \toprule
    Area (px) & $<$$8^2$ & $8^2$\textendash{}$16^2$ & $16^2$\textendash{}$32^2$ & $32^2$\textendash{}$64^2$ & $\geq$$64^2$ \\
    \midrule
    SAM3~\cite{carion2025sam} & 2.3 & 4.6 & 8.6 & 14.0 & 18.8 \\
    PartGLEE~\cite{li2024partglee} & 1.4 & 3.0 & 6.2 & 10.5 & 13.3 \\
    Qwen3-VL$\rightarrow$SAM3~\cite{bai2025qwen3vltechnicalreport,carion2025sam} & 2.4 & 4.1 & 7.9 & 12.9 & 18.3 \\
    GPT-6 Astra$^\diamond$~\cite{openai2026gpt6astra} & 0.7 & 3.5 & 10.2 & 17.9 & 24.7 \\
    \cmidrule{1-6}
    SAM3-FT~\cite{carion2025sam} & 6.8 & 10.3 & 17.1 & 26.3 & 34.1 \\
    PartGLEE-FT~\cite{li2024partglee} & 4.9 & 7.9 & 14.7 & 22.4 & 28.1 \\
    \bottomrule
  \end{tabular*}
  \par\vspace{2pt}
  {\footnotesize (a) Subpart size}
  \par\vspace{9pt}
  \begin{tabular*}{\columnwidth}{@{\extracolsep{\fill}}lrrrrr@{}}
    \toprule
    Thickness (px) & $<$8 & 8\textendash{}16 & 16\textendash{}32 & 32\textendash{}64 & $\geq$64 \\
    \midrule
    SAM3~\cite{carion2025sam} & 2.5 & 7.2 & 11.1 & 17.1 & 17.2 \\
    PartGLEE~\cite{li2024partglee} & 1.9 & 4.9 & 7.6 & 12.1 & 13.4 \\
    Qwen3-VL$\rightarrow$SAM3~\cite{bai2025qwen3vltechnicalreport,carion2025sam} & 2.4 & 6.8 & 9.8 & 16.4 & 15.7 \\
    GPT-6 Astra$^\diamond$~\cite{openai2026gpt6astra} & 2.1 & 7.5 & 12.6 & 20.5 & 22.8 \\
    \cmidrule{1-6}
    SAM3-FT~\cite{carion2025sam} & 7.3 & 14.9 & 20.8 & 29.3 & 32.2 \\
    PartGLEE-FT~\cite{li2024partglee} & 5.6 & 12.0 & 16.6 & 25.8 & 25.9 \\
    \bottomrule
  \end{tabular*}
  \par\vspace{2pt}
  {\footnotesize (b) Subpart thickness}
\end{table}

\begin{figure}[t]
    \centering
    \includegraphics[width=\columnwidth]{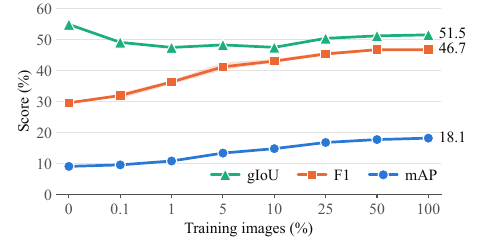}
    \caption{\textbf{Impact of training data amount.} Subpart results of SAM3~\cite{carion2025sam} fine-tuned on fractions of the training images.}
    \label{fig:exp_training_data}
\end{figure}

\paragraph{Impact of fine-tuning.}
We next fine-tuned SAM3~\cite{carion2025sam}, the top-performing zero-shot model, on the training data from \dataset{}, examining how performance varies with training dataset size. We used subsets, ranging from 0.1\% to 100\% of training images, sampled proportionally to object-class frequencies. Results are shown in Figure~\ref{fig:exp_training_data}. 

We find that \emph{fine-tuning substantially improves instance segmentation performance, but at the expense of semantic segmentation}. For example, when trained on the full training split, subpart F1 increases from 29.6\% to 46.7\% and mAP doubles from 9.0\% to 18.1\%, while gIoU falls below its zero-shot value of 54.9\%. We attribute this tradeoff in part to fine-tuning increasing the model's tendency to predict subparts even when absent, which gIoU penalizes heavily but mAP is less sensitive to. These findings highlight the need for training strategies that improve instance segmentation without sacrificing the ability to recognize subparts' absence.

We also observe that \emph{most performance gains come from relatively little training data}. For example, using only 5\% of the training images achieves 47\% of the total mAP improvement and 68\% of the F1 improvement obtained when fine-tuning with all images; increasing to 25\% yields 85\% and 92\%, respectively.  Moreover, 90\% of the F1 score achieved with the full dataset can be obtained with only about 22\% of the annotation effort (79 of 358 person-hours).  We suspect the diminishing returns arise in part because relatively small training subsets already cover all 171 subpart categories, enabling SAM3~\cite{carion2025sam} to quickly adapt to the new categories, while additional images simply provide more examples of previously observed categories. Since annotation effort grows roughly in proportion to dataset size, these findings motivate more strategic training data collection and data-efficient architectures to achieve further improvements.

\begin{figure*}[t]
    \centering
    \includegraphics[width=\textwidth]{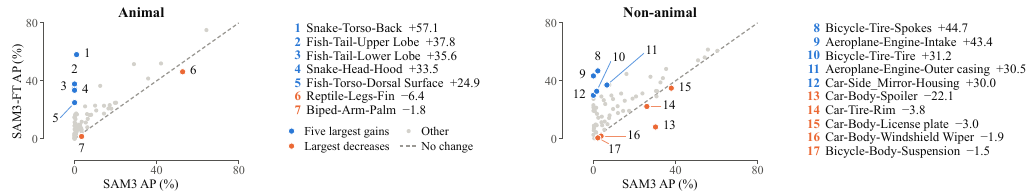}
    \caption{\textbf{Per-category AP of SAM3~\cite{carion2025sam} before and after fine-tuning.}}
    \label{fig:exp_per_category}
\end{figure*}

We also examine \emph{performance across subpart categories}, comparing the mAP of the top-performing SAM3 model~\cite{carion2025sam} before and after it is fine-tuned on the full \dataset{} training split, with categories grouped into animal (Biped, Bird, Fish, Reptile, and Snake) and non-animal (Aeroplane, Bicycle, Boat, Bottle, and Car) subparts.  Results are in Figure~\ref{fig:exp_per_category}.  Fine-tuning improves AP for 150 of the 171 categories (median gain of 6.7 points), with the largest gains occurring for subparts that SAM3~\cite{carion2025sam} previously struggled to locate.  For example, 15 of the 22 categories gaining at least 20 points initially had mAP below 5\%, including Snake-Torso-Back (+57.1 points).  We suspect these improvements stem in part from introducing supervision for subparts underrepresented in SAM3's original training data.  While gains extend to both animal (79 of 83 categories) and non-animal subparts (71 of 88), large improvements are more common among non-animal categories (e.g., tires, spokes) with 22 animal categories remaining below 5\% AP after fine-tuning, highlighting opportunities to improve performance for anatomical structures of animals.

\subsection{Object decomposition}\label{sec:exp_part_models}
We next assess the performance of models trained to generate instances segmentations for objects and their parts, assessing their generalization ability for subparts. 

\paragraph{Models.}
We chose three top-performing models: VLPart~\cite{sun2023going}, PartGLEE~\cite{li2024partglee}, and LangHOPS~\cite{miao2025langhops}. We evaluate two VLPart~\cite{sun2023going} checkpoints: one trained on LVIS~\cite{gupta2019lvis}, PACO~\cite{ramanathan2023paco}, and Pascal-Part~\cite{chen2014detect}, and another that adds PartImageNet~\cite{he2022partimagenet}.  Since PartGLEE~\cite{li2024partglee} and LangHOPS~\cite{miao2025langhops} require parent and child category names as input, we evaluate two approaches for subparts: pairing each subpart with either its parent object (Object$\rightarrow$Subpart) or its immediate parent part (Part$\rightarrow$Subpart).

We also include the top-performing zero-shot model in Section~\ref{sec:exp_ovl} (SAM3~\cite{carion2025sam}) and its fine-tuned variant (SAM3-FT~\cite{carion2025sam}) to compare specialized object decomposition models with a general-purpose segmentation model. They processes each category---for objects, parts, and subparts---separately.

\paragraph{Evaluation metrics.}
We evaluate at the object, part, and subpart levels, using the same metrics as in Section~\ref{sec:exp_ovl}.

\paragraph{Overall results.}
Results are shown in Table~\ref{tab:exp_part_models}; due to space constraints, gIoU scores are in the supplementary material.

Overall, we observe that \emph{strong performance at the part level of object decomposition does not generalize to the deeper subpart level}. For example, PartGLEE achieves the highest object and part mAP (76.5\% and 51.1\%), yet only 6.7\% on subparts.  Adding PartImageNet~\cite{he2022partimagenet} to VLPart's training substantially improves part mAP (14.1\% to 45.2\%) but barely improves subpart mAP (3.3\% to 3.7\%). We also observe negligible improvement from providing the immediate parent part rather than the object category as context ($+0.5$ F1 points for PartGLEE and $-0.9$ for LangHOPS).  Comparing these models with the general-purpose segmentation model SAM3~\cite{carion2025sam} reveals a complementary tradeoff: object decomposition models achieve stronger object and part segmentation with faster inference, while SAM3 achieves higher subpart mAP (9.0\% versus PartGLEE's 6.7\%) at an approximately three times greater inference time cost. Altogether, these findings motivate developing architectures and training strategies that transfer knowledge across hierarchy levels without sacrificing inference efficiency.

\begin{table}[t]
  \caption{Object, part, and subpart results (\%). O/P$\rightarrow$S: Object/Part$\rightarrow$Subpart.}\label{tab:exp_part_models}
  \centering
  \begingroup
  \footnotesize
  \setlength{\tabcolsep}{2pt}
  \begin{tabular*}{\columnwidth}{@{\extracolsep{\fill}}lrrrrrr@{}}
    \toprule
     & \multicolumn{2}{c}{Object} & \multicolumn{2}{c}{Part} & \multicolumn{2}{c}{Subpart} \\
    \cmidrule(lr){2-3}\cmidrule(lr){4-5}\cmidrule(l){6-7}
    Method & mAP & F1 & mAP & F1 & mAP & F1 \\
    \midrule
    VLPart~\cite{sun2023going} & 31.0 & 51.9 & 45.2 & 73.1 & 3.7 & 10.9 \\
    \quad w/o PartImageNet~\cite{sun2023going} & 42.8 & 51.4 & 14.1 & 25.8 & 3.3 & 10.1 \\
    PartGLEE~\cite{li2024partglee}, O$\rightarrow$S & \multirow{2}{*}{\textbf{76.5}} & \multirow{2}{*}{\textbf{93.4}} & \multirow{2}{*}{\textbf{51.1}} & \multirow{2}{*}{\textbf{78.2}} & 6.7 & 17.8 \\
    PartGLEE~\cite{li2024partglee}, P$\rightarrow$S & & & & & 7.0 & 18.3 \\
    LangHOPS~\cite{miao2025langhops}, O$\rightarrow$S & \multirow{2}{*}{68.4} & \multirow{2}{*}{88.0} & \multirow{2}{*}{39.2} & \multirow{2}{*}{68.5} & 3.1 & 9.6 \\
    LangHOPS~\cite{miao2025langhops}, P$\rightarrow$S & & & & & 3.0 & 8.7 \\
    SAM3~\cite{carion2025sam} & 64.8 & 75.7 & 28.7 & 50.1 & \textbf{9.0} & \textbf{29.6} \\
    \midrule
    PartGLEE-FT~\cite{li2024partglee}, O$\rightarrow$S & \multirow{2}{*}{\textbf{81.6}} & \multirow{2}{*}{\textbf{97.7}} & \multirow{2}{*}{\textbf{53.5}} & \multirow{2}{*}{\textbf{82.6}} & 15.1 & 44.1 \\
    PartGLEE-FT~\cite{li2024partglee}, P$\rightarrow$S & & & & & 14.4 & 43.5 \\
    SAM3-FT~\cite{carion2025sam} & 57.7 & 81.5 & 30.7 & 57.6 & \textbf{18.1} & \textbf{46.7} \\
    \bottomrule
  \end{tabular*}
  \endgroup
\end{table}

\begin{figure}[t]
    \centering
    \includegraphics[width=\columnwidth]{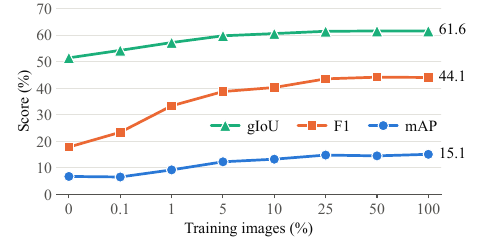}
    \caption{\textbf{Impact of training data amount for PartGLEE~\cite{li2024partglee}.} Subpart results of PartGLEE~\cite{li2024partglee} fine-tuned on fractions of the training images (one image subset per fraction).}
    \label{fig:exp_training_data_partglee}
\end{figure}

\paragraph{Impact of fine-tuning.}
We next fine-tune the top-performing object decomposition model, PartGLEE~\cite{li2024partglee}, across three hierarchical relationships (Object$\rightarrow$Part, Object$\rightarrow$Subpart, and Part$\rightarrow$Subpart).  Results are shown in Table~\ref{tab:exp_part_models}.

We find that \emph{fine-tuning substantially improves subpart performance while preserving performance at higher hierarchy levels}. PartGLEE's~\cite{li2024partglee} subpart F1 increases from 17.8\% to 44.1\%, while mAP more than doubles from 6.7\% to 15.1\%. Object and part mAP also improve, reaching 81.6\% and 53.5\%, respectively. Notably, fine-tuned PartGLEE~\cite{li2024partglee} approaches the subpart performance of fine-tuned SAM3~\cite{carion2025sam} (44.1\% versus 46.7\% F1), while outperforming it at the object and part levels and requiring approximately six times less inference time. Unlike SAM3~\cite{carion2025sam}, it also improves gIoU (51.5\% to 61.6\%).

Like for SAM3~\cite{carion2025sam}, fine-tuning PartGLEE~\cite{li2024partglee} yields \emph{substantial improvements, with limited training data, across nearly all subpart categories}.  As shown in Figure~\ref{fig:exp_training_data_partglee}, using only 5\% of training images yields 66\% of its full-data mAP improvement (versus 47\% for SAM3), while 25\% nearly matches its full-data F1 (43.5\% versus 44.1\%). mAP improves for 157 of 171 categories, with smaller and thinner subparts benefiting most.\footnote{Due to space constraints, we provide in the supplementary materials the per-category AP of PartGLEE~\cite{li2024partglee} before and after fine-tuning as well as the fine-grained analysis with respect to instance size and thickness.} Together with its strong object and part segmentation performance and efficient inference, these findings establish PartGLEE as a promising alternative to SAM3 for subpart instance segmentation.

\subsection{Interactive segmentation}\label{sec:exp_interactive}
We next evaluate models which are provided spatial clues about where to look, in the form of either the ground truth mask's centroid or bounding box. 

\begin{table}[t]
  \caption{Interactive subpart segmentation (\%) with one prompt per instance. $^\diamond$Queried only on subparts present in the image.}\label{tab:exp_interactive}
  \centering
  \footnotesize
  \setlength{\tabcolsep}{3.5pt}
  \begin{tabular*}{\columnwidth}{@{\extracolsep{\fill}}llrrrr@{}}
    \toprule
    Method & Cue & mAP & F1 & gIoU & Time (s) \\
    \midrule
    \multirow{2}{*}{SAM3~\cite{carion2025sam}} & Centroid & 9.2 & 29.7 & 31.1 & 1.3 \\
     & GT box & \textbf{38.7} & \textbf{84.2} & \textbf{65.9} & 0.7 \\
    \multirow{2}{*}{SAM2.1-L~\cite{ravi2024sam}} & Centroid & \textbf{11.1} & \textbf{30.7} & \textbf{32.5} & 0.6 \\
     & GT box & 35.2 & 80.9 & 63.6 & 0.5 \\
    \multirow{2}{*}{SAM2.1-S~\cite{ravi2024sam}} & Centroid & 10.0 & 29.9 & 31.7 & 0.5 \\
     & GT box & 36.4 & 81.5 & 63.9 & 0.3 \\
    \multirow{2}{*}{SAM-H~\cite{kirillov2023segment}} & Centroid & 10.9 & 28.6 & 29.0 & 1.8 \\
     & GT box & 29.4 & 74.0 & 58.8 & 1.5 \\
    \multirow{2}{*}{HQ-SAM-H~\cite{ke2023segment}} & Centroid & 8.7 & 24.7 & 23.1 & 1.9 \\
     & GT box & 29.6 & 73.4 & 58.8 & 1.1 \\
    Semantic-SAM-L~\cite{li2023semantic} & Centroid & 10.1 & 26.8 & 26.9 & 0.7 \\
    UnSAMv2+~\cite{yu2025unsamv2} & Centroid & 4.5 & 24.9 & 31.6 & 1.1 \\
    \midrule
    GPT-6 Astra$^\diamond$$\rightarrow$SAM3~\cite{openai2026gpt6astra,carion2025sam} & Box & 15.5 & 34.3 & 38.2 & 255.2 \\
    \bottomrule
  \end{tabular*}
\end{table}

\paragraph{Models.} 
We select seven interactive segmentation models. Four represent different generations of general-purpose models: SAM~\cite{kirillov2023segment}, SAM2.1's large and small variants~\cite{ravi2024sam}, and SAM3~\cite{carion2025sam}. We also evaluate HQ-SAM~\cite{ke2023segment}, designed to improve mask quality, and Semantic-SAM~\cite{li2023semantic} and UnSAMv2+~\cite{yu2025unsamv2}, which support segmentation at multiple granularities\footnote{We keep the output that scores best on the validation split.}.  Semantic-SAM~\cite{li2023semantic} and UnSAMv2+~\cite{yu2025unsamv2} accept only point prompts, so we only test points; we evaluate both points and boxes for the rest.

\paragraph{Evaluation metrics.} We adopt Section~\ref{sec:exp_ovl}'s metrics.

\paragraph{Overall results.}
Results are shown in Table~\ref{tab:exp_interactive}. 

We find that \emph{providing a point within each subpart instance offers little benefit}. For example, the top-performing SAM3~\cite{carion2025sam} achieves only 29.7\% F1 with point prompts, compared to 32.8\% with noun-phrase prompts. Even an oracle choice among the three candidate masks generated by SAM3~\cite{carion2025sam} raises F1 only to 33.9\%, and two thirds of subpart prompts have no candidate with mask IoU of at least 0.5. We attribute this to a point providing insufficient information to disambiguate the intended content.

In contrast, \emph{bounding boxes considerably improve performance}, with SAM3 achieving 84.2\% F1 compared to only 29.7\% with points. However, simply treating each ground truth bounding box as a segmentation mask already achieves 71.0\% F1 and 56.8\% gIoU, meaning the model improves gIoU by at most 9.1 percentage points. Consequently, much of the performance gain comes from knowing the approximate location and extent of each instance.

\paragraph{Fully-automated variants.}
We next investigate to what extent automatically generated boxes can replicate the benefits of ground truth boxes. We prompt SAM3~\cite{carion2025sam} with boxes derived from predictions of three models: (1) GPT-6 Astra~\cite{openai2026gpt6astra}, (2) fine-tuned SAM3, and (3) fine-tuned PartGLEE~\cite{li2024partglee}. For each, we derive bounding boxes from its predictions and use them to prompt SAM3 for the final segmentations. We evaluate all approach on examples where subpart categories are known to be present. 

Overall \emph{automatically generated bounding boxes offer little benefit and can even degrade performance}. Compared to the original predictions, prompting SAM3 with Astra-generated boxes improves F1 and mAP by only 2.2 and 2.7 points (to 34.3\% and 15.5\%), respectively, while boxes from fine-tuned SAM3 reduce these scores by 6.8 and 4.4 points (to 50.1\% and 20.7\%) and those from fine-tuned PartGLEE by 4.3 and 2.1 points (to 42.3\% and 16.4\%). These results fall far below the 84.2\% F1 and 38.7\% mAP achieved with ground-truth boxes, highlighting the challenge of automatically generating sufficiently accurate spatial guidance for subpart instance segmentation.

\subsection{Segmentation-free instance recognition}\label{sec:exp_counting}
We finally assess whether models can recognize individual instances without segmenting them, using two simpler tasks: \emph{counting} the instances and \emph{pointing} to their locations.

\paragraph{Models.} 
We evaluate five models. Two are designed for multi-instance pointing on PixMo-Points: MolmoPoint-8B~\cite{clark2026molmopoint} and Molmo2-8B~\cite{clark2026molmo2}. Two are general-purpose vision--language models: Qwen3-VL-8B~\cite{bai2025qwen3vltechnicalreport} and Qwen3.5-9B~\cite{qwen2026qwen35}. We also include SAM3~\cite{carion2025sam} as a segmentation baseline, extracting a point from each predicted instance mask.

\paragraph{Evaluation metrics.} 
We use two metrics: \emph{count accuracy} requires the correct number of instances, while \emph{point accuracy} additionally requires exactly one point inside each instance, with no missing or extra points.

\begin{table}[t]
  \caption{Point and count accuracy on the 7,889 test image--subpart pairs in which the subpart is present.}\label{tab:exp_counting_pointing}
  \centering
  \begingroup
  \footnotesize
  \setlength{\tabcolsep}{2pt}
  \renewcommand{\arraystretch}{1.10}
  \begin{tabular*}{\columnwidth}{@{\extracolsep{\fill}}lrr@{}}
    \toprule
    Method & Point accuracy (\%) $\uparrow$ & Count accuracy (\%) $\uparrow$ \\
    \midrule
    MolmoPoint-8B~\cite{clark2026molmopoint} & \textbf{32.0} & 53.8 \\
    Molmo2-8B~\cite{clark2026molmo2} & 30.2 & 51.6 \\
    Qwen3.5-9B~\cite{qwen2026qwen35} & 24.0 & 55.7 \\
    Qwen3-VL-8B~\cite{bai2025qwen3vltechnicalreport} & 6.6 & \textbf{59.7} \\
    SAM3~\cite{carion2025sam} & 17.8 & --- \\
    \bottomrule
  \end{tabular*}
  \endgroup
\end{table} 
\paragraph{Overall results.} 
Results in Table~\ref{tab:exp_counting_pointing} reveal that \emph{models achieve moderate performance at best}.  The top-performing pointing models, MolmoPoint-8B~\cite{clark2026molmopoint}, achieves only 32.0\% accuracy, while SAM3~\cite{carion2025sam} reaches 17.8\%, returning no points for 59.5\% of queries. Counting performance is higher, reaching 59.7\% for Qwen3-VL-8B~\cite{bai2025qwen3vltechnicalreport}, despite performing considerably worse at pointing. One possible explanation stems from the observation that simply predicting each category's most common training count without examining the image achieves 80.6\% accuracy; models may rely on learned expectations of instance counts rather than visual evidence.  %
\section{Conclusion}
We introduced \dataset, the first dataset to systematically annotate every instance of predefined subpart categories in natural images. Benchmarking reveals limitations in modern models' ability for subpart instance segmentation, including the underlying recognition and localization needed to perform the task, motivating future research.

\paragraph{\bf Acknowledgments.}
This project was supported by National Science Foundation IIS Grant \#2516628. We thank Neelima Prasad for many conversations that shaped our benchmark selection and objectives, Josh Myers-Dean for pioneering this line of work and for great conversations about subparts, and Eric Slyman for several rounds of constructive feedback. We also thank our amazing Amazon Mechanical Turk annotators, who made this paper possible.

\bibliographystyle{ieeenat_fullname}
\bibliography{main}

\flushbottom
\renewcommand{\floatpagefraction}{0.6}
\renewcommand{\dblfloatpagefraction}{0.6}
\setcounter{dbltopnumber}{3}
\maketitlesupplementary
\appendix
This document supplements the main paper with the following:
\begin{enumerate}\setlength{\itemsep}{0pt}\setlength{\parskip}{0pt}\setlength{\labelsep}{0.25em}
    \item[\ref{sec:supp_dataset_creation}.] Dataset creation (supplements Section~3.1).
    \item[\ref{sec:supp_dataset_analysis}.] Dataset analysis (supplements Section~3.2).
    \item[\ref{sec:supp_open_vocab}.] Open-vocabulary instance segmentation (supplements Section~4.1).
    \item[\ref{sec:supp_object_decomposition}.] Object decomposition (supplements Section~4.2).
    \item[\ref{sec:supp_interactive}.] Interactive segmentation (supplements Section~4.3).
    \item[\ref{sec:supp_counting}.] Segmentation-free instance recognition (supplements Section~4.4).
    \item[\ref{sec:supp_reference}.] Per-category statistics and results (supplements Sections~3.2, 4.1, and~4.2).
\end{enumerate}

\section{Dataset creation}\label{sec:supp_dataset_creation}
We provide finer-grained details and examples for each step of dataset creation.

\begin{table}[b]
  \caption{Categories of SPIN~\cite{myers2024spin} excluded from \dataset{}. $^\dagger$This category is partially excluded and not counted among the 7 subpart categories.}\label{tab:supp_excluded_categories}
  \centering
  \begingroup
  \footnotesize
  \setlength{\tabcolsep}{2pt}
  \renewcommand{\arraystretch}{1.10}
  \begin{tabular*}{\columnwidth}{@{\extracolsep{\fill}}lrrr@{}}
    \toprule
    Excluded category & \makecell[r]{Subpart\\categories} & Images & \makecell[r]{Semantic\\masks} \\
    \midrule
    \multicolumn{4}{@{}l}{\textcolor{black!65}{\emph{Would need relabeling (labels often do not match regions)}}} \\
    Quadruped & 25 & 1,200 & 10,804 \\
    \midrule
    \multicolumn{4}{@{}l}{\textcolor{black!65}{\emph{Dense subparts}}} \\
    Biped-Arm-Fingers & 1 & 829 & 829 \\
    Biped-Head-Teeth$^\dagger$ & --- & 49 & 49 \\
    Biped-Legs-Toes & 1 & 578 & 578 \\
    Reptile-Legs-Toes & 1 & 886 & 886 \\
    Bird-Legs-Toes & 1 & 431 & 431 \\
    Bird-Legs-Claws & 1 & 207 & 207 \\
    Bird-Legs-Webbing & 1 & 55 & 55 \\
    \midrule
    \multicolumn{4}{@{}l}{\textcolor{black!65}{\emph{Masks cover entire sails or small fragments}}} \\
    Boat-Sail-Decals & 1 & 28 & 28 \\
    \midrule
    Total & 7 & 2,345 & 3,063 \\
    \bottomrule
  \end{tabular*}
  \endgroup
\end{table}
 
\begin{figure*}[t]
  \centering
  \includegraphics[width=\textwidth]{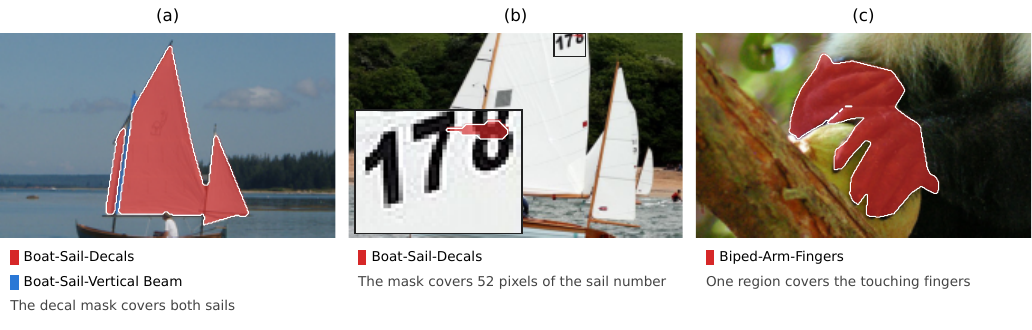}
  \caption{\textbf{Excluded subpart categories in SPIN~\cite{myers2024spin}:} (a) a Boat-Sail-Decals mask that covers two entire sails, (b) one that covers 52 pixels of a sail number (enlarged in the inset), and (c) a Biped-Arm-Fingers mask that covers touching fingers as one region.}\label{fig:supp_excluded_examples}
\end{figure*}

\begin{figure}[t]
  \centering
  \includegraphics[width=\columnwidth]{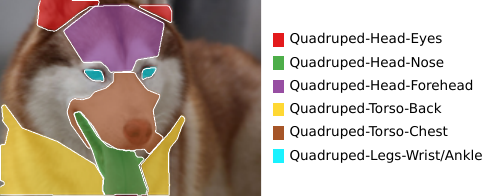}
  \caption{\textbf{A Quadruped image in SPIN~\cite{myers2024spin}.} Several of its subpart labels do not match the regions they mark, e.g., Quadruped-Head-Eyes covers the ears and Quadruped-Legs-Wrist/Ankle the eyes.}\label{fig:supp_quadruped_example}
\end{figure}

\paragraph{Data source.}
We excluded the Quadruped object category of SPIN~\cite{myers2024spin} and, due to particularly onerous annotation demands, seven subpart categories (Table~\ref{tab:supp_excluded_categories} and Figure~\ref{fig:supp_excluded_examples}). Quadruped subpart labels frequently do not match the annotated regions (Figure~\ref{fig:supp_quadruped_example}), so we would have to relabel the masks before splitting them. Early in verification, Biped-Head-Teeth revealed a second problem: our instructions did not address how annotators should handle dense subparts such as teeth, and splitting some of these masks ourselves showed that annotating them consistently goes beyond what the instructions cover and would require retraining the annotators at a higher pay rate. We kept the Biped-Head-Teeth semantic masks that annotators had already accepted but left out the rest. In the process, we also searched SPIN's subpart categories for similar dense subparts and left out six of them, such as Biped-Arm-Fingers (Figure~\ref{fig:supp_excluded_examples}(c)). The masks of the seventh subpart category, Boat-Sail-Decals, cover either entire sails or small fragments of a decal, so the decals would have to be almost entirely drawn from scratch: 4 of its 28 semantic masks cover at least 90\% of the annotated sail, and 15 cover less than 1\% (Figure~\ref{fig:supp_excluded_examples}(a) and~(b)).


\begin{figure*}[t]
  \centering
  \includegraphics[width=\textwidth]{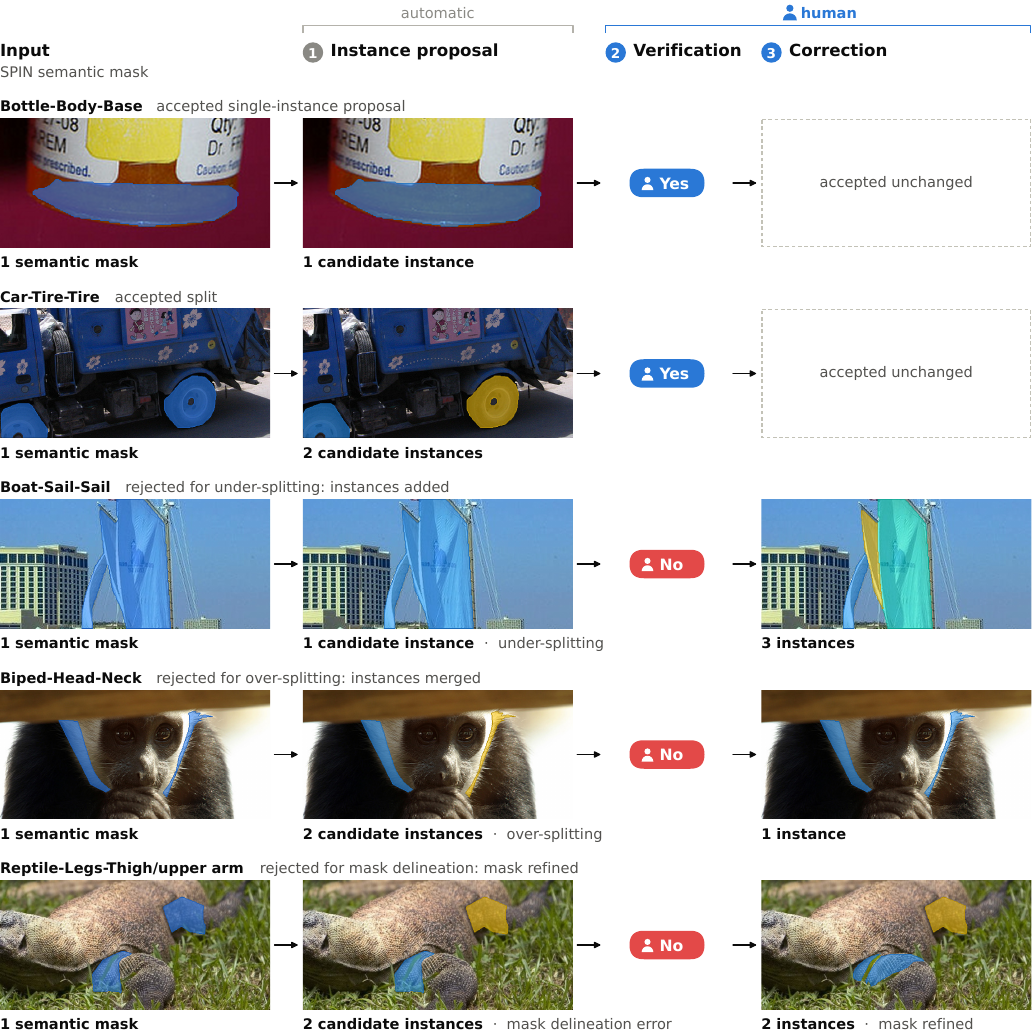}
  \caption{\textbf{From semantic masks to subpart instances}, one example of each outcome of verification and correction.}\label{fig:supp_pipeline_examples}
\end{figure*}

\paragraph{Annotation pipeline.}
Figure~\ref{fig:supp_pipeline_examples} extends the pipeline figure of the main paper with one example of each outcome. A semantic mask whose candidate instances are correct passes verification unchanged, whether Stage~1 keeps it as one candidate (Bottle-Body-Base) or splits it (Car-Tire-Tire). Annotators reject the other three: under-splitting, where one candidate covers several instances (Boat-Sail-Sail, one candidate for three instances); over-splitting, where several candidates cover one instance (Biped-Head-Neck, two candidates for one instance); and mask delineation errors, which correction fixes without changing the number of instances (Reptile-Legs-Thigh/upper arm).

\begin{algorithm}[tbp]
  \caption{Stage 1: Instance proposal}\label{alg:supp_instance_proposal}
  \footnotesize
  \begin{algorithmic}[1]
    \Require semantic mask $M$ of subpart category $c$; set $\mathcal{S}$ of the 60 subpart categories typically occurring once per object
    \Ensure candidate instances $\mathcal{C}$
    \State $\mathcal{R} \gets$ connected components of $M$ (4-connectivity)
    \State $A_{\max} \gets$ area of the largest region in $\mathcal{R}$
    \State Discard the regions smaller than $0.01\,A_{\max}$ \Comment{annotation artifacts}
    \If{$c \in \mathcal{S}$}
      \State \Return the union of $\mathcal{R}$ as one candidate instance
    \EndIf
    \State $\epsilon \gets \max(\sqrt{A_{\max}}, 10)$ pixels
    \State $\mathcal{C} \gets \mathcal{R}$
    \For{$t = 1, 2, 3$} \Comment{no early stop}
      \State Group the centroids of $\mathcal{C}$ with DBSCAN($\epsilon$, min.\ samples${}=1$)
      \State Merge the regions of each cluster into one region
    \EndFor
    \State \Return $\mathcal{C}$ \Comment{one candidate instance per region}
  \end{algorithmic}
\end{algorithm}
 
\emph{Stage 1: (Automatic) Instance proposal.}
Algorithm~\ref{alg:supp_instance_proposal} gives the procedure and Table~\ref{tab:supp_stage1_settings} its settings. Stage~1 first splits a semantic mask into its 4-connected regions and discards regions smaller than 1\% of the largest region as artifacts. A region is not always an instance, because an occluding object can cut one instance into several regions. These regions usually lie close together, whereas separate instances, such as the tires of a car (Car-Tire-Tire), lie farther apart. Stage~1 therefore groups nearby regions into one candidate instance with DBSCAN~\cite{Ester1996DBSCAN}. Intuitively, DBSCAN draws a circle of radius $\epsilon$ around the center of each region and puts two regions in the same group when one center lies inside the other's circle; groups that share a region combine. DBSCAN suits this task because it does not need the number of instances in advance, which varies across semantic masks, and because a region with no close neighbor stays a candidate instance on its own.

The radius $\epsilon$ decides what counts as close. Stage~1 sets it to $\sqrt{A_{\max}}$, the side of a square with the area of the largest region, which approximates the size of one instance. Two instances that do not overlap have centers roughly one instance size apart or more, whereas the pieces of one instance lie within one instance size of each other. Because $\epsilon$ follows the largest region, it also scales with the size of the subpart in the image, so the same rule works for a tire close to the camera and one far away. A lower bound of 10 pixels keeps $\epsilon$ from becoming too small for tiny subparts. Merging moves the center of a group, which can bring it within reach of another group, so Stage~1 groups the merged regions again; the second round still merges regions in 12 semantic masks, and the third merges none. We chose these settings by visually inspecting the candidate instances on the validation split. Altogether, Stage~1 splits 19,291 of the 82,090 semantic masks into 45,803 candidate instances (Table~\ref{tab:supp_annotation_flow}).

\begin{table}[tbp]
  \caption{Settings of Stage 1 (Instance proposal). $A_{\max}$: area of the largest region.}\label{tab:supp_stage1_settings}
  \centering
  \begingroup
  \footnotesize
  \setlength{\tabcolsep}{2pt}
  \renewcommand{\arraystretch}{1.10}
  \begin{tabular*}{\columnwidth}{@{\extracolsep{\fill}}>{\raggedright\arraybackslash}p{0.38\columnwidth}>{\raggedright\arraybackslash}p{0.59\columnwidth}@{}}
    \toprule
    Setting & Value \\
    \midrule
    Connectivity~\cite{Rosenfeld1970Connectivity} & 4 \\
    Artifact rule & Regions smaller than 1\% of the largest region are discarded \\
    60 categories typically occurring once per object & Remaining regions merged into one candidate instance; no clustering \\
    \midrule
    \multicolumn{2}{@{}l}{\textcolor{black!65}{\emph{Other categories: DBSCAN~\cite{Ester1996DBSCAN} on region centroids}}} \\
    Distance $\epsilon$ & $\max(\sqrt{A_{\max}},10)$ pixels \\
    Minimum samples & 1 \\
    Repeats & 3 \\
    \bottomrule
  \end{tabular*}
  \endgroup
\end{table}
\begin{table*}[tp]
  \caption{Semantic masks and instances at each stage of the annotation pipeline. Change: instances added ($+$) or removed ($-$).}\label{tab:supp_annotation_flow}
  \centering
  \begingroup
  \footnotesize
  \setlength{\tabcolsep}{2pt}
  \renewcommand{\arraystretch}{1.10}
  \begin{tabular*}{\textwidth}{@{\extracolsep{\fill}}lrrrr@{}}
    \toprule
    Step & Semantic masks & Candidate instances & Change & Instances \\
    \midrule
    SPIN~\cite{myers2024spin} semantic masks & 82,090 & --- & --- & --- \\
    \midrule
    \multicolumn{5}{@{}l}{\textcolor{black!65}{\emph{Stage 1: Instance proposal}}} \\
    Retained as one candidate instance (60 categories typically occurring once per object) & 29,335 & 29,335 & --- & --- \\
    Automated analysis, retained as one candidate instance & 33,464 & 33,464 & --- & --- \\
    Automated analysis, split into several candidate instances & 19,291 & 45,803 & --- & --- \\
    Total & 82,090 & 108,602 & --- & --- \\
    \midrule
    \multicolumn{5}{@{}l}{\textcolor{black!65}{\emph{Stage 2: Verification}}} \\
    Accepted & 63,337 & 78,730 & 0 & 78,730 \\
    \quad of which split by Stage 1 & 12,781 & 28,174 & 0 & 28,174 \\
    Sent to correction & 18,753 & 29,872 & --- & --- \\
    \midrule
    \multicolumn{5}{@{}l}{\textcolor{black!65}{\emph{Stage 3: Correction}}} \\
    Instances added (missed due to under-splitting) & 5,777 & 8,823 & $+$10,244 & 19,067 \\
    Instances merged (created by over-splitting) & 2,593 & 7,631 & $-$3,729 & 3,902 \\
    Masks refined & 8,024 & 9,769 & 0 & 9,769 \\
    Removed (incorrect subpart category) & 397 & 468 & $-$468 & 0 \\
    Removed (technical issues) & 1,962 & 3,181 & $-$3,181 & 0 \\
    Total & 18,753 & 29,872 & $+$2,866 & 32,738 \\
    \midrule
    \multicolumn{5}{@{}l}{\textcolor{black!65}{\emph{\dataset{} release (9,170 images)}}} \\
    Accepted in verification & 63,337 & --- & --- & 78,730 \\
    From correction & 16,394 & --- & --- & 32,738 \\
    Total & 79,731 & --- & --- & 111,468 \\
    \bottomrule
  \end{tabular*}
  \endgroup
\end{table*}
 
\begin{table*}[tp]
  \caption{The 60 subpart categories that Stage~1 keeps as one candidate instance. Semantic masks: semantic masks before correction; Accepted: semantic masks accepted in verification; $>$1: released semantic masks with more than one instance after correction (\% of the released semantic masks); Max: most instances in one semantic mask. Sorted by the share with more than one instance.}\label{tab:supp_single_instance}
  \centering
  \begingroup
  \scriptsize
  \setlength{\tabcolsep}{1.6pt}
  \renewcommand{\arraystretch}{0.96}
  \begin{tabular*}{\textwidth}{@{\extracolsep{\fill}}lrrrrrrcl rrrrrr@{}}
    \toprule
    Subpart category & \makecell[r]{Semantic\\masks} & Accepted & (\%) & $>$1 & (\%) & Max & & Subpart category & \makecell[r]{Semantic\\masks} & Accepted & (\%) & $>$1 & (\%) & Max \\
    \cmidrule(r){1-7}\cmidrule(l){9-15}
    Bicycle-Head-Tassel & 13 & 6 & 46.2 & 7 & 53.8 & 2 & & Biped-Torso-Abdomen & 761 & 734 & 96.5 & 0 & 0.0 & 1 \\
    Aeroplane-Engine-Cap & 58 & 22 & 37.9 & 29 & 50.0 & 4 & & Biped-Torso-Back & 822 & 782 & 95.1 & 0 & 0.0 & 1 \\
    Car-Body-Siren & 51 & 28 & 54.9 & 20 & 39.2 & 4 & & Bird-Head-Neck & 1,105 & 896 & 81.1 & 0 & 0.0 & 1 \\
    Bicycle-Body-Chainring & 244 & 145 & 59.4 & 87 & 37.3 & 5 & & Bird-Torso-Back & 984 & 802 & 81.5 & 0 & 0.0 & 1 \\
    Snake-Head-Horn & 49 & 41 & 83.7 & 8 & 16.3 & 2 & & Bird-Torso-Breast & 865 & 853 & 98.6 & 0 & 0.0 & 1 \\
    Car-Body-Grille & 582 & 496 & 85.2 & 73 & 12.6 & 6 & & Boat-Body-Cockpit & 183 & 165 & 90.2 & 0 & 0.0 & 1 \\
    Bird-Head-Nostrils & 604 & 412 & 68.2 & 30 & 5.0 & 2 & & Bottle-Body-Base & 316 & 299 & 94.6 & 0 & 0.0 & 1 \\
    Bicycle-Body-Top Tube & 331 & 269 & 81.3 & 15 & 4.7 & 3 & & Bottle-Body-Neck & 292 & 216 & 74.0 & 0 & 0.0 & 1 \\
    Car-Body-Ladder & 24 & 23 & 95.8 & 1 & 4.2 & 2 & & Bottle-Body-Shoulder & 309 & 304 & 98.4 & 0 & 0.0 & 1 \\
    Reptile-Torso-Shell & 281 & 202 & 71.9 & 7 & 2.5 & 3 & & Bottle-Mouth-Cap & 227 & 226 & 99.6 & 0 & 0.0 & 1 \\
    Boat-Body-Deck & 294 & 275 & 93.5 & 5 & 1.7 & 4 & & Car-Body-Hopper & 68 & 54 & 79.4 & 0 & 0.0 & 1 \\
    Boat-Body-Bowsprit & 222 & 140 & 63.1 & 2 & 0.9 & 2 & & Car-Body-Plow & 57 & 48 & 84.2 & 0 & 0.0 & 1 \\
    Car-Body-Hood & 711 & 500 & 70.3 & 3 & 0.4 & 2 & & Car-Body-Roll Cage & 45 & 44 & 97.8 & 0 & 0.0 & 1 \\
    Fish-Torso-Ventral Surface & 977 & 712 & 72.9 & 3 & 0.3 & 2 & & Car-Body-Spoiler & 61 & 58 & 95.1 & 0 & 0.0 & 1 \\
    Bicycle-Body-Head Tube & 382 & 340 & 89.0 & 1 & 0.3 & 2 & & Car-Body-Trunk & 135 & 114 & 84.4 & 0 & 0.0 & 1 \\
    Car-Body-Roof & 729 & 647 & 88.8 & 2 & 0.3 & 2 & & Fish-Head-Mouth & 935 & 819 & 87.6 & 0 & 0.0 & 1 \\
    Biped-Torso-Chest & 852 & 766 & 89.9 & 2 & 0.2 & 2 & & Fish-Head-Neck & 940 & 669 & 71.2 & 0 & 0.0 & 1 \\
    Bird-Head-Beak & 977 & 719 & 73.6 & 2 & 0.2 & 2 & & Fish-Torso-Neck & 402 & 393 & 97.8 & 0 & 0.0 & 1 \\
    Bird-Torso-Belly & 988 & 749 & 75.8 & 2 & 0.2 & 2 & & Reptile-Head-Casque & 58 & 58 & 100.0 & 0 & 0.0 & 1 \\
    Bird-Head-Forehead & 1,071 & 909 & 84.9 & 2 & 0.2 & 2 & & Reptile-Head-Forehead & 1,039 & 1,033 & 99.4 & 0 & 0.0 & 1 \\
    Reptile-Head-Neck & 971 & 644 & 66.3 & 1 & 0.1 & 2 & & Reptile-Head-Hood & 47 & 40 & 85.1 & 0 & 0.0 & 1 \\
    Snake-Head-Forehead & 982 & 974 & 99.2 & 1 & 0.1 & 2 & & Reptile-Head-Tongue & 35 & 31 & 88.6 & 0 & 0.0 & 1 \\
    Fish-Torso-Dorsal Surface & 1,016 & 938 & 92.3 & 1 & 0.1 & 2 & & Reptile-Torso-Back & 874 & 817 & 93.5 & 0 & 0.0 & 1 \\
    Snake-Torso-Back & 1,173 & 802 & 68.4 & 1 & 0.1 & 2 & & Reptile-Torso-Belly & 615 & 599 & 97.4 & 0 & 0.0 & 1 \\
    Aeroplane-Head-Nose Cone & 265 & 219 & 82.6 & 0 & 0.0 & 1 & & Reptile-Torso-Neck & 314 & 219 & 69.7 & 0 & 0.0 & 1 \\
    Aeroplane-Tail-Rudder & 81 & 35 & 43.2 & 0 & 0.0 & 1 & & Snake-Head-Hood & 58 & 40 & 69.0 & 0 & 0.0 & 1 \\
    Bicycle-Body-Parental Control Handle & 8 & 8 & 100.0 & 0 & 0.0 & 1 & & Snake-Head-Mouth & 637 & 583 & 91.5 & 0 & 0.0 & 1 \\
    Bicycle-Body-Stem & 221 & 211 & 95.5 & 0 & 0.0 & 1 & & Snake-Head-Tongue & 109 & 53 & 48.6 & 0 & 0.0 & 1 \\
    Biped-Head-Jaw & 1,043 & 871 & 83.5 & 0 & 0.0 & 1 & & Snake-Torso-Belly & 677 & 540 & 79.8 & 0 & 0.0 & 1 \\
    Biped-Head-Nose & 1,085 & 1,069 & 98.5 & 0 & 0.0 & 1 & & Snake-Torso-Rattler & 80 & 66 & 82.5 & 0 & 0.0 & 1 \\
    \midrule
    \multicolumn{7}{@{}l}{} & & All 60 categories & 29,335 & 24,727 & 84.3 & 305 & 1.1 & 6 \\
    \multicolumn{7}{@{}l}{} & & Other 111 categories & 52,755 & 38,610 & 73.2 & 20,643 & 40.6 & 42 \\
    \bottomrule
  \end{tabular*}
  \endgroup
\end{table*}
 
For the 60 subpart categories typically occurring once per object, Stage~1 merges all regions into one candidate instead. We identified these subpart categories based on their definitions, list them in Table~\ref{tab:supp_single_instance}, and mark them in Table~\ref{tab:supp_category_reference}. Table~\ref{tab:supp_single_instance} also tests this assumption against the outcomes of verification and correction. The assumption holds for 99\% of the semantic masks of these categories: only 305 of their 28,947 released semantic masks (1.1\%) have more than one instance, compared with 40.6\% in the other 111 subpart categories, and annotators accept 84.3\% of their semantic masks in verification, compared with 73.2\%. The exceptions occur in 24 of the 60 subpart categories and concentrate in four, in which some objects repeat the subpart: a tricycle with a tassel on each handlebar end (Bicycle-Head-Tassel, 7 of 13 semantic masks), an aircraft with several engines (Aeroplane-Engine-Cap, 29 of 58), an emergency vehicle with several sirens (Car-Body-Siren, 20 of 51), and a tandem bicycle with a chainring for each rider (Bicycle-Body-Chainring, 87 of 233). Annotators rejected all 305 of these semantic masks in verification, and correction split them into instances.

\begin{figure*}[tp]
    \centering
    \begin{minipage}[b]{0.655\textwidth}\centering
        \includegraphics[width=\linewidth]{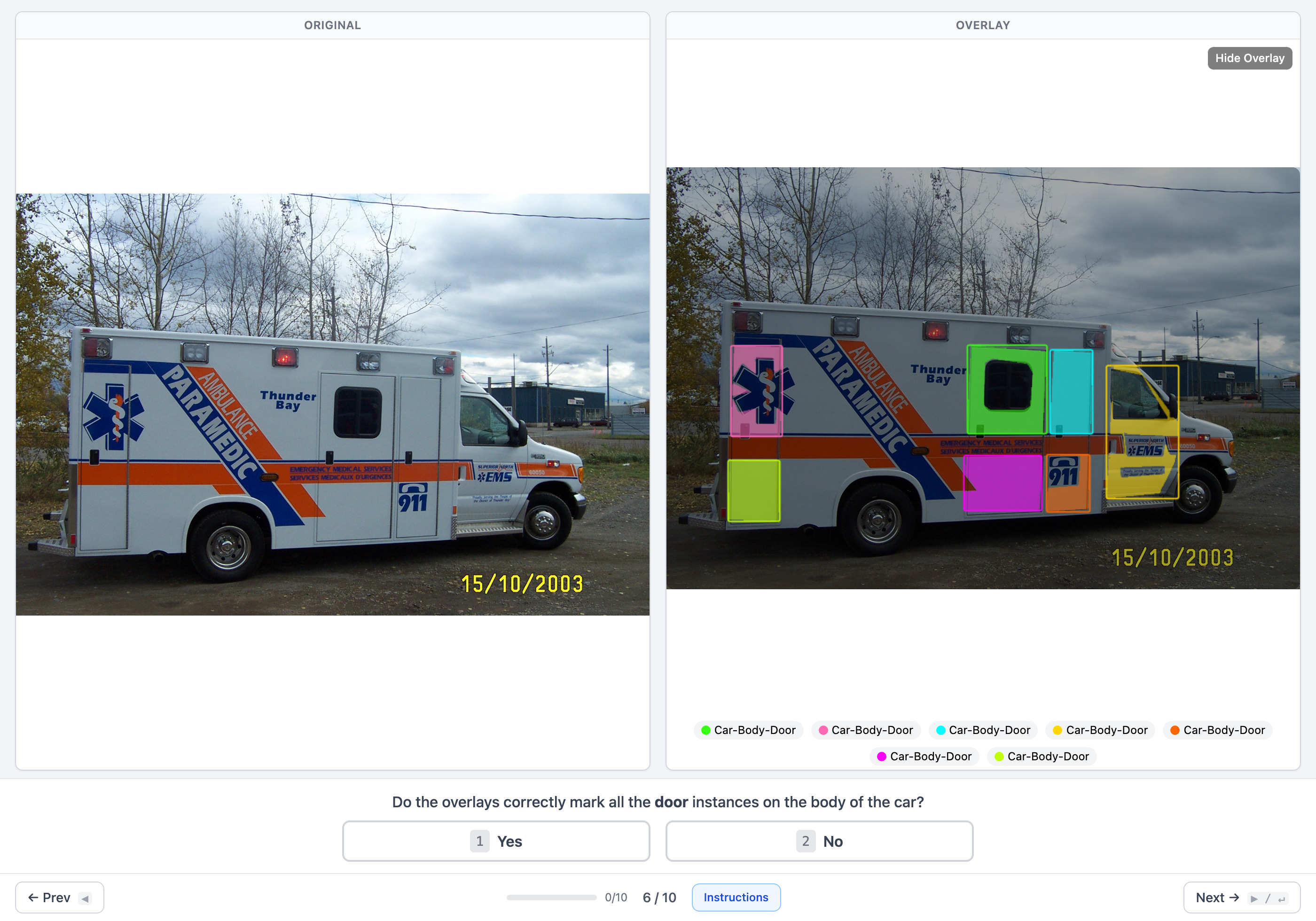}\\[2pt]
        {\small (a) Task}
    \end{minipage}\hfill
    \begin{minipage}[b]{0.325\textwidth}\centering
        \includegraphics[width=\linewidth]{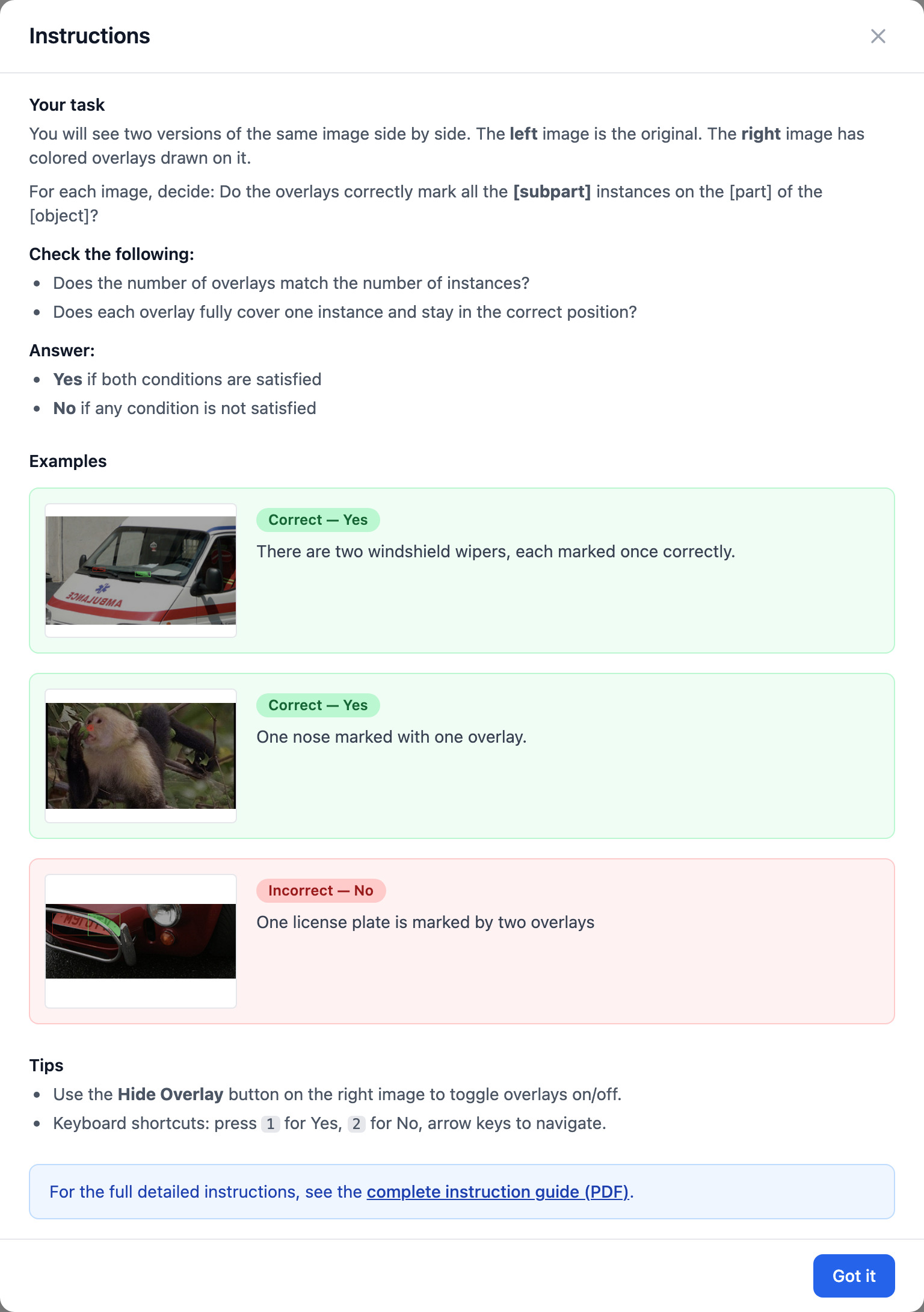}\\[2pt]
        {\small (b) Instructions}
    \end{minipage}
    \caption{\textbf{Verification interface.} (a) The image, its candidate instances, and the yes/no question for one semantic mask of Car-Body-Door; (b) the instructions, which annotators can open at any time.}\label{fig:supp_verification_interface}
\end{figure*}
\begin{figure*}[tp]
    \centering
    \includegraphics[width=\textwidth]{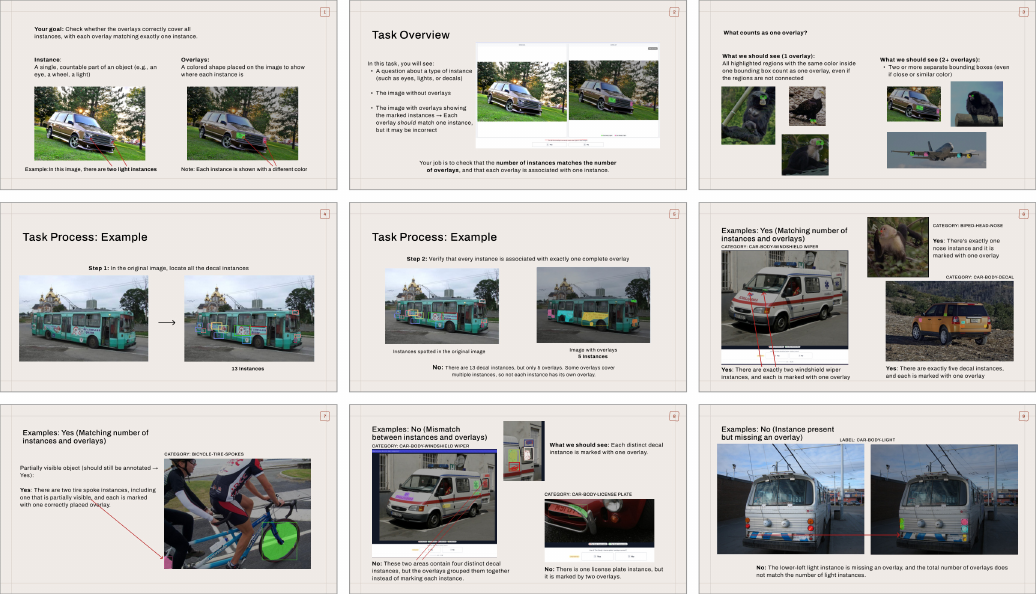}
    \caption{\textbf{Verification guide}, read left to right and top to bottom: definitions, task overview, what counts as one overlay, a worked example, and examples that call for \emph{Yes} and \emph{No}.}\label{fig:supp_verification_guide}
\end{figure*}

\emph{Stage 2: (Human) Verification.}
Figure~\ref{fig:supp_verification_interface} shows the verification interface. Each task contains up to ten semantic masks, which annotators review one at a time. The left panel shows the image, and the right panel overlays the candidate instances, each with its own color and bounding box, on a darkened copy; below them, the annotator answers the category-specific yes/no question of the main paper. The instructions reduce the decision to two checks: whether the number of overlays matches the number of instances, and whether each overlay covers exactly one instance. They link to a longer guide (Figure~\ref{fig:supp_verification_guide}) with a worked example and with partially visible, grouped, split, and missing instances. Before the main tasks, annotators passed a qualification task of ten semantic masks from the validation split, three with correct and seven with incorrect candidate instances, and had to answer all ten correctly.

\begin{figure*}[tp]
  \centering
  \includegraphics[width=\textwidth]{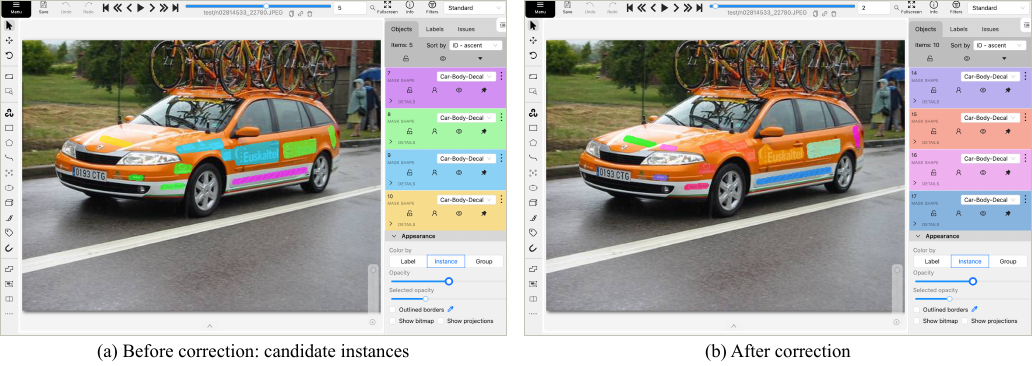}
  \caption{\textbf{Correction interface.} (a) Candidate instances of a rejected semantic mask of Car-Body-Decal; (b) the same image after correction.}\label{fig:supp_correction_interface}
\end{figure*}
\begin{figure*}[tp]
    \centering
    \includegraphics[width=\textwidth]{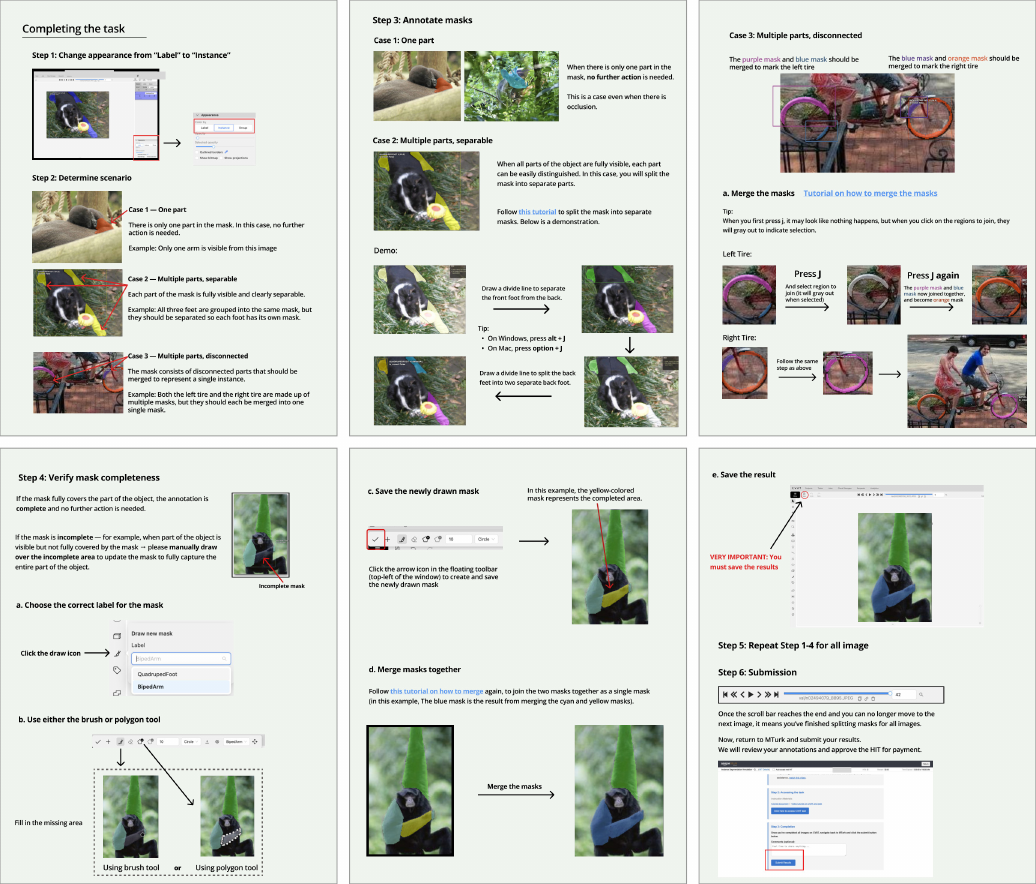}
    \caption{\textbf{Correction guide}: instance coloring, the three cases (one instance, separable instances, and fragments of one instance), splitting and merging masks, completing an instance, and submitting.}\label{fig:supp_correction_guide}
\end{figure*}

\emph{Stage 3: (Human) Correction.}
Figure~\ref{fig:supp_correction_interface} shows a correction task in CVAT~\cite{cvat}, which we host on an AWS EC2 instance. For each subpart category and split, we package the rejected semantic masks into tasks of at most 50 images, import their candidate instances as run-length-encoded masks, and assign each task to one annotator. Annotators color the masks by instance, split masks that cover several instances, merge fragments of one instance, complete boundaries with the brush and polygon tools, and add missing or remove incorrect masks; in Figure~\ref{fig:supp_correction_interface}, the five candidate instances of Car-Body-Decal become ten instances. The guide (Figure~\ref{fig:supp_correction_guide}) walks through these operations, and annotators first completed a qualification task of ten rejected semantic masks in CVAT.

\begin{figure}[tbp]
    \centering
    \includegraphics[width=\linewidth]{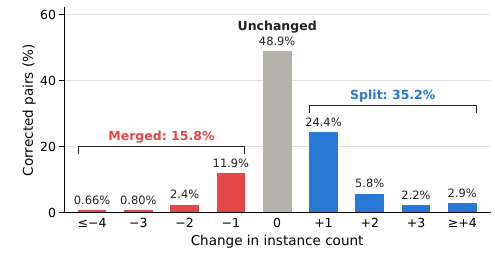}
    \caption{\textbf{Change in the number of instances through correction}, for the 16,394 corrected semantic masks.}\label{fig:supp_correction_counts}
\end{figure}
\begin{table}[tbp]
  \caption{Verification and correction by object category, in semantic masks. Correction: instances added or merged, masks refined, or semantic mask removed.}\label{tab:supp_verification_by_object}
  \centering
  \begingroup
  \footnotesize
  \setlength{\tabcolsep}{2pt}
  \renewcommand{\arraystretch}{1.10}
  \begin{tabular*}{\columnwidth}{@{\extracolsep{\fill}}lrrrrrrr@{}}
    \toprule
     & & \multicolumn{2}{c}{Verification} & \multicolumn{4}{c}{Correction} \\
    \cmidrule(lr){3-4}\cmidrule(l){5-8}
    \makecell[l]{Object\\category} & \makecell[r]{Semantic\\masks} & Accepted & (\%) & Added & Merged & Refined & Removed \\
    \midrule
    Aeroplane & 2,363 & 1,449 & 61.3 & 307 & 88 & 287 & 232 \\
    Bicycle & 6,874 & 4,225 & 61.5 & 624 & 1,113 & 823 & 89 \\
    Biped & 16,062 & 14,327 & 89.2 & 604 & 311 & 780 & 40 \\
    Bird & 10,178 & 8,113 & 79.7 & 326 & 26 & 1,462 & 251 \\
    Boat & 2,433 & 1,364 & 56.1 & 423 & 163 & 283 & 200 \\
    Bottle & 1,744 & 1,478 & 84.7 & 27 & 9 & 212 & 18 \\
    Car & 12,565 & 8,129 & 64.7 & 2,002 & 376 & 1,013 & 1,045 \\
    Fish & 11,845 & 9,586 & 80.9 & 267 & 193 & 1,425 & 374 \\
    Reptile & 11,991 & 9,485 & 79.1 & 1,116 & 282 & 1,013 & 95 \\
    Snake & 6,035 & 5,181 & 85.8 & 81 & 32 & 726 & 15 \\
    \midrule
    Total & 82,090 & 63,337 & 77.2 & 5,777 & 2,593 & 8,024 & 2,359 \\
    \bottomrule
  \end{tabular*}
  \endgroup
\end{table}
 
\paragraph{Annotation collection.}
Table~\ref{tab:supp_annotation_flow} follows the semantic masks and candidate instances through the three stages. Annotators accept 63,337 of the 82,090 semantic masks (77.2\%) in verification; correction then adds instances to 5,777 semantic masks, merges instances in 2,593 (Figure~\ref{fig:supp_correction_counts}), and keeps the number of instances in 8,024, most of which receive refined masks. Table~\ref{tab:supp_verification_by_object} gives these outcomes for each object category: acceptance ranges from 56.1\% for Boat to 89.2\% for Biped, and Car accounts for 2,002 of the 5,777 semantic masks with added instances. Correction also changes which pixels are annotated: the instances of an accepted semantic mask cover the same pixels as the SPIN~\cite{myers2024spin} mask (median IoU of 1.00), whereas for corrected semantic masks the median IoU is 0.52.

\begin{table}[tbp]
  \caption{Annotation effort per stage and estimated effort without instance proposals.}\label{tab:supp_annotation_effort}
  \centering
  \begingroup
  \footnotesize
  \setlength{\tabcolsep}{2pt}
  \renewcommand{\arraystretch}{1.10}
  \begin{tabular*}{\columnwidth}{@{\extracolsep{\fill}}lrrrr@{}}
    \toprule
    Stage & Annotators & Tasks & \makecell[r]{Semantic\\masks} & \makecell[r]{Person-\\hours} \\
    \midrule
    Stage 2: Verification & 4 & 8,219 & 82,090 & 112 \\
    Stage 3: Correction & 5 & 665 & 17,672 & 336 \\
    Total & --- & --- & --- & 448 \\
    \midrule
    \multicolumn{5}{@{}l}{\textcolor{black!65}{\emph{Estimate without instance proposals (68 seconds per semantic mask)}}} \\
    \multicolumn{3}{@{}l}{Correctly split: manual splitting needed} & 12,781 & $+$241 \\
    \multicolumn{3}{@{}l}{Over-split: no merging needed} & 2,593 & $-$49 \\
    \multicolumn{3}{@{}l}{Hours saved by instance proposals} & --- & 192 \\
    \multicolumn{3}{@{}l}{Total without instance proposals} & --- & 640 \\
    \multicolumn{3}{@{}l}{Reduction with instance proposals (\%)} & --- & 30 \\
    \bottomrule
  \end{tabular*}
  \endgroup
\end{table}
 
Table~\ref{tab:supp_annotation_effort} gives the effort of each stage, 112 person-hours for verification and 336 for correction, and the estimate of the effort that instance proposals save. The estimate uses the average correction time, 336 person-hours for 17,672 semantic masks, or 68 seconds per semantic mask. Without instance proposals, annotators would have to split by hand the 12,781 semantic masks that Stage~1 splits correctly, but would not have to merge the 2,593 semantic masks that Stage~1 over-splits. Assuming 68 seconds for each of these semantic masks and the same verification effort, instance proposals save
\begin{equation*}
  (12{,}781 - 2{,}593) \times 68\,\text{s} \approx 192\ \text{person-hours},
\end{equation*}
which is 30\% of the $448 + 192 = 640$ person-hours that the annotation would take without them.

\begin{table}[tbp]
  \caption{Size of the \dataset{} splits.}\label{tab:supp_splits}
  \centering
  \begingroup
  \footnotesize
  \setlength{\tabcolsep}{2pt}
  \renewcommand{\arraystretch}{1.10}
  \begin{tabular*}{\columnwidth}{@{\extracolsep{\fill}}lrrrr@{}}
    \toprule
    Split & Images & Semantic masks & Instances & Subpart categories \\
    \midrule
    Train & 7,792 & 67,984 & 95,063 & 171 \\
    Val & 458 & 3,858 & 5,322 & 161 \\
    Test & 920 & 7,889 & 11,083 & 169 \\
    \midrule
    Total & 9,170 & 79,731 & 111,468 & 171 \\
    \bottomrule
  \end{tabular*}
  \endgroup
\end{table}
 
\paragraph{Dataset splits.}
We keep the training, validation, and test splits of SPIN~\cite{myers2024spin}, which allocate 85\%, 5\%, and 10\% of the images. Table~\ref{tab:supp_splits} gives the size of each split. The test split contains 920 images with 11,083 instances. Two of the 171 subpart categories, Bicycle-Body-Parental Control Handle and Reptile-Torso-Dorsal fin, have no test instances; their 8 and 19 instances are all in the training split.

\section{Dataset analysis}\label{sec:supp_dataset_analysis}
We provide finer-grained insights for the analyses of Section~3.2 of the main paper, extending from the whole dataset to each object category and each of the 171 subpart categories. As in the main paper, we compare \dataset{} with PIN++~\cite{li2024partimagenetpp} on the images that both datasets contain.

\begin{table*}[tp]
  \caption{Identifying subpart instances in each dataset. ADE20K~\cite{zhou2019semantic} counts cover its training and validation sets.}\label{tab:supp_subpart_definition}
  \centering
  \begingroup
  \footnotesize
  \setlength{\tabcolsep}{2pt}
  \renewcommand{\arraystretch}{1.10}
  \begin{tabular*}{\textwidth}{@{\extracolsep{\fill}}l>{\raggedright\arraybackslash}p{0.42\textwidth}>{\raggedright\arraybackslash}p{0.19\textwidth}rrr@{}}
    \toprule
    Dataset & Subpart category & Subpart instance & \# Instances & \# Images & \# Categories \\
    \midrule
    PIN++~\cite{li2024partimagenetpp} & Class-specific child label of a part in the declared inclusion relations; a relation root is the whole object if it is the class's only root or its subtree covers at least 90\% of all annotations & Each mask record & 17,160 & 8,326 & 111 \\
    ADE20K~\cite{zhou2019semantic} & Full object--part--subpart path through parent links (\texttt{part\_level=2}) & Each annotated instance & 32,963 & 4,442 & 480 \\
    \dataset{} & Full Object-Part-Subpart label & Each instance mask & 111,468 & 9,170 & 171 \\
    \bottomrule
  \end{tabular*}
  \endgroup
\end{table*}
 
\paragraph{Identifying subpart instances.}
A comparison across datasets requires the same unit in each. Table~\ref{tab:supp_subpart_definition} states, for PIN++~\cite{li2024partimagenetpp}, ADE20K~\cite{zhou2019semantic}, and \dataset{}, which annotations we count as subpart categories and what we count as one subpart instance. In \dataset{}, each instance mask of a full Object-Part-Subpart label is one subpart instance.

\begin{table}[tbp]
  \caption{\dataset{} by object category. Per image: mean number of subpart instances per image.}\label{tab:supp_object_categories}
  \centering
  \begingroup
  \footnotesize
  \setlength{\tabcolsep}{2pt}
  \renewcommand{\arraystretch}{1.10}
  \begin{tabular*}{\columnwidth}{@{\extracolsep{\fill}}lrrrrrr@{}}
    \toprule
    \makecell[l]{Object\\category} & Images & \makecell[r]{Part\\categories} & \makecell[r]{Subpart\\categories} & \makecell[r]{Semantic\\masks} & Instances & \makecell[r]{Per\\image} \\
    \midrule
    Aeroplane & 311 & 5 & 16 & 2,131 & 3,649 & 11.7 \\
    Bicycle & 632 & 3 & 27 & 6,785 & 10,506 & 16.6 \\
    Biped & 1,200 & 4 & 22 & 16,022 & 20,483 & 17.1 \\
    Bird & 1,200 & 3 & 13 & 9,927 & 11,191 & 9.3 \\
    Boat & 559 & 2 & 10 & 2,233 & 4,366 & 7.8 \\
    Bottle & 482 & 2 & 6 & 1,726 & 1,790 & 3.7 \\
    Car & 1,186 & 3 & 29 & 11,520 & 22,542 & 19.0 \\
    Fish & 1,200 & 4 & 14 & 11,471 & 12,656 & 10.5 \\
    Reptile & 1,200 & 3 & 23 & 11,896 & 17,729 & 14.8 \\
    Snake & 1,200 & 2 & 11 & 6,020 & 6,556 & 5.5 \\
    \midrule
    Total & 9,170 & 31 & 171 & 79,731 & 111,468 & 12.2 \\
    \bottomrule
  \end{tabular*}
  \endgroup
\end{table}
 
\paragraph{Global statistics.}
Table~\ref{tab:supp_object_categories} breaks the dataset down by object category. Car and Biped contribute the most subpart instances (22,542 and 20,483) and Bottle the fewest (1,790). Density varies as widely: a Car image contains 19.0 subpart instances on average and a Bottle image 3.7, since 46.7\% of the semantic masks of Car contain more than one instance, compared with 2.8\% of those of Bottle (Table~\ref{tab:supp_category_reference}).

\begin{table}[tbp]
  \caption{Subpart instances on the images shared by \dataset{} and PIN++~\cite{li2024partimagenetpp}.}\label{tab:supp_shared_images}
  \centering
  \begingroup
  \footnotesize
  \setlength{\tabcolsep}{2pt}
  \renewcommand{\arraystretch}{1.10}
  \begin{tabular*}{\columnwidth}{@{\extracolsep{\fill}}lrrr@{}}
    \toprule
    Shared images & Images & PIN++ & \textbf{\dataset{}} \\
    \midrule
    All & 3,604 & 186 & \textbf{47,808} \\
    \makecell[l]{In the 16 ImageNet classes\\with PIN++ subparts} & 107 & 186 & \textbf{1,643} \\
    \bottomrule
  \end{tabular*}
  \endgroup
\end{table}
 \begin{figure*}[tp]
  \centering
  \includegraphics[width=\textwidth]{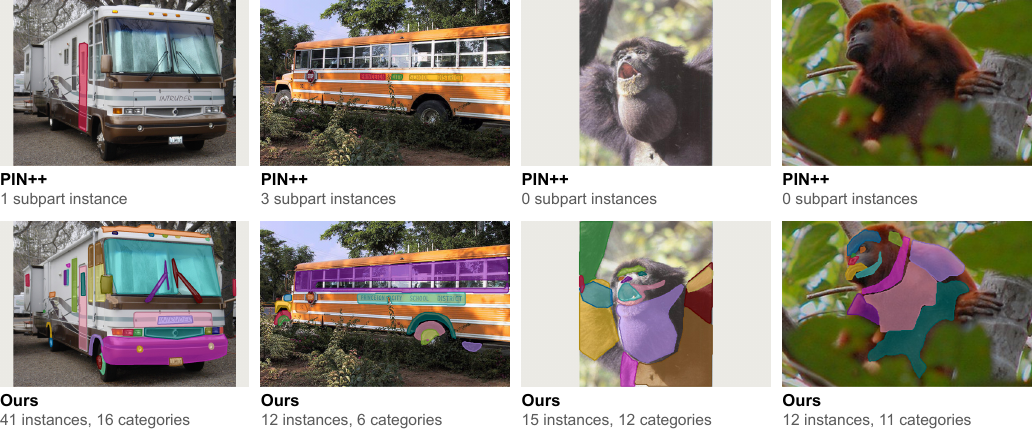}
  \caption{\textbf{Subpart instances in PIN++~\cite{li2024partimagenetpp} and \dataset{} on the same images.} Top: PIN++; bottom: \dataset{}. The left two images belong to the 16 classes in which PIN++ annotates subparts.}\label{fig:supp_examples_shared_images}
\end{figure*}

Table~\ref{tab:supp_shared_images} compares \dataset{} with PIN++~\cite{li2024partimagenetpp} on the 3,604 images that both contain: \dataset{} annotates 47,808 subpart instances on these images and PIN++ 186. Most of this difference comes from coverage. PIN++ annotates subparts in only 16 of the 112 ImageNet~\cite{deng2009imagenet} classes that appear in \dataset{}, which contain 107 of the shared images, and on these 107 images \dataset{} still annotates almost nine times as many instances (1,643). Figure~\ref{fig:supp_examples_shared_images} shows two of the 107 images and two of the other 3,497, sampled with a fixed seed; on the recreational vehicle, for example, PIN++ marks one door and \dataset{} 41 instances of 16 subpart categories.

\begin{table}[tbp]
  \caption{Statistics behind the box plots that compare subpart instances across datasets. $N$ counts images, subpart categories, or instances.}\label{tab:supp_boxplot_stats}
  \centering
  \begingroup
  \footnotesize
  \setlength{\tabcolsep}{2pt}
  \renewcommand{\arraystretch}{1.10}
  \begin{tabular*}{\columnwidth}{@{\extracolsep{\fill}}lrrrrrrr@{}}
    \toprule
    & & & \multicolumn{5}{c}{Percentile} \\
    \cmidrule(l){4-8}
    Dataset & $N$ & Mean & 5th & 25th & Median & 75th & 95th \\
    \midrule
    \multicolumn{8}{@{}l}{\textcolor{black!65}{\emph{Instances per image}}} \\
    PIN++~\cite{li2024partimagenetpp} & 8,326 & 2.1 & 1 & 1 & 2 & 2 & 5 \\
    ADE20K~\cite{zhou2019semantic} & 4,442 & 7.4 & 1 & 2 & 5 & 9 & 23 \\
    \textbf{\dataset{}} & 9,170 & 12.2 & 2 & 6 & 11 & 17 & 25 \\
    \addlinespace[3pt]
    \multicolumn{8}{@{}l}{\textcolor{black!65}{\emph{Instances per category}}} \\
    PIN++~\cite{li2024partimagenetpp} & 111 & 154.6 & 52.5 & 93.0 & 116.0 & 185.0 & 361.0 \\
    ADE20K~\cite{zhou2019semantic} & 480 & 68.7 & 1.0 & 2.0 & 4.5 & 21.0 & 365.8 \\
    \textbf{\dataset{}} & 171 & 651.9 & 37.5 & 173.0 & 575.0 & 978.0 & 1,668.0 \\
    \addlinespace[3pt]
    \multicolumn{8}{@{}l}{\textcolor{black!65}{\emph{Mask area (pixels)}}} \\
    PIN++~\cite{li2024partimagenetpp} & 17,160 & 5,125 & 56 & 299 & 971 & 3,194 & 18,950 \\
    ADE20K~\cite{zhou2019semantic} & 32,943 & 3,321 & 17 & 106 & 459 & 2,125 & 13,311 \\
    \textbf{\dataset{}} & 111,468 & 2,851 & 30 & 158 & 546 & 1,868 & 10,278 \\
    \addlinespace[3pt]
    \multicolumn{8}{@{}l}{\textcolor{black!65}{\emph{Mask / object area (\%)}}} \\
    PIN++~\cite{li2024partimagenetpp} & 17,160 & 5.93 & 0.19 & 0.80 & 2.34 & 6.17 & 23.30 \\
    ADE20K~\cite{zhou2019semantic} & 32,943 & 3.67 & 0.07 & 0.23 & 0.77 & 3.43 & 17.94 \\
    \textbf{\dataset{}} & 111,468 & 5.35 & 0.11 & 0.53 & 1.71 & 5.20 & 21.34 \\
    \bottomrule
  \end{tabular*}
  \endgroup
\end{table}
\begin{table}[tbp]
  \caption{Parts with at least one annotated subpart. Parts: image--part pairs for PIN++~\cite{li2024partimagenetpp} and \dataset{}, and part instances for ADE20K~\cite{zhou2019semantic}.}\label{tab:supp_parts_with_subparts}
  \centering
  \begingroup
  \footnotesize
  \setlength{\tabcolsep}{2pt}
  \renewcommand{\arraystretch}{1.10}
  \begin{tabular*}{\columnwidth}{@{\extracolsep{\fill}}lrrr@{}}
    \toprule
    Dataset & Parts & With a subpart & Share (\%) \\
    \midrule
    PIN++~\cite{li2024partimagenetpp} & 249,552 & 8,972 & 3.6 \\
    ADE20K~\cite{zhou2019semantic} & 159,555 & 18,682 & 11.7 \\
    \addlinespace[2pt]
    \textbf{\dataset{}} & 28,775 & 24,120 & \textbf{83.8} \\
    \bottomrule
  \end{tabular*}
  \endgroup
\end{table}
 
\paragraph{Subpart instance counts per image.}
Table~\ref{tab:supp_boxplot_stats} gives the statistics behind the box plots of the main paper. The middle half of the images of \dataset{} contains 6 to 17 subpart instances, compared with 2 to 9 for ADE20K~\cite{zhou2019semantic} and 1 to 2 for PIN++~\cite{li2024partimagenetpp}, and the median subpart category of \dataset{} has 575 instances, compared with 4.5 for ADE20K and 116 for PIN++. Table~\ref{tab:supp_parts_with_subparts} gives the counts behind the share of annotated parts that have an annotated subpart: 83.8\% in \dataset{}, 11.7\% in ADE20K, and 3.6\% in PIN++.

\begin{figure*}[tp]
  \centering
  \includegraphics[width=\textwidth]{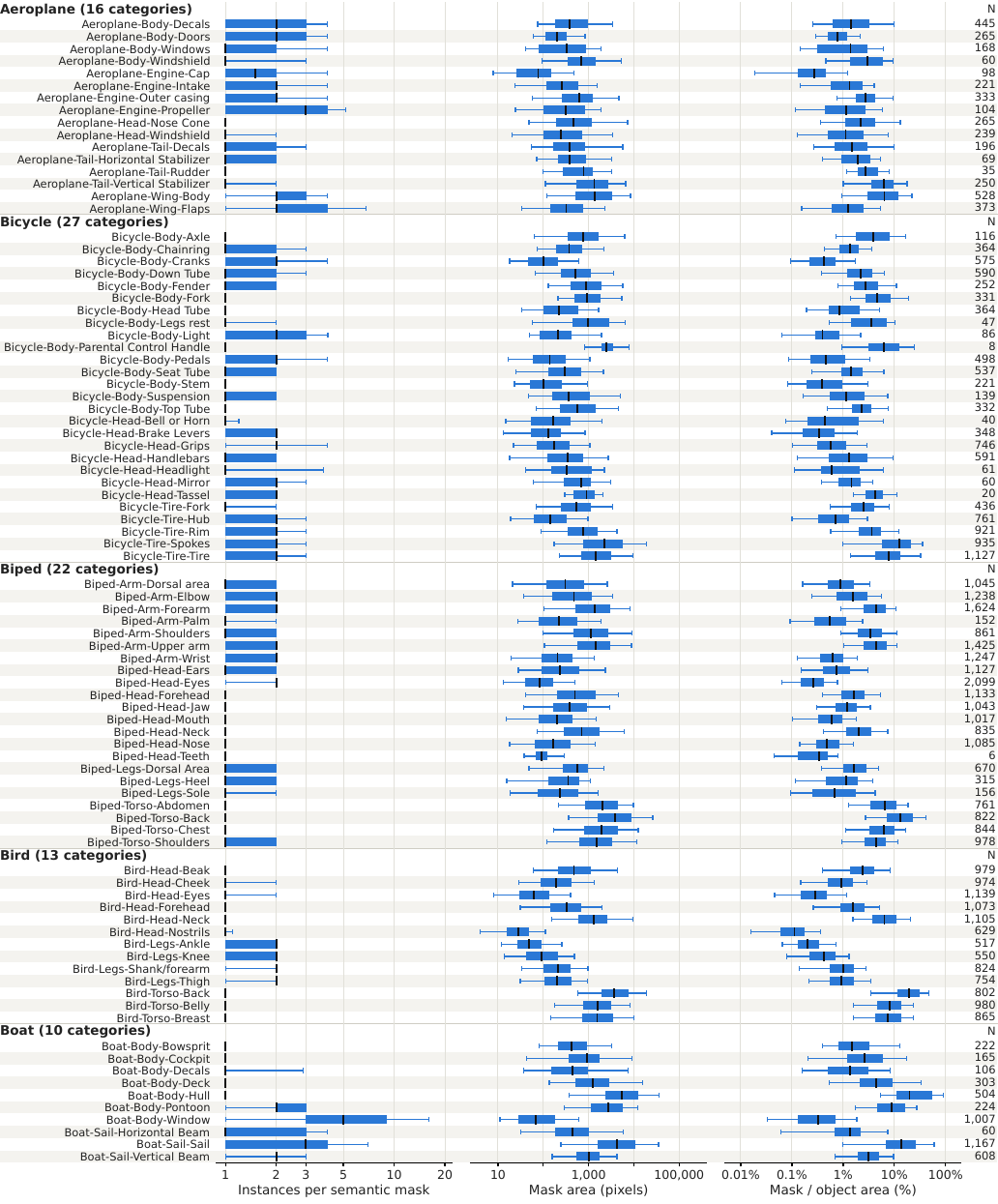}
  \caption{\textbf{Instances per semantic mask, mask area, and relative mask area for each subpart category}, Aeroplane to Boat. Boxes span the 25th to 75th percentiles and whiskers the 5th to 95th; all axes are logarithmic, and N counts instances.}\label{fig:supp_category_boxplots}
\end{figure*}

\begin{figure*}[tp]
  \centering
  \includegraphics[width=\textwidth]{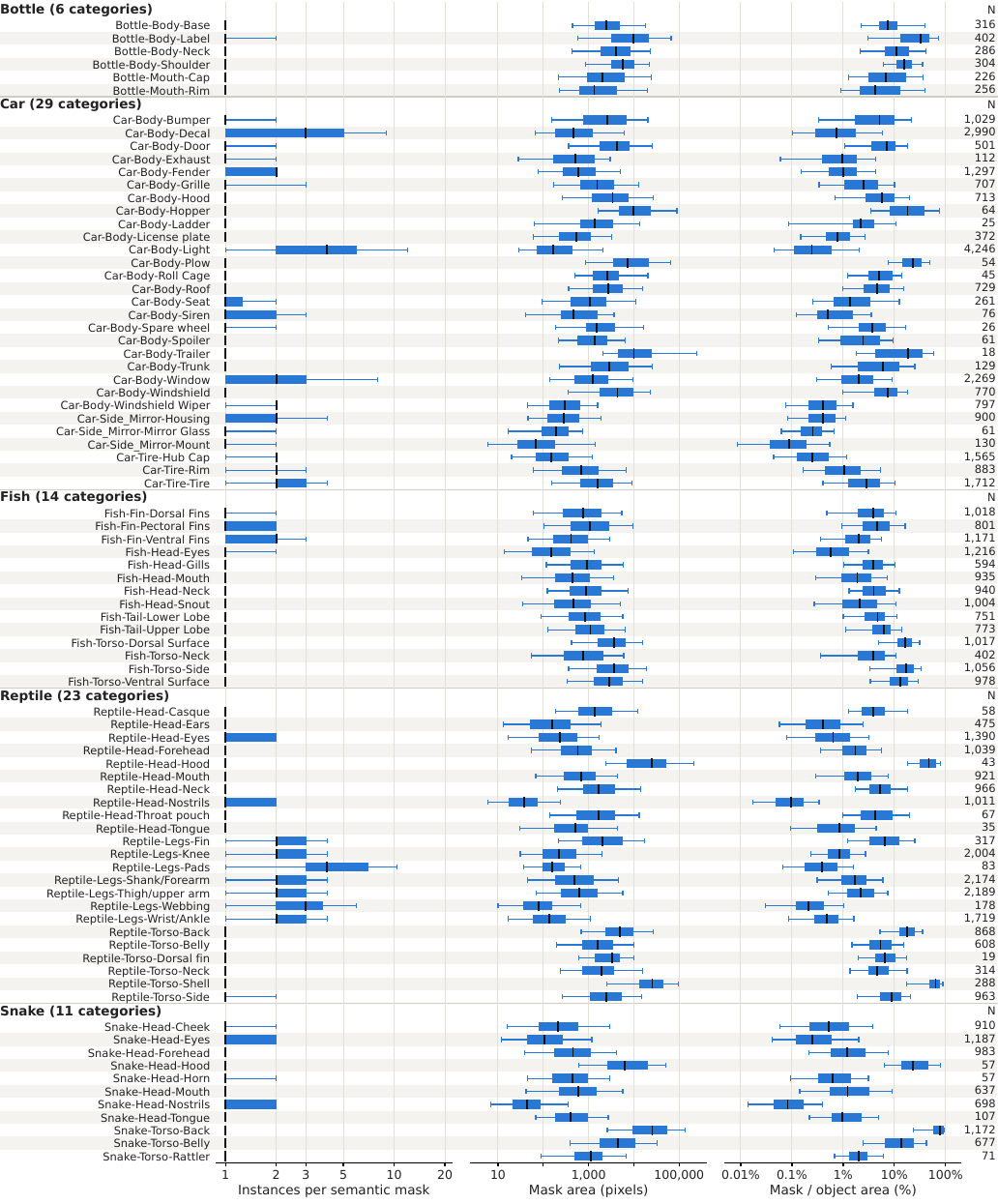}
  \caption{\textbf{Instances per semantic mask, mask area, and relative mask area for each subpart category} (continued), Bottle to Snake.}\label{fig:supp_category_boxplots_2}
\end{figure*}

\paragraph{Number of instances per subpart category.}
The left panels of Figures~\ref{fig:supp_category_boxplots} and~\ref{fig:supp_category_boxplots_2} show the number of instances per semantic mask for each subpart category, and Table~\ref{tab:supp_category_reference} lists the counts. The number of instances per category is long-tailed, from 4,246 for Car-Body-Light to 6 for Biped-Head-Teeth: the median category has 575 instances, 39 categories have at least 1,000, and 31 have fewer than 100. Repetition varies as much. Of the 171 categories, 49 have multiple instances in at least half of their semantic masks and 40 never do. Boat-Body-Window repeats the most, with 7.0 instances per semantic mask on average and up to 42, followed by Reptile-Legs-Pads (4.9) and Car-Body-Light (4.6). Correction also found repeated instances in 24 of the 60 subpart categories that Stage~1 keeps as single instances.

\paragraph{Size of subpart instances.}
The middle and right panels of Figures~\ref{fig:supp_category_boxplots} and~\ref{fig:supp_category_boxplots_2} show the instance areas in pixels and relative to the object. Median areas span three orders of magnitude, from 28 pixels for Bird-Head-Nostrils to 25,552 for Reptile-Torso-Shell, and 63.3\% of all instances are smaller than $32^2$ pixels. Relative to the object, the median instance of Snake-Head-Nostrils covers 0.08\% of the object and that of Snake-Torso-Back 77.5\%.

\begin{figure*}[t]
  \centering
  \includegraphics[width=\textwidth]{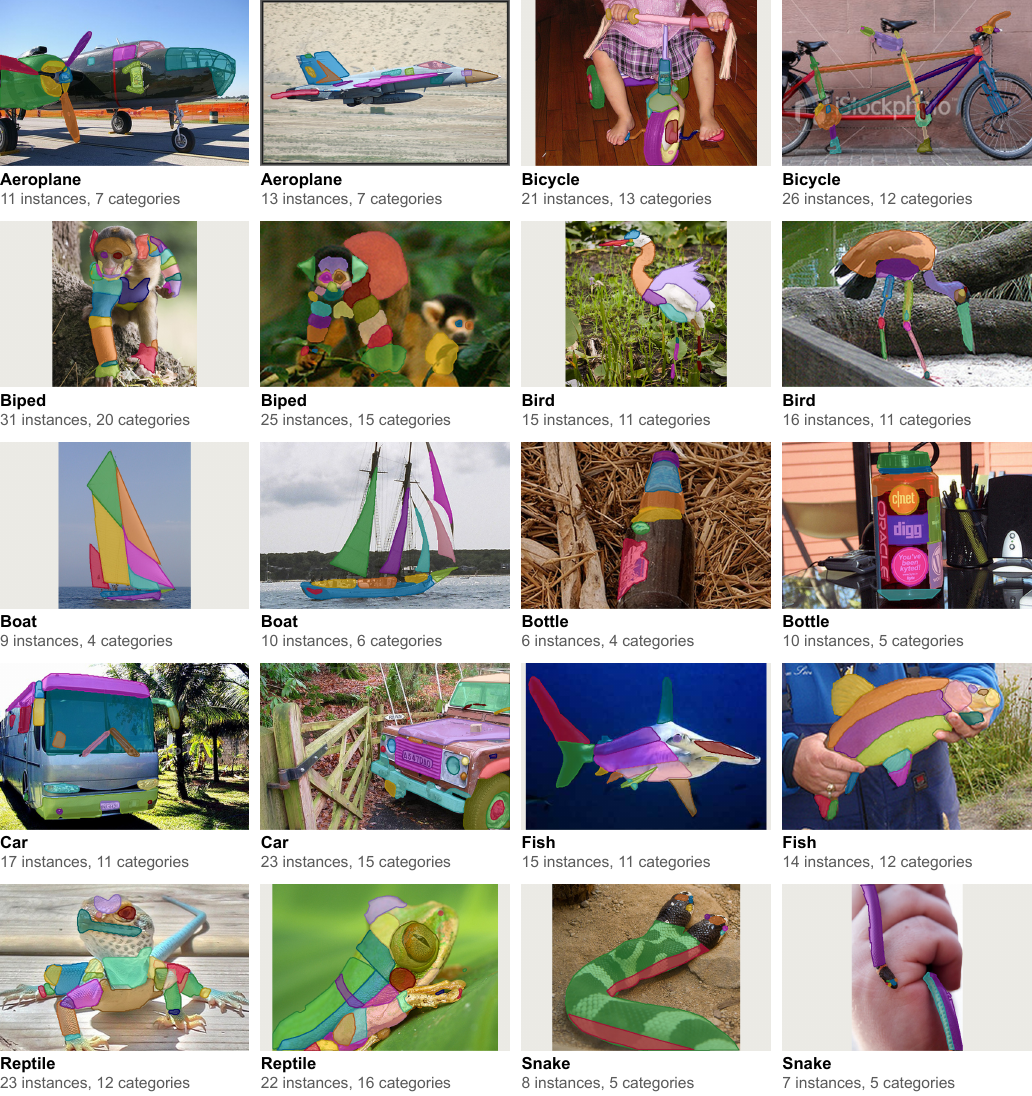}
  \caption{\textbf{Examples of subpart instances in \dataset{}}, two images per object category. Each color marks one instance; under each image are its numbers of instances and subpart categories.}\label{fig:supp_examples_annotations}
\end{figure*}

\paragraph{Examples.}
Figure~\ref{fig:supp_examples_annotations} shows two annotated images for each of the 10 object categories, sampled with a fixed seed among the images that have a subpart category with at least three instances and at least the median number of subpart categories of their object category. The examples range from 6 instances of 4 subpart categories on a Bottle to 31 instances of 20 subpart categories on a Biped.

\section{Open-vocabulary instance segmentation}\label{sec:supp_open_vocab}
We give the models, prompts, and metrics of Section~4.1 of the main paper, results at every hierarchy level and for every model, and the per-category effect of fine-tuning.

\begin{table*}[tp]
  \caption{Open-vocabulary instance segmentation models: language model, prompt at each level (wordings in Table~\ref{tab:supp_prompt_wordings}), and score threshold $\tau$. $^\diamond$Queried only on subparts present in the image.}\label{tab:supp_models_open_vocab}
  \centering
  \begingroup
  \footnotesize
  \setlength{\tabcolsep}{4pt}
  \renewcommand{\arraystretch}{1.10}
  \begin{tabular*}{\textwidth}{@{\extracolsep{\fill}}llllll@{}}
    \toprule
     & & \multicolumn{3}{c}{Prompt} & \\
    \cmidrule(lr){3-5}
    Method & Language model & Object & Part & Subpart & $\tau$ \\
    \midrule
    \multicolumn{6}{@{}l}{\textcolor{black!65}{\emph{Noun-phrase prompts}}} \\
    SAM3~\cite{carion2025sam} & PE text encoder & Noun phrase & Noun phrase & Noun phrase & 0.4 \\
    SAM3.1~\cite{meta_sam31} & PE text encoder & Noun phrase & Noun phrase & Noun phrase & 0.4 \\
    SAM3-I~\cite{li2025sam3i} & PE text encoder & Noun phrase & Noun phrase & Noun phrase & 0.5 \\
    \midrule
    \multicolumn{6}{@{}l}{\textcolor{black!65}{\emph{Instruction-following prompts}}} \\
    Qwen3-VL$\rightarrow$SAM3~\cite{bai2025qwen3vltechnicalreport,carion2025sam} & Qwen3-VL 8B & Locate & Locate & Locate & 0.5 \\
    InstructSAM~\cite{yuan2026instructsam} & Qwen3-VL 2B & Locate & Segment every & Segment every & 0.5 \\
    SetCon~\cite{zhang2026setcon} & Qwen3-VL 8B & Segment every & Segment every & Locate & 0.5 \\
    Sa2VA~\cite{sa2va} & Qwen3-VL 4B & Segment every & Locate & Segment every & 0.5 \\
    SAMTok~\cite{zhou2026samtok} & Qwen3-VL 4B & Segment every & Locate & Locate & 0.5 \\
    GLaMM~\cite{rasheed2024glamm} & Vicuna 7B & Locate & Please segment & Locate & 0.5 \\
    LISA~\cite{lai2024lisa} & LLaVA 7B & Locate & Locate & Locate & 0.5 \\
    GPT-6 Astra$^\diamond$~\cite{openai2026gpt6astra} & Proprietary & --- & --- & Polygons & 0.5 \\
    \bottomrule
  \end{tabular*}
  \endgroup
\end{table*}
\begin{table*}[tp]
  \caption{Prompt wordings, with the example of Bird-Head-Beak. Noun phrases add the part name only when a subpart name is shared by two parts of an object category.}\label{tab:supp_prompt_wordings}
  \centering
  \begingroup
  \footnotesize
  \setlength{\tabcolsep}{4pt}
  \renewcommand{\arraystretch}{1.10}
  \begin{tabular}{@{}lp{0.36\textwidth}p{0.25\textwidth}p{0.20\textwidth}@{}}
    \toprule
    Prompt & Subpart & Part & Object \\
    \midrule
    Noun phrase & beak & bird head & bird \\
    Locate~\cite{myers2024spin} & Can you please locate the beak of the bird in the image? & Can you please locate the head of the bird in the image? & Can you please locate the bird in the image? \\
    Segment every & Segment every beak of the bird's head in this image. & Segment every head of the bird in this image. & Segment every bird in this image. \\
    Please segment~\cite{myers2024spin} & Please segment the beak of the bird in this image. & Please segment the head of the bird in this image. & Please segment the bird in this image. \\
    Polygons & Segment every visible instance of the beak of the bird's head in this image. & --- & --- \\
    \bottomrule
  \end{tabular}
  \endgroup
\end{table*}
 
\paragraph{Models.}
Table~\ref{tab:supp_models_open_vocab} lists the 11 zero-shot methods and Table~\ref{tab:supp_prompt_wordings} the prompt wordings; each model receives one prompt per level. The three noun-phrase models, SAM3~\cite{carion2025sam}, SAM3.1~\cite{meta_sam31}, and SAM3-I~\cite{li2025sam3i}, share the same text encoder. Five of the seven open-weight instruction-following models build on Qwen3-VL~\cite{bai2025qwen3vltechnicalreport}, with 2B to 8B parameters, while GLaMM~\cite{rasheed2024glamm} and LISA~\cite{lai2024lisa} use other 7B language models. Every model except SAM3~\cite{carion2025sam} and SAM3.1~\cite{meta_sam31} ($\tau=0.4$) uses $\tau=0.5$. Five models receive different instructions at different levels, e.g., InstructSAM~\cite{yuan2026instructsam} receives Locate for objects and Segment every for parts and subparts. GPT-6 Astra~\cite{openai2026gpt6astra} receives only subpart prompts.

Table~\ref{tab:supp_prompt_wordings} shows the five prompt types for Bird-Head-Beak. A subpart noun phrase names only the subpart (``beak'') and adds the part name only when two parts of an object category share a subpart name. Locate and Please segment, which follow SPIN~\cite{myers2024spin}, name the subpart and its object in the singular (``the beak of the bird''), whereas Segment every also names the parent part and asks for every instance (``every beak of the bird's head''). The Polygons wording, used only for GPT-6 Astra~\cite{openai2026gpt6astra}, asks for ``every visible instance.''

\begin{table}[tbp]
  \caption{Subpart results (\%) for every candidate prompt of the six models evaluated with more than one. $^*$Reported in the main paper: the candidate with the highest test F1.}\label{tab:supp_prompt_candidates}
  \centering
  \begingroup
  \footnotesize
  \setlength{\tabcolsep}{2pt}
  \renewcommand{\arraystretch}{1.10}
  \begin{tabular*}{\columnwidth}{@{\extracolsep{\fill}}llrrr@{}}
    \toprule
    Method & Prompt & mAP & F1 & gIoU \\
    \midrule
    \multirow{2}{*}{InstructSAM~\cite{yuan2026instructsam}} & Locate & 1.1 & 4.0 & 30.6 \\
     & Segment every$^*$ & 3.1 & 8.7 & 43.2 \\
    \multirow{2}{*}{SetCon~\cite{zhang2026setcon}} & Locate$^*$ & 2.9 & 10.7 & 21.5 \\
     & Segment every & 2.9 & 9.5 & 32.3 \\
    \multirow{2}{*}{Sa2VA~\cite{sa2va}} & Locate & 0.9 & 5.0 & 8.9 \\
     & Segment every$^*$ & 1.1 & 6.0 & 11.1 \\
    \multirow{2}{*}{SAMTok~\cite{zhou2026samtok}} & Locate$^*$ & 1.4 & 8.5 & 19.8 \\
     & Segment every & 1.1 & 6.4 & 9.1 \\
    \multirow{2}{*}{GLaMM~\cite{rasheed2024glamm}} & Locate$^*$ & 1.2 & 5.5 & 8.7 \\
     & Please segment & 1.1 & 5.4 & 8.6 \\
    \multirow{3}{*}{SAM3-I~\cite{li2025sam3i}} & Noun phrase$^*$ & 9.1 & 29.3 & 55.5 \\
     & Locate & 5.9 & 15.0 & 20.6 \\
     & Segment every & 6.3 & 15.5 & 21.4 \\
    \bottomrule
  \end{tabular*}
  \endgroup
\end{table}
 
For SAM3~\cite{carion2025sam} and SAM3.1~\cite{meta_sam31}, we select the noun phrase and the score threshold on the validation split from 22 candidate wordings. For the six models evaluated with more than one prompt, we report, at each level, the prompt with the highest test F1 (all candidates in Table~\ref{tab:supp_prompt_candidates}); among the instruction-following models, this choice changes subpart F1 by at most 4.7 percentage points. Table~\ref{tab:supp_prompt_candidates} shows that no instruction is best for every model: Segment every gives the higher F1 for InstructSAM~\cite{yuan2026instructsam} (8.7\% versus 4.0\%) and Sa2VA~\cite{sa2va} (6.0\% versus 5.0\%), and Locate for SetCon~\cite{zhang2026setcon} (10.7\% versus 9.5\%) and SAMTok~\cite{zhou2026samtok} (8.5\% versus 6.4\%). Because we select by F1, the reported prompt can have lower gIoU; SetCon~\cite{zhang2026setcon} reaches 32.3\% gIoU with Segment every but 21.5\% with Locate. The prompt type matters most for SAM3-I~\cite{li2025sam3i}, which reaches 29.3\% F1 with its noun phrase against 15.0\% and 15.5\% with the two instructions. This comparison within one model is consistent with the finding of Section~4.1 of the main paper that the noun-phrase models segment subparts better than the instruction-following models, but the prompts also differ in naming the parent and in asking for every instance, so it does not isolate the effect of the prompt form.

We prompt GPT-6 Astra~\cite{openai2026gpt6astra} (version 2026-09-03 through Azure OpenAI, high reasoning effort) once per image--subpart pair and keep the returned polygons with a confidence of at least 0.5. The provider's content filter blocked 20 prompts on two images, which count as returning no mask.

\begin{table*}[tp]
  \caption{Fine-tuning settings. Training time: measured on the listed GPUs. The estimate for one A100 (40\,GB) is four times the time on four A100s (40\,GB), measured with the same settings for SAM3-FT~\cite{carion2025sam} and computed from the time per iteration of the run with 50\% of the training images for PartGLEE-FT~\cite{li2024partglee}.}\label{tab:supp_finetuning_settings}
  \centering
  \begingroup
  \scriptsize
  \setlength{\tabcolsep}{2pt}
  \renewcommand{\arraystretch}{1.05}
  \begin{tabular*}{\textwidth}{@{\extracolsep{\fill}}>{\raggedright\arraybackslash}p{0.14\textwidth}>{\raggedright\arraybackslash}p{0.415\textwidth}>{\raggedright\arraybackslash}p{0.415\textwidth}@{}}
    \toprule
     & SAM3-FT~\cite{carion2025sam} & PartGLEE-FT~\cite{li2024partglee} \\
    \midrule
    Initial weights & SAM3~\cite{carion2025sam}, as evaluated zero-shot & PartGLEE~\cite{li2024partglee}, Swin-L \\
    Updated weights & All (about 840M) & All except the text encoder \\
    Training images & 7,788; four training images that duplicate test images are excluded & 7,788, as for SAM3-FT~\cite{carion2025sam} \\
    Training targets & 95,017 subpart instances in the 67,944 image--subpart pairs with the subpart present; no pairs with the subpart absent & Object--part (41,479), object--subpart (102,805), and part--subpart (128,708) annotations, sampled equally; absent categories of the vocabulary are negatives \\
    Prompts & Subpart noun phrase of the zero-shot evaluation (e.g., ``beak'') & Names used at evaluation (e.g., ``biped'', ``biped hand'', ``biped eyes'') \\
    Losses & Those of SAM3~\cite{carion2025sam}: box L1 and GIoU, classification and presence, mask focal and dice, semantic mask & Those of PartGLEE~\cite{li2024partglee}: class focal, mask BCE and dice, box L1 and GIoU, for objects and parts \\
    Augmentation & Square resize to a random side of 480 to 992 pixels, padded to 1,008 & Horizontal flip; rescale by 0.1 to 2.0 and crop to 1,024 pixels \\
    Optimizer & AdamW, weight decay 0.1 & AdamW, weight decay 0.05 \\
    Learning rate & $2\times10^{-5}$; vision encoder $6.25\times10^{-6}$; text encoder $1.25\times10^{-6}$ & $10^{-5}$; backbone $10^{-6}$ \\
    Learning-rate schedule & 500 warmup steps, inverse square root, linear cooldown over the last 10\% & 100 warmup iterations, $\times 0.1$ at iteration 12,461 \\
    Gradient clipping & 0.1 & 0.01 \\
    Schedule & 8 epochs (15,576 steps), batch size 4 & 8 epochs (15,576 iterations), batch size 4 \\
    Hardware & Four A100 GPUs (80\,GB), bf16 & Four V100 GPUs, fp32 \\
    Training time & 6.0\,h; 6.6\,h on four A100s (40\,GB); est.\ 26.5\,h on one A100 (40\,GB) & 7.5\,h; 1.52\,s per iteration on four A100s (40\,GB); est.\ 26.3\,h on one A100 (40\,GB) \\
    Selected on validation & Epoch 6, $\tau=0.6$ & Epoch 8, $\tau=0.3$ (0.4 for objects) \\
    \bottomrule
  \end{tabular*}
  \endgroup
\end{table*}
 
\paragraph{Fine-tuning.}
We fine-tune SAM3~\cite{carion2025sam} and PartGLEE~\cite{li2024partglee} on the training split with the settings in Table~\ref{tab:supp_finetuning_settings}. Both models train on the same 7,788 training images, after we exclude four that duplicate test images, for 8 epochs (15,576 steps) with batch size 4 and AdamW. They differ in training targets. Each training query of SAM3-FT~\cite{carion2025sam} is an image--subpart pair with the subpart present, with the subpart noun phrase of the zero-shot evaluation as prompt and all instances of the subpart in the image as targets, which gives 95,017 subpart instances in 67,944 image--subpart pairs. PartGLEE-FT~\cite{li2024partglee} instead trains on object--part (41,479), object--subpart (102,805), and part--subpart (128,708) annotations with the names that it receives at evaluation, and scores every name of its vocabulary, so absent categories serve as negatives. SAM3-FT~\cite{carion2025sam} updates all of its about 840M weights, and PartGLEE-FT~\cite{li2024partglee} all except the text encoder; both keep the losses of their original training. On the validation split, we select epoch 6 and $\tau=0.6$ for SAM3-FT~\cite{carion2025sam}, and epoch 8 and $\tau=0.3$ (0.4 for objects) for PartGLEE-FT~\cite{li2024partglee}. The difference in training targets is one reason why the comparison of the two fine-tuned models in Section~\ref{sec:supp_object_decomposition} is not fully controlled. Training takes an estimated 26.5 hours on one A100 GPU (40\,GB) for SAM3-FT~\cite{carion2025sam}, or 1.5 seconds per training image (0.18 seconds per image--subpart pair), and 26.3 hours for PartGLEE-FT~\cite{li2024partglee}, also 1.5 seconds per training image.

For the training-data experiments of the main paper, we sample subsets of 0.1, 1, 5, 10, 25, and 50\% of the 7,788 training images (8 to 3,894 images), stratified by object category. Subsets drawn with the same seed are nested, so each contains the smaller ones. SAM3-FT~\cite{carion2025sam} trains on three subsets per fraction, drawn with different seeds, and PartGLEE-FT~\cite{li2024partglee} on one. The three subsets cover 162 to 164 of the 171 subpart categories at 5\%, 167 to 170 at 10\%, all but one at 25\%, and 171 at 50\%. Every run repeats its subset to train for about as many steps as with all images (15,576) and selects its checkpoint and threshold on the validation split; a run may stop early once validation AP stops improving, which shortens training without changing the learning-rate schedule. We measure the annotation effort of a subset as the verification and correction time spent on its images: the time each of its semantic masks was shown in verification, and the working time of each correction task divided evenly among its images. All 7,788 training images took 358 person-hours.

\paragraph{Evaluation metrics.}
We pair each of the 920 test images with every subpart category of its object category. This gives 16,247 image--subpart pairs: the subpart is present in 7,889 and absent in 8,358 (51.4\%). Following LVIS~\cite{gupta2019lvis}, a mask predicted for an absent subpart is a false positive. \emph{mAP}~\cite{lin2014microsoft} averages over IoU thresholds from 0.5 to 0.95 and over the 171 subpart categories, except the two without test instances. For \emph{F1}, we keep the masks with a score of at least $\tau$ (Table~\ref{tab:supp_models_open_vocab}), match them one-to-one to the instances of each pair so that the total IoU is largest, and count matches with an IoU of at least 0.5 as true positives (TP); F1 is $2\,\mathrm{TP}/(N_\mathrm{pred}+N_\mathrm{gt})$ over all pairs, where masks kept for absent subparts count in $N_\mathrm{pred}$. \emph{gIoU}~\cite{Rezatofighi_2018_CVPR} is the IoU between the union of the kept masks and the union of the instances, averaged over pairs; a pair with an absent subpart scores 1 if no mask is kept and 0 otherwise.

\begin{table}[tbp]
  \caption{Inference time on one NVIDIA A100 (40\,GB) for the 16,247 image--subpart pairs of the 920 test images. s/pair: seconds per image--subpart pair. $^\diamond$Queried only on subparts present in the image (7,889 pairs). $^\dagger$Response time of the API, not GPU time.}\label{tab:supp_runtime}
  \centering
  \begingroup
  \footnotesize
  \setlength{\tabcolsep}{2pt}
  \renewcommand{\arraystretch}{1.10}
  \begin{tabular*}{\columnwidth}{@{\extracolsep{\fill}}lrr@{}}
    \toprule
    Method & s/pair $\downarrow$ & Hours $\downarrow$ \\
    \midrule
    \multicolumn{3}{@{}l}{\textcolor{black!65}{\emph{Noun-phrase prompts}}} \\
    SAM3~\cite{carion2025sam} & 0.086 & 0.39 \\
    SAM3.1~\cite{meta_sam31} & 0.086 & 0.39 \\
    SAM3-I~\cite{li2025sam3i} & 0.092 & 0.42 \\
    \midrule
    \multicolumn{3}{@{}l}{\textcolor{black!65}{\emph{Instruction-following prompts}}} \\
    Qwen3-VL$\rightarrow$SAM3~\cite{bai2025qwen3vltechnicalreport,carion2025sam} & 0.112 & 0.51 \\
    InstructSAM~\cite{yuan2026instructsam} & 0.358 & 1.62 \\
    SetCon~\cite{zhang2026setcon} & 1.114 & 5.03 \\
    Sa2VA~\cite{sa2va} & 0.496 & 2.24 \\
    SAMTok~\cite{zhou2026samtok} & 0.925 & 4.17 \\
    GLaMM~\cite{rasheed2024glamm} & 1.019 & 4.60 \\
    LISA~\cite{lai2024lisa} & 0.406 & 1.83 \\
    \midrule
    \multicolumn{3}{@{}l}{\textcolor{black!65}{\emph{Object decomposition}}} \\
    VLPart~\cite{sun2023going} & 0.014 & 0.06 \\
    \quad w/o PartImageNet~\cite{sun2023going} & 0.010 & 0.05 \\
    PartGLEE~\cite{li2024partglee} & 0.027 & 0.12 \\
    LangHOPS~\cite{miao2025langhops} & 0.082 & 0.37 \\
    \midrule
    \multicolumn{3}{@{}l}{\textcolor{black!65}{\emph{Fine-tuned on \dataset{}}}} \\
    SAM3-FT~\cite{carion2025sam} & 0.102 & 0.46 \\
    PartGLEE-FT~\cite{li2024partglee} & 0.035 & 0.16 \\
    \midrule
    GPT-6 Astra$^{\diamond\dagger}$~\cite{openai2026gpt6astra} & 29.685 & 65.05 \\
    \bottomrule
  \end{tabular*}
  \endgroup
\end{table}
 
Table~\ref{tab:supp_runtime} gives inference times on one NVIDIA A100 GPU (40\,GB), excluding model loading. The noun-phrase models take 0.09 seconds per image--subpart pair, the object decomposition models 0.01 to 0.08 seconds, and the instruction-following models up to 1.11 seconds (SetCon~\cite{zhang2026setcon}); GPT-6 Astra~\cite{openai2026gpt6astra} takes 29.7 seconds per image--subpart pair through its API. Over all 16,247 test pairs, SAM3~\cite{carion2025sam} needs 0.39 hours and SetCon~\cite{zhang2026setcon} 5.03 hours, while GPT-6 Astra~\cite{openai2026gpt6astra} needs 65.05 hours for its 7,889 pairs.

\begin{table*}[tp]
  \caption{Open-weight model results (\%) at the object, part, and subpart levels on the \dataset{} test split. $^\dagger$Masks carry no confidence score. $^\ddagger$mAP of internally filtered predictions.}\label{tab:supp_open_weight_levels}
  \centering
  \begingroup
  \footnotesize
  \setlength{\tabcolsep}{4pt}
  \renewcommand{\arraystretch}{1.10}
  \begin{tabular*}{\textwidth}{@{\extracolsep{\fill}}lrrrrrrrrr@{}}
    \toprule
     & \multicolumn{3}{c}{Object} & \multicolumn{3}{c}{Part} & \multicolumn{3}{c}{Subpart} \\
    \cmidrule(lr){2-4}\cmidrule(lr){5-7}\cmidrule(l){8-10}
    Method & mAP & F1 & gIoU & mAP & F1 & gIoU & mAP & F1 & gIoU \\
    \midrule
    \multicolumn{10}{@{}l}{\textcolor{black!65}{\emph{Noun-phrase prompts}}} \\
    SAM3~\cite{carion2025sam} & 64.8 & 75.7 & 71.8 & 28.7 & 50.1 & \textbf{44.4} & 9.0 & \textbf{29.6} & 54.9 \\
    SAM3.1~\cite{meta_sam31} & 61.9 & 75.3 & 68.6 & 26.7 & 47.7 & 41.4 & 8.5 & 28.6 & \textbf{55.7} \\
    SAM3-I~\cite{li2025sam3i} & 64.8 & 79.0 & 70.3 & 28.7 & 49.8 & 42.8 & \textbf{9.1} & 29.3 & 55.5 \\
    \midrule
    \multicolumn{10}{@{}l}{\textcolor{black!65}{\emph{Instruction-following prompts}}} \\
    Qwen3-VL$\rightarrow$SAM3~\cite{bai2025qwen3vltechnicalreport,carion2025sam} & 70.3 & 84.9 & 79.6 & \textbf{29.5} & \textbf{54.0} & 43.8 & 7.7 & 26.3 & 52.7 \\
    InstructSAM~\cite{yuan2026instructsam} & \textbf{71.7} & 93.9 & 83.5 & 14.4 & 36.2 & 39.9 & 3.1 & 8.7 & 43.2 \\
    SetCon~\cite{zhang2026setcon} & 64.7$^\ddagger$ & 89.3 & 78.4 & 15.4$^\ddagger$ & 45.1 & 42.0 & 2.9$^\ddagger$ & 10.7 & 21.5 \\
    Sa2VA~\cite{sa2va} & 67.3$^\dagger$ & \textbf{95.9} & \textbf{85.4} & 9.7$^\dagger$ & 35.1 & 38.6 & 1.1$^\dagger$ & 6.0 & 11.1 \\
    SAMTok~\cite{zhou2026samtok} & 66.2$^\dagger$ & 94.6 & \textbf{85.4} & 10.5$^\dagger$ & 37.1 & 32.4 & 1.4$^\dagger$ & 8.5 & 19.8 \\
    GLaMM~\cite{rasheed2024glamm} & 61.3$^\dagger$ & 88.2 & 79.8 & 10.8$^\dagger$ & 35.9 & 38.1 & 1.2$^\dagger$ & 5.5 & 8.7 \\
    LISA~\cite{lai2024lisa} & 59.8$^\dagger$ & 88.2 & 78.8 & 1.8$^\dagger$ & 13.9 & 18.8 & 0.3$^\dagger$ & 2.3 & 6.5 \\
    \bottomrule
  \end{tabular*}
  \endgroup
\end{table*}
 
\paragraph{Open-weight model results.}
Results at the object, part, and subpart levels are in Table~\ref{tab:supp_open_weight_levels}. The advantage of the SAM3-based models~\cite{carion2025sam,meta_sam31,li2025sam3i} with noun-phrase prompts is specific to subparts. At the object level, the instruction-following models achieve the highest scores, e.g., 95.9\% F1 for Sa2VA~\cite{sa2va} against 75.7\% for SAM3~\cite{carion2025sam}, but at the subpart level Sa2VA~\cite{sa2va} reaches only 6.0\% F1 and SAM3~\cite{carion2025sam} 29.6\%. At the part level, Qwen3-VL$\rightarrow$SAM3~\cite{bai2025qwen3vltechnicalreport,carion2025sam} achieves the highest mAP and F1 (29.5\% and 54.0\%), and SAM3~\cite{carion2025sam} the highest gIoU (44.4\%).

\begin{table*}[tp]
    \caption{Subpart results (\%) of every model on the 7,889 test image--subpart pairs in which the subpart is present, and separately on the 5,809 pairs with one instance and the 2,080 with multiple instances. No mask: share of pairs for which the model returns no mask. $^\dagger$Masks carry no confidence score. $^\ddagger$mAP of internally filtered predictions. $^\diamond$Queried only on subparts present in the image.}\label{tab:supp_multi_instance_models}
    \centering
    \begingroup
    \footnotesize
    \setlength{\tabcolsep}{3pt}
    \renewcommand{\arraystretch}{1.1}
    \begin{tabular*}{\textwidth}{@{\extracolsep{\fill}}lrrrrrrrrrr@{}}
        \toprule
        \multirow{2}{*}{Method} & \multicolumn{3}{c}{All pairs} & \multicolumn{3}{c}{Single instance} & \multicolumn{3}{c}{Multiple instances} & \multirow{2}{*}{No mask} \\
        \cmidrule(lr){2-4}\cmidrule(lr){5-7}\cmidrule(lr){8-10}
         & mAP & F1 & gIoU & mAP & F1 & gIoU & mAP & F1 & gIoU & \\
        \midrule
        \multicolumn{11}{@{}l}{\emph{Noun-phrase prompts}} \\
        SAM3~\cite{carion2025sam} & 11.3 & 32.8 & 19.1 & 11.0 & 27.9 & 17.8 & 13.3 & 37.8 & 22.7 & 59.5 \\
        SAM3.1~\cite{meta_sam31} & 10.3 & 30.8 & 16.1 & 9.7 & 25.6 & 14.6 & 12.4 & 36.0 & 20.3 & 68.9 \\
        SAM3-I~\cite{li2025sam3i} & 11.3 & 31.6 & 17.1 & 11.1 & 27.1 & 15.7 & 13.3 & 36.4 & 21.2 & 66.9 \\
        \midrule
        \multicolumn{11}{@{}l}{\emph{Object decomposition}} \\
        VLPart~\cite{sun2023going} & 6.1 & 13.7 & 10.5 & 7.0 & 15.9 & 11.6 & 6.7 & 10.8 & 7.6 & 60.8 \\
        \quad w/o PartImageNet~\cite{sun2023going} & 5.1 & 11.0 & 6.3 & 5.4 & 13.0 & 6.9 & 5.7 & 8.7 & 4.5 & 81.9 \\
        PartGLEE~\cite{li2024partglee} & 9.8 & 19.5 & 12.0 & 10.5 & 21.4 & 12.0 & 9.0 & 17.2 & 11.9 & 72.8 \\
        LangHOPS~\cite{miao2025langhops} & 5.4 & 10.8 & 7.8 & 5.8 & 12.4 & 8.1 & 5.6 & 8.9 & 7.1 & 74.3 \\
        \midrule
        \multicolumn{11}{@{}l}{\emph{Instruction-following prompts}} \\
        Qwen3-VL$\rightarrow$SAM3~\cite{bai2025qwen3vltechnicalreport,carion2025sam} & 11.1 & 29.5 & 17.6 & 10.9 & 26.7 & 16.3 & 13.0 & 32.6 & 21.2 & 63.7 \\
        InstructSAM~\cite{yuan2026instructsam} & 4.6 & 10.0 & 9.8 & 5.3 & 12.9 & 11.1 & 2.8 & 6.1 & 6.1 & 63.8 \\
        SetCon$^\ddagger$~\cite{zhang2026setcon} & 4.8 & 14.7 & 13.4 & 5.8 & 14.9 & 13.7 & 3.8 & 14.4 & 12.9 & 14.1 \\
        Sa2VA$^\dagger$~\cite{sa2va} & 2.2 & 8.5 & 18.0 & 4.2 & 11.0 & 18.6 & 0.9 & 4.6 & 16.1 & 1.9 \\
        SAMTok$^\dagger$~\cite{zhou2026samtok} & 3.3 & 11.8 & 14.1 & 4.5 & 13.1 & 14.4 & 1.7 & 9.9 & 13.5 & 27.5 \\
        GLaMM$^\dagger$~\cite{rasheed2024glamm} & 3.1 & 7.9 & 15.7 & 4.4 & 10.1 & 16.2 & 1.7 & 4.5 & 14.4 & 0.8 \\
        LISA$^\dagger$~\cite{lai2024lisa} & 1.0 & 3.3 & 8.3 & 1.4 & 4.3 & 8.6 & 0.6 & 1.8 & 7.2 & 2.7 \\
        GPT-6 Astra$^\diamond$~\cite{openai2026gpt6astra} & 12.8 & 32.1 & 37.0 & 13.0 & 31.8 & 37.1 & 11.5 & 32.4 & 36.8 & 2.7 \\
        \midrule
        \multicolumn{11}{@{}l}{\emph{Fine-tuned on \dataset{}}} \\
        SAM3-FT~\cite{carion2025sam} & 25.1 & 56.9 & 39.6 & 24.6 & 54.2 & 38.6 & 24.7 & 60.0 & 42.2 & 33.1 \\
        PartGLEE-FT~\cite{li2024partglee} & 18.5 & 46.6 & 30.8 & 19.5 & 45.0 & 29.7 & 17.8 & 48.4 & 34.0 & 44.7 \\
        \bottomrule
    \end{tabular*}
    \endgroup
\end{table*}
 
\paragraph{Proprietary results.}
Results for every model on the 7,889 image--subpart pairs in which the subpart is present, the pairs on which GPT-6 Astra~\cite{openai2026gpt6astra} is evaluated, are in Table~\ref{tab:supp_multi_instance_models}. GPT-6 Astra~\cite{openai2026gpt6astra} returns no mask for 2.7\% of these pairs, compared with 59.5\% for SAM3~\cite{carion2025sam}, which accounts for most of its advantage in gIoU. GPT-6 Astra~\cite{openai2026gpt6astra} scores similarly on pairs with one instance and with multiple instances (31.8\% and 32.4\% F1). After fine-tuning, SAM3-FT~\cite{carion2025sam} exceeds GPT-6 Astra~\cite{openai2026gpt6astra} on all three metrics, e.g., 56.9\% versus 32.1\% F1.

\begin{table}[t]
  \caption{Subpart mAP (\%) by instance (a) area and (b) thickness for every open-vocabulary model. $^\diamond$Queried only on subparts present in the image.}\label{tab:supp_ap_size_open_vocab}
  \centering
  \footnotesize
  \setlength{\tabcolsep}{2.5pt}
  \begin{tabular*}{\columnwidth}{@{\extracolsep{\fill}}lrrrrr@{}}
    \toprule
    Area (px) & $<$$8^2$ & $8^2$\textendash{}$16^2$ & $16^2$\textendash{}$32^2$ & $32^2$\textendash{}$64^2$ & $\geq$$64^2$ \\
    \midrule
    Instances & 1,297 & 2,403 & 3,272 & 2,662 & 1,449 \\
    \midrule
    \multicolumn{6}{@{}l}{\textcolor{black!65}{\emph{Noun-phrase prompts}}} \\
    SAM3~\cite{carion2025sam} & 2.3 & 4.6 & 8.6 & 14.0 & 18.8 \\
    SAM3.1~\cite{meta_sam31} & 2.1 & 4.4 & 8.1 & 13.0 & 17.8 \\
    SAM3-I~\cite{li2025sam3i} & 2.3 & 4.7 & 8.7 & 14.0 & 18.9 \\
    \midrule
    \multicolumn{6}{@{}l}{\textcolor{black!65}{\emph{Instruction-following prompts}}} \\
    Qwen3-VL$\rightarrow$SAM3~\cite{bai2025qwen3vltechnicalreport,carion2025sam} & 2.4 & 4.1 & 7.9 & 12.9 & 18.3 \\
    InstructSAM~\cite{yuan2026instructsam} & 0.1 & 1.1 & 2.0 & 5.3 & 6.4 \\
    SetCon~\cite{zhang2026setcon} & 0.1 & 0.9 & 2.5 & 6.3 & 5.7 \\
    Sa2VA~\cite{sa2va} & 0.0 & 0.0 & 0.5 & 1.2 & 4.0 \\
    SAMTok~\cite{zhou2026samtok} & 0.3 & 0.4 & 1.8 & 3.0 & 3.3 \\
    GLaMM~\cite{rasheed2024glamm} & 0.0 & 0.1 & 0.9 & 1.5 & 3.9 \\
    LISA~\cite{lai2024lisa} & 0.1 & 0.1 & 0.2 & 0.6 & 1.7 \\
    GPT-6 Astra$^\diamond$~\cite{openai2026gpt6astra} & 0.7 & 3.5 & 10.2 & 17.9 & 24.7 \\
    \cmidrule{1-6}
    SAM3-FT~\cite{carion2025sam} & 6.8 & 10.3 & 17.1 & 26.3 & 34.1 \\
    \bottomrule
  \end{tabular*}
  \par\vspace{2pt}
  {\footnotesize (a) Subpart size}
  \par\vspace{9pt}
  \begin{tabular*}{\columnwidth}{@{\extracolsep{\fill}}lrrrrr@{}}
    \toprule
    Thickness (px) & $<$8 & 8\textendash{}16 & 16\textendash{}32 & 32\textendash{}64 & $\geq$64 \\
    \midrule
    Instances & 2,045 & 2,888 & 3,018 & 2,040 & 1,092 \\
    \midrule
    \multicolumn{6}{@{}l}{\textcolor{black!65}{\emph{Noun-phrase prompts}}} \\
    SAM3~\cite{carion2025sam} & 2.5 & 7.2 & 11.1 & 17.1 & 17.2 \\
    SAM3.1~\cite{meta_sam31} & 2.3 & 6.5 & 10.4 & 16.1 & 16.2 \\
    SAM3-I~\cite{li2025sam3i} & 2.5 & 7.2 & 11.1 & 16.9 & 17.1 \\
    \midrule
    \multicolumn{6}{@{}l}{\textcolor{black!65}{\emph{Instruction-following prompts}}} \\
    Qwen3-VL$\rightarrow$SAM3~\cite{bai2025qwen3vltechnicalreport,carion2025sam} & 2.4 & 6.8 & 9.8 & 16.4 & 15.7 \\
    InstructSAM~\cite{yuan2026instructsam} & 0.6 & 1.5 & 3.0 & 7.2 & 6.5 \\
    SetCon~\cite{zhang2026setcon} & 0.7 & 2.5 & 4.3 & 8.4 & 4.8 \\
    Sa2VA~\cite{sa2va} & 0.0 & 0.5 & 1.2 & 2.4 & 4.0 \\
    SAMTok~\cite{zhou2026samtok} & 0.2 & 1.6 & 2.0 & 3.9 & 2.9 \\
    GLaMM~\cite{rasheed2024glamm} & 0.4 & 0.8 & 1.2 & 2.0 & 2.8 \\
    LISA~\cite{lai2024lisa} & 0.1 & 0.1 & 0.5 & 1.1 & 0.7 \\
    GPT-6 Astra$^\diamond$~\cite{openai2026gpt6astra} & 2.1 & 7.5 & 12.6 & 20.5 & 22.8 \\
    \cmidrule{1-6}
    SAM3-FT~\cite{carion2025sam} & 7.3 & 14.9 & 20.8 & 29.3 & 32.2 \\
    \bottomrule
  \end{tabular*}
  \par\vspace{2pt}
  {\footnotesize (b) Subpart thickness}
\end{table}
 
\paragraph{Impact of subpart size.}
Results for every model are in Table~\ref{tab:supp_ap_size_open_vocab}(a), where area is the number of mask pixels in the original image. mAP rises with area for every model except SetCon~\cite{zhang2026setcon}, which drops from 6.3\% to 5.7\% in the largest range: SAM3~\cite{carion2025sam} rises from 2.3\% below $8^2$ pixels to 18.8\% above $64^2$, and SAM3-FT~\cite{carion2025sam} from 6.8\% to 34.1\%. GPT-6 Astra~\cite{openai2026gpt6astra} scores 0.7\% on the smallest subparts and 24.7\% on the largest, against 2.3\% and 18.8\% for SAM3~\cite{carion2025sam}.

\paragraph{Impact of subpart thickness.}
Results for every model are in Table~\ref{tab:supp_ap_size_open_vocab}(b), where thickness is the minor-axis length of the ellipse with the same second-order moments as the instance mask. SAM3~\cite{carion2025sam} levels off above 32 pixels (17.1\% and 17.2\% mAP), whereas SAM3-FT~\cite{carion2025sam} continues to rise, to 32.2\% above 64 pixels.

\begin{table*}[tp]
  \caption{SAM3~\cite{carion2025sam} fine-tuned on fractions of the training images (\%). 0\%: zero-shot; 0.1--50\%: mean of three image subsets, with the minimum and maximum in brackets.}\label{tab:supp_training_fraction_sam3}
  \centering
  \begingroup
  \footnotesize
  \setlength{\tabcolsep}{2pt}
  \renewcommand{\arraystretch}{1.10}
  \begin{tabular*}{\textwidth}{@{\extracolsep{\fill}}rrrrrrrrr@{}}
    \toprule
     & & \multicolumn{3}{c}{Subpart} & \multicolumn{2}{c}{Part} & \multicolumn{2}{c}{Object} \\
    \cmidrule(lr){3-5}\cmidrule(lr){6-7}\cmidrule(l){8-9}
    Data (\%) & Images & mAP & F1 & gIoU & mAP & F1 & mAP & F1 \\
    \midrule
    0 & 0 & 9.0 & 29.6 & 54.9 & 28.7 & 50.1 & 64.8 & 75.7 \\
    0.1 & 8 & 9.5 [9.5, 9.5] & 31.9 [30.9, 32.7] & 49.1 [44.5, 51.6] & 25.8 [23.8, 28.6] & 53.6 [50.7, 56.3] & 68.0 [67.7, 68.6] & 82.6 [80.8, 83.9] \\
    1 & 78 & 10.8 [10.5, 10.9] & 36.3 [35.6, 36.8] & 47.5 [44.8, 50.4] & 25.9 [23.8, 27.6] & 54.8 [52.8, 56.2] & 70.8 [68.3, 72.3] & 86.3 [83.9, 89.0] \\
    5 & 389 & 13.3 [13.3, 13.4] & 41.2 [40.1, 42.6] & 48.3 [45.8, 51.4] & 27.5 [26.8, 28.0] & 55.3 [54.4, 56.6] & 62.9 [61.7, 64.1] & 83.9 [81.0, 86.2] \\
    10 & 779 & 14.8 [14.7, 14.8] & 43.1 [42.5, 43.7] & 47.5 [47.2, 48.0] & 28.0 [27.6, 28.9] & 55.0 [53.8, 56.6] & 56.9 [54.6, 58.2] & 80.7 [79.5, 81.8] \\
    25 & 1,947 & 16.8 [16.6, 16.8] & 45.4 [44.8, 45.9] & 50.4 [50.0, 50.9] & 29.5 [28.7, 30.4] & 56.9 [56.5, 57.4] & 56.5 [53.8, 58.0] & 80.7 [79.7, 81.9] \\
    50 & 3,894 & 17.7 [17.5, 17.8] & 46.7 [46.5, 47.1] & 51.2 [50.6, 51.9] & 28.8 [28.7, 28.9] & 55.9 [55.7, 56.1] & 56.7 [51.6, 60.5] & 79.7 [77.9, 80.6] \\
    100 & 7,788 & 18.1 & 46.7 & 51.5 & 30.7 & 57.6 & 57.7 & 81.5 \\
    \bottomrule
  \end{tabular*}
  \endgroup
\end{table*}
 
\paragraph{Impact of fine-tuning.}
Table~\ref{tab:supp_training_fraction_sam3} gives the values behind the training-data figure of the main paper: with 5\% of the training images, SAM3-FT~\cite{carion2025sam} already obtains 47\% of its full-data mAP improvement and 68\% of its F1 improvement. Subpart mAP rises from 9.0\% zero-shot to 13.3\% with 389 images and 18.1\% with all 7,788, and subpart F1 reaches 46.7\% with 50\% of the images, the same as with all of them. Subpart gIoU, in contrast, stays below its zero-shot value of 54.9\% at every fraction and reaches 51.5\% with all images. Object mAP first rises, to 70.8\% with 1\% of the images, and then falls below its zero-shot value of 64.8\%, to 57.7\% with all images, while object F1 rises from 75.7\% to 81.5\%. The three image subsets agree closely on subpart mAP, e.g., 10.5\% to 10.9\% at 1\%, but less on gIoU, e.g., 44.5\% to 51.6\% at 0.1\%.

\begin{table*}[tp]
  \caption{Paired differences (percentage points, first minus second) with 95\% confidence intervals from a paired bootstrap over the 920 test images with 1,000 resamples; rows that name an image count resample that subset. The intervals hold the reported prompts fixed and do not include their selection. $^\diamond$Queried only on subparts present in the image.}\label{tab:supp_paired_differences}
  \centering
  \begingroup
  \footnotesize
  \setlength{\tabcolsep}{2pt}
  \renewcommand{\arraystretch}{1.10}
  \begin{tabular*}{\textwidth}{@{\extracolsep{\fill}}lllrr@{}}
    \toprule
    Comparison & Level, pairs & Metric & Difference & 95\% CI \\
    \midrule
    \multicolumn{5}{@{}l}{\textcolor{black!65}{\emph{Fine-tuning}}} \\
    SAM3-FT~\cite{carion2025sam} $-$ SAM3~\cite{carion2025sam} & Subpart, all pairs & F1 & $+17.2$ & $[15.8, 18.5]$ \\
    SAM3-FT~\cite{carion2025sam} $-$ SAM3~\cite{carion2025sam} & Subpart, present & F1 & $+24.1$ & $[22.8, 25.4]$ \\
    SAM3-FT~\cite{carion2025sam} $-$ SAM3~\cite{carion2025sam} & Subpart, multiple instances & F1 & $+22.1$ & $[20.2, 23.9]$ \\
    SAM3-FT~\cite{carion2025sam} $-$ SAM3~\cite{carion2025sam} & Part, all pairs & F1 & $+7.6$ & $[6.2, 9.0]$ \\
    SAM3-FT~\cite{carion2025sam} $-$ SAM3~\cite{carion2025sam} & Object, all pairs & F1 & $+5.8$ & $[1.5, 10.7]$ \\
    PartGLEE-FT~\cite{li2024partglee} $-$ PartGLEE~\cite{li2024partglee} & Subpart, all pairs & F1 & $+26.2$ & $[24.9, 27.5]$ \\
    PartGLEE-FT~\cite{li2024partglee} $-$ PartGLEE~\cite{li2024partglee} & Subpart, all pairs (318 images) & F1 & $+26.3$ & $[24.0, 28.5]$ \\
    PartGLEE-FT~\cite{li2024partglee} $-$ SAM3-FT~\cite{carion2025sam} & Subpart, all pairs & F1 & $-2.7$ & $[-3.6, -1.6]$ \\
    PartGLEE-FT~\cite{li2024partglee} $-$ SAM3-FT~\cite{carion2025sam} & Part, all pairs & F1 & $+25.0$ & $[23.3, 26.8]$ \\
    PartGLEE-FT~\cite{li2024partglee} $-$ SAM3-FT~\cite{carion2025sam} & Object, all pairs & F1 & $+16.2$ & $[14.0, 18.6]$ \\
    \midrule
    \multicolumn{5}{@{}l}{\textcolor{black!65}{\emph{Part$\rightarrow$Subpart $-$ Object$\rightarrow$Subpart}}} \\
    PartGLEE~\cite{li2024partglee} & Subpart, all pairs & F1 & $+0.5$ & $[0.1, 0.9]$ \\
    PartGLEE~\cite{li2024partglee}, common nouns & Subpart, all pairs & F1 & $+0.6$ & $[0.1, 1.0]$ \\
    LangHOPS~\cite{miao2025langhops} & Subpart, all pairs & F1 & $-0.9$ & $[-1.2, -0.5]$ \\
    LangHOPS~\cite{miao2025langhops}, common nouns & Subpart, all pairs & F1 & $-0.9$ & $[-1.2, -0.5]$ \\
    PartGLEE-FT~\cite{li2024partglee} & Subpart, all pairs & F1 & $-0.5$ & $[-1.2, 0.0]$ \\
    \midrule
    \multicolumn{5}{@{}l}{\textcolor{black!65}{\emph{Boxes from predictions$\rightarrow$SAM3~\cite{carion2025sam} $-$ own predictions}}} \\
    GPT-6 Astra$^\diamond$~\cite{openai2026gpt6astra} & Subpart, present & F1 & $+2.2$ & $[1.7, 2.7]$ \\
    GPT-6 Astra$^\diamond$~\cite{openai2026gpt6astra} & Subpart, present & gIoU & $+1.2$ & $[1.0, 1.5]$ \\
    SAM3-FT~\cite{carion2025sam} & Subpart, present & F1 & $-6.8$ & $[-7.5, -6.1]$ \\
    SAM3-FT~\cite{carion2025sam} & Subpart, present & gIoU & $-3.7$ & $[-4.0, -3.4]$ \\
    PartGLEE-FT~\cite{li2024partglee} & Subpart, present & F1 & $-4.3$ & $[-4.9, -3.7]$ \\
    PartGLEE-FT~\cite{li2024partglee} & Subpart, present & gIoU & $-2.0$ & $[-2.2, -1.7]$ \\
    \midrule
    \multicolumn{5}{@{}l}{\textcolor{black!65}{\emph{Instruction rewritten into a noun phrase}}} \\
    Qwen3-VL$\rightarrow$SAM3~\cite{bai2025qwen3vltechnicalreport,carion2025sam} $-$ SAM3~\cite{carion2025sam} & Subpart, all pairs (230 images) & F1 & $-2.3$ & $[-3.3, -1.3]$ \\
    \bottomrule
  \end{tabular*}
  \endgroup
\end{table*}
 
Table~\ref{tab:supp_paired_differences} gives paired differences with 95\% confidence intervals for the comparisons in Sections~4.1 to~4.3; fine-tuning raises subpart F1 by 17.2 points on all pairs, with an interval of 15.8 to 18.5. The gain is larger on pairs with the subpart present ($+$24.1 points) and on pairs with multiple instances ($+$22.1), and smaller at the part ($+$7.6) and object levels ($+$5.8), where the interval is widest (1.5 to 10.7). On pairs with the subpart present, fine-tuning also raises gIoU, from 19.1\% to 39.6\% (Table~\ref{tab:supp_multi_instance_models}); over all pairs, gIoU nevertheless falls, because SAM3-FT~\cite{carion2025sam} returns a mask for 37.2\% of the 8,358 pairs in which the subpart is absent, compared with 11.3\% for SAM3~\cite{carion2025sam}. Fine-tuning PartGLEE~\cite{li2024partglee} raises subpart F1 by 26.2 points on all 920 test images and by 26.3 on the 318 outside PartImageNet training. Providing the parent part instead of the object changes F1 by less than 1 point for every model; the interval excludes zero for PartGLEE~\cite{li2024partglee} ($+$0.5) and LangHOPS~\cite{miao2025langhops} ($-$0.9) but reaches zero for PartGLEE-FT~\cite{li2024partglee} ($-$0.5, $[-1.2, 0.0]$). Prompting SAM3~\cite{carion2025sam} with boxes derived from a model's own predictions changes F1 by $+$2.2 points for GPT-6 Astra~\cite{openai2026gpt6astra}, $-$6.8 for SAM3-FT~\cite{carion2025sam}, and $-$4.3 for PartGLEE-FT~\cite{li2024partglee}, and no interval includes zero.

Measured as annotation effort, the three image subsets per fraction reach 90\% of the full-data F1 improvement at 63, 94, and 79 of the 358 person-hours, 79 on average (22\%); they reach 90\% of the full-data F1 itself (42.0\%) at 16, 26, and 32 person-hours, 25 on average (7\%). Each additional point of mAP takes about 90 times more annotation time from 50\% to 100\% of the training images than within the first 5\% (389 versus 4.2 person-hours).

\begin{figure*}[tp]
  \centering
  \includegraphics[width=\textwidth]{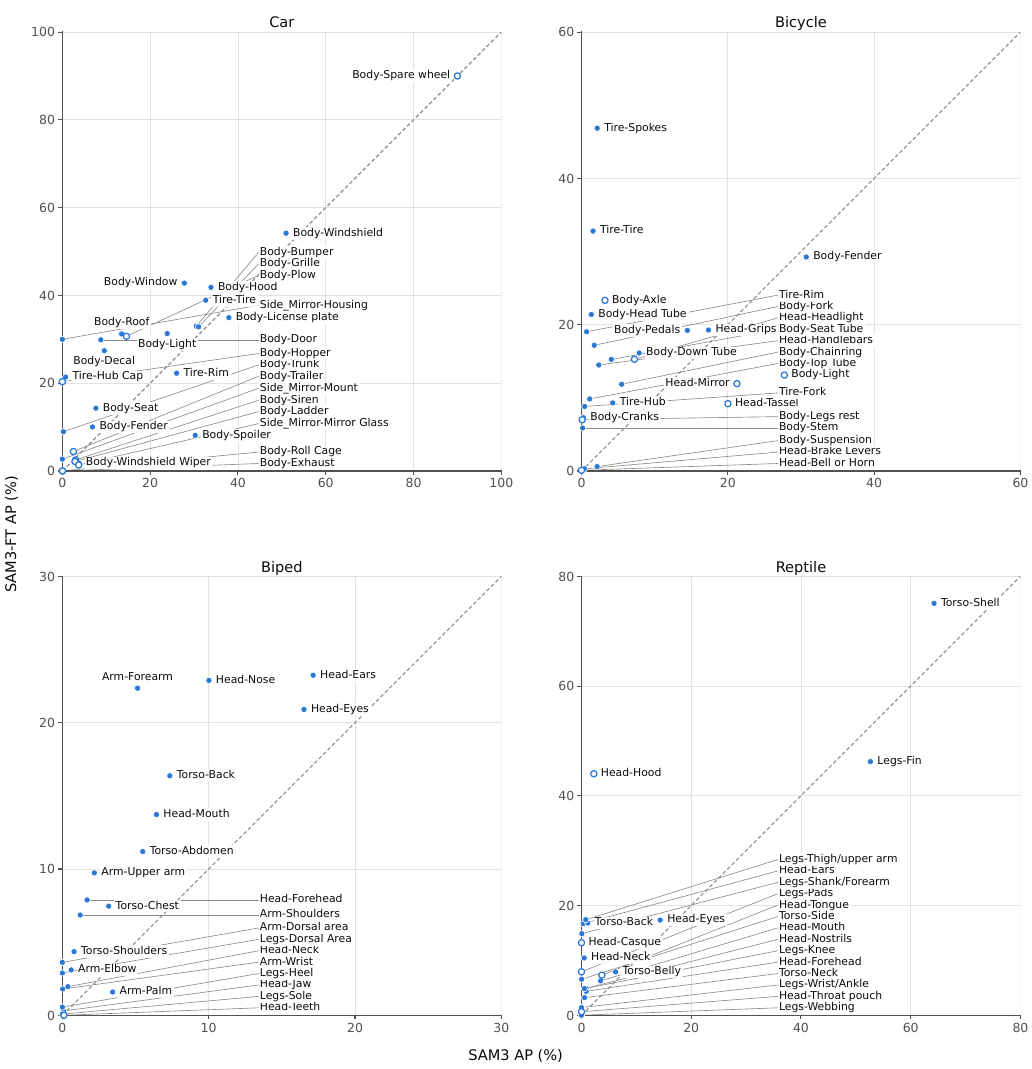}
  \caption{\textbf{Per-category AP of SAM3~\cite{carion2025sam} before and after fine-tuning}, for Car, Bicycle, Biped, and Reptile. Points above the diagonal improve; hollow points have fewer than 10 test instances.}\label{fig:supp_per_category_a}
\end{figure*}
\begin{figure*}[t]
  \centering
  \includegraphics[width=\textwidth]{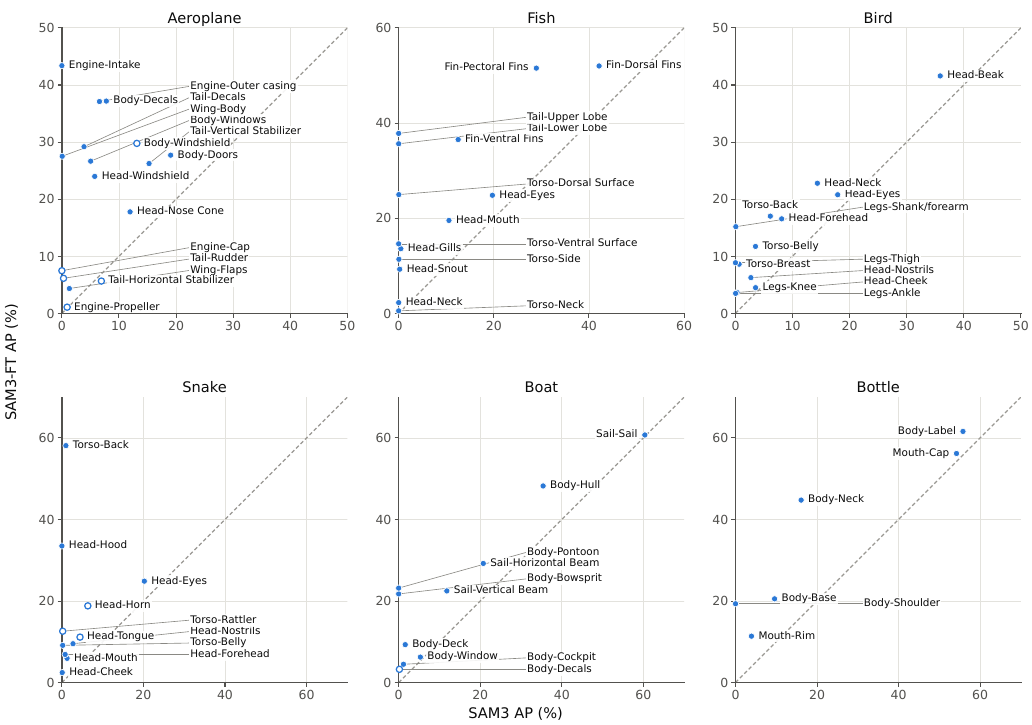}
  \caption{\textbf{Per-category AP of SAM3~\cite{carion2025sam} before and after fine-tuning} (continued), for Aeroplane, Fish, Bird, Snake, Boat, and Bottle.}\label{fig:supp_per_category_b}
\end{figure*}

Figures~\ref{fig:supp_per_category_a} and~\ref{fig:supp_per_category_b} show the AP of every subpart category before and after fine-tuning, and Table~\ref{tab:supp_category_reference} lists the values. Fine-tuning raises AP in 150 of the 171 subpart categories with test instances, with a median gain of 6.7 points. Among the categories with at least 10 test instances, the largest gains are for Snake-Torso-Back ($+$57.1 points) and Bicycle-Tire-Spokes ($+$44.7), and the largest loss is for Car-Body-Spoiler ($-$22.1); no other such category loses more than 6.4 points.

\begin{figure*}[t]
  \centering
  \includegraphics[width=\textwidth]{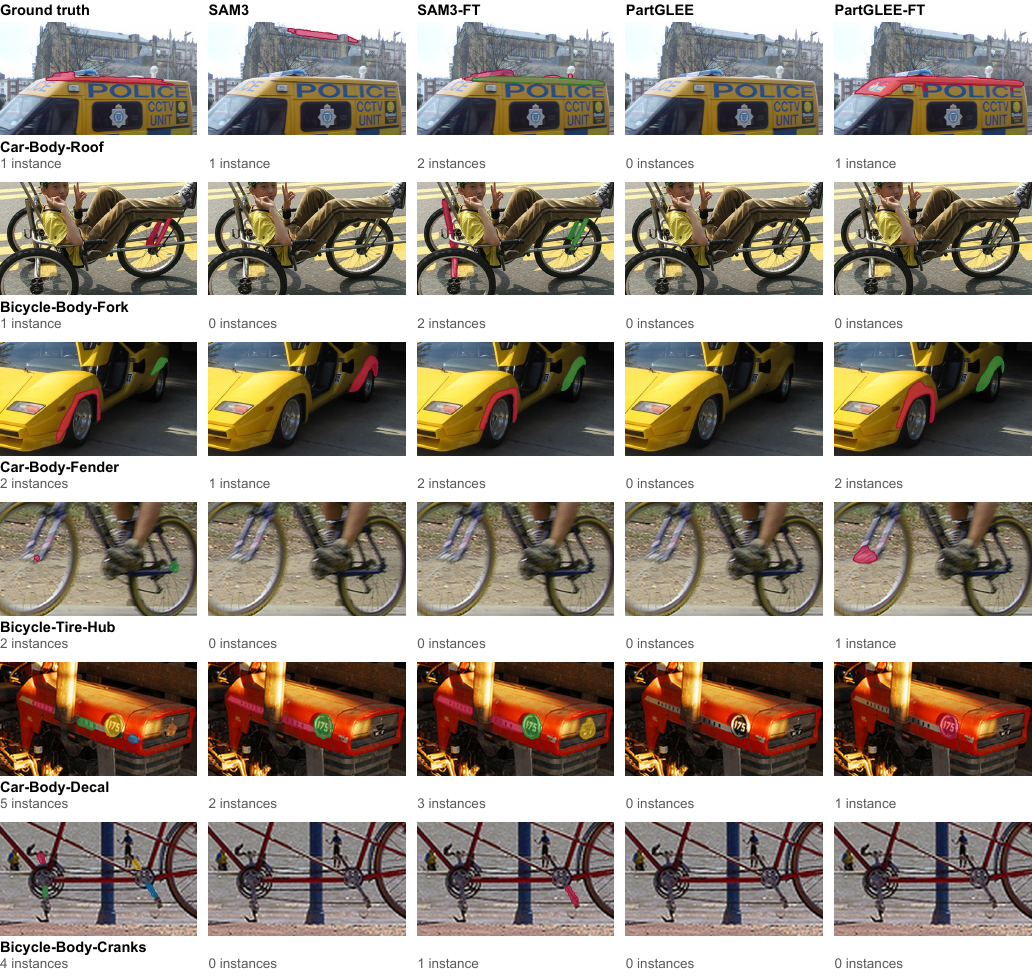}
  \caption{\textbf{Predictions before and after fine-tuning}, with the number of predicted instances under each panel.}\label{fig:supp_examples_predictions_ft}
\end{figure*}

Figure~\ref{fig:supp_examples_predictions_ft} shows predictions of SAM3~\cite{carion2025sam}, SAM3-FT~\cite{carion2025sam}, PartGLEE~\cite{li2024partglee}, and PartGLEE-FT~\cite{li2024partglee} on six test image--subpart pairs with the subpart present, sampled with a fixed seed, two from each group by number of instances (one, two or three, and four or more). Predictions are kept at each model's score threshold, and colors are assigned within each panel. SAM3~\cite{carion2025sam} returns at least one mask in three of the six pairs, SAM3-FT~\cite{carion2025sam} in five, PartGLEE~\cite{li2024partglee} in none, and PartGLEE-FT~\cite{li2024partglee} in four.

\begin{table*}[tp]
  \caption{\textbf{Results by number of instances.} Subpart mAP and F1 (\%) on the test image--subpart pairs in which the subpart is present, (a) by number of instances and (b) by how often a subpart category with at least 20 released semantic masks has multiple instances per semantic mask: never (36 categories), in fewer than half of its semantic masks (82), or in at least half (47).}\label{tab:supp_instance_results}
  \centering
  \begingroup
    \footnotesize
    \setlength{\tabcolsep}{3pt}
    \renewcommand{\arraystretch}{1.1}
    \begin{tabular*}{\textwidth}{@{\extracolsep{\fill}}lrrrrrrrrrr@{}}
        \toprule
        \multirow{2}{*}{Method} & \multicolumn{2}{c}{1 instance} & \multicolumn{2}{c}{2 instances} & \multicolumn{2}{c}{3 instances} & \multicolumn{2}{c}{$\geq$4 instances} & \multicolumn{2}{c}{Multiple ($\geq$2)} \\
        \cmidrule(lr){2-3}\cmidrule(lr){4-5}\cmidrule(lr){6-7}\cmidrule(lr){8-9}\cmidrule(lr){10-11}
         & mAP & F1 & mAP & F1 & mAP & F1 & mAP & F1 & mAP & F1 \\
        \textcolor{black!65}{Pairs} & \multicolumn{2}{c}{\textcolor{black!65}{5,809}} & \multicolumn{2}{c}{\textcolor{black!65}{1,615}} & \multicolumn{2}{c}{\textcolor{black!65}{267}} & \multicolumn{2}{c}{\textcolor{black!65}{198}} & \multicolumn{2}{c}{\textcolor{black!65}{2,080}} \\
        \midrule
        SAM3~\cite{carion2025sam} & 11.0 & 27.9 & 13.7 & 32.1 & 15.4 & 32.8 & 19.6 & 52.9 & 13.3 & 37.8 \\
        SAM3.1~\cite{meta_sam31} & 9.7 & 25.6 & 12.6 & 30.4 & 14.3 & 30.7 & 19.1 & 51.0 & 12.4 & 36.0 \\
        SAM3-I~\cite{li2025sam3i} & 11.1 & 27.1 & 13.7 & 30.6 & 15.4 & 32.2 & 19.6 & 51.7 & 13.3 & 36.4 \\
        Qwen3-VL$\rightarrow$SAM3~\cite{bai2025qwen3vltechnicalreport,carion2025sam} & 10.9 & 26.7 & 13.7 & 27.4 & 15.7 & 34.5 & 18.3 & 44.1 & 13.0 & 32.6 \\
        InstructSAM~\cite{yuan2026instructsam} & 5.3 & 12.9 & 3.0 & 5.7 & 3.8 & 7.9 & 3.1 & 6.0 & 2.8 & 6.1 \\
        SetCon$^\ddagger$~\cite{zhang2026setcon} & 5.8 & 14.9 & 4.9 & 13.7 & 4.7 & 16.2 & 3.1 & 15.4 & 3.8 & 14.4 \\
        Sa2VA$^\dagger$~\cite{sa2va} & 4.2 & 11.0 & 1.6 & 5.3 & 0.8 & 4.7 & 0.2 & 2.2 & 0.9 & 4.6 \\
        SAMTok$^\dagger$~\cite{zhou2026samtok} & 4.5 & 13.1 & 2.3 & 10.3 & 2.2 & 10.3 & 2.2 & 8.2 & 1.7 & 9.9 \\
        GLaMM$^\dagger$~\cite{rasheed2024glamm} & 4.4 & 10.1 & 2.1 & 4.6 & 1.0 & 5.8 & 0.3 & 2.9 & 1.7 & 4.5 \\
        LISA$^\dagger$~\cite{lai2024lisa} & 1.4 & 4.3 & 0.9 & 1.9 & 0.3 & 2.5 & 0.0 & 0.8 & 0.6 & 1.8 \\
        \midrule
        SAM3-FT~\cite{carion2025sam} & 24.6 & 54.2 & 25.3 & 56.5 & 30.6 & 60.4 & 30.7 & 67.8 & 24.7 & 60.0 \\
        \bottomrule
    \end{tabular*}
    \endgroup
  \par\vspace{2pt}
  {\footnotesize (a) By number of instances}
  \par\vspace{9pt}
  \begingroup
    \footnotesize
    \setlength{\tabcolsep}{3pt}
    \renewcommand{\arraystretch}{1.1}
    \begin{tabular*}{\textwidth}{@{\extracolsep{\fill}}lrrrrrr@{}}
        \toprule
        \multirow{2}{*}{Method} & \multicolumn{2}{c}{No repeats} & \multicolumn{2}{c}{Occasional repeats} & \multicolumn{2}{c}{Frequent repeats} \\
        \cmidrule(lr){2-3}\cmidrule(lr){4-5}\cmidrule(lr){6-7}
         & mAP & F1 & mAP & F1 & mAP & F1 \\
        \midrule
        SAM3~\cite{carion2025sam} & 7.8 & 19.4 & 13.2 & 33.2 & 10.6 & 36.0 \\
        SAM3.1~\cite{meta_sam31} & 6.9 & 15.5 & 12.0 & 31.1 & 9.8 & 34.5 \\
        SAM3-I~\cite{li2025sam3i} & 7.8 & 16.7 & 13.2 & 32.6 & 10.6 & 34.8 \\
        Qwen3-VL$\rightarrow$SAM3~\cite{bai2025qwen3vltechnicalreport,carion2025sam} & 7.8 & 16.7 & 13.2 & 31.1 & 10.0 & 31.4 \\
        InstructSAM~\cite{yuan2026instructsam} & 5.8 & 10.9 & 5.4 & 13.3 & 2.5 & 5.7 \\
        SetCon$^\ddagger$~\cite{zhang2026setcon} & 5.0 & 10.4 & 6.1 & 16.9 & 2.5 & 13.8 \\
        Sa2VA$^\dagger$~\cite{sa2va} & 3.0 & 9.7 & 2.8 & 10.6 & 0.8 & 5.3 \\
        SAMTok$^\dagger$~\cite{zhou2026samtok} & 3.3 & 9.1 & 4.3 & 14.6 & 1.7 & 9.5 \\
        GLaMM$^\dagger$~\cite{rasheed2024glamm} & 2.8 & 7.0 & 4.5 & 10.5 & 0.6 & 5.0 \\
        LISA$^\dagger$~\cite{lai2024lisa} & 1.6 & 2.9 & 0.7 & 4.8 & 0.1 & 1.6 \\
        \midrule
        SAM3-FT~\cite{carion2025sam} & 23.8 & 48.4 & 25.3 & 55.9 & 25.1 & 60.6 \\
        \bottomrule
    \end{tabular*}
    \endgroup
  \par\vspace{2pt}
  {\footnotesize (b) By how often the subpart category repeats}

    \par\smallskip
    \begin{minipage}{\textwidth}
        \footnotesize\raggedright
        $^\dagger$No confidence scores: mAP uses tied scores and depends on prediction order. $^\ddagger$mAP follows internal prediction filtering. mAP is averaged over categories present in each group; the multiple-instance column is scored directly.
    \end{minipage}
\end{table*}
\begin{table*}[tp]
  \caption{\textbf{Instance recognition with multiple instances.} (a) Semantic segmentation and instance recognition on the 2,080 pairs with multiple instances (2.54 instances per pair on average), in \% except masks per pair. Found: IoU between the unions of predicted and ground-truth masks $\geq0.5$; recall if found: instance recall on those pairs; under: fewer masks than instances; merged: masks covering at least half of two or more instances. (b) SAM3~\cite{carion2025sam} fine-tuned on fractions of the training images, scored on pairs with one instance and with multiple instances (\%). 0.1--50\%: mean of three image subsets, with the minimum and maximum in brackets. $^\dagger$Masks carry no confidence score. $^\ddagger$mAP of internally filtered predictions.}\label{tab:supp_instance_analysis}
  \centering
  \begingroup
    \footnotesize
    \setlength{\tabcolsep}{3pt}
    \renewcommand{\arraystretch}{1.1}
    \begin{tabular*}{\textwidth}{@{\extracolsep{\fill}}lrrrrrrr@{}}
        \toprule
        Method & \makecell{gIoU\\Single} & \makecell{gIoU\\Multiple} & Found & \makecell{Recall\\if found} & Under & Merged & \makecell{Masks/\\pair} \\
        \midrule
        SAM3~\cite{carion2025sam} & 17.8 & 22.7 & 23.0 & 83.1 & 62.7 & 3.6 & 1.62 \\
        SAM3.1~\cite{meta_sam31} & 14.6 & 20.3 & 21.2 & 83.2 & 68.3 & 3.1 & 1.34 \\
        SAM3-I~\cite{li2025sam3i} & 15.7 & 21.2 & 21.9 & 81.7 & 69.9 & 3.2 & 1.21 \\
        Qwen3-VL$\rightarrow$SAM3~\cite{bai2025qwen3vltechnicalreport,carion2025sam} & 16.3 & 21.2 & 22.1 & 73.7 & 72.3 & 6.6 & 1.16 \\
        InstructSAM~\cite{yuan2026instructsam} & 11.1 & 6.1 & 4.3 & 51.5 & 99.2 & 49.2 & 0.27 \\
        SetCon$^\ddagger$~\cite{zhang2026setcon} & 13.7 & 12.9 & 8.8 & 62.6 & 77.4 & 41.2 & 1.23 \\
        Sa2VA$^\dagger$~\cite{sa2va} & 18.6 & 16.1 & 8.2 & 22.3 & 100.0 & 40.7 & 0.97 \\
        SAMTok$^\dagger$~\cite{zhou2026samtok} & 14.4 & 13.5 & 8.7 & 49.5 & 91.1 & 24.8 & 0.94 \\
        GLaMM$^\dagger$~\cite{rasheed2024glamm} & 16.2 & 14.4 & 8.8 & 24.4 & 100.0 & 37.0 & 0.99 \\
        LISA$^\dagger$~\cite{lai2024lisa} & 8.6 & 7.2 & 2.9 & 24.5 & 100.0 & 15.9 & 0.97 \\
        \midrule
        SAM3-FT~\cite{carion2025sam} & 38.6 & 42.2 & 47.9 & 82.7 & 52.7 & 2.7 & 1.76 \\
        \bottomrule
    \end{tabular*}
    \endgroup
  \par\vspace{2pt}
  {\footnotesize (a) Semantic segmentation and instance recognition on pairs with multiple instances}
  \par\vspace{9pt}
  \begingroup
    \footnotesize
    \setlength{\tabcolsep}{3pt}
    \renewcommand{\arraystretch}{1.1}
    \begin{tabular*}{\textwidth}{@{\extracolsep{\fill}}rrrrrrrr@{}}
        \toprule
        \multirow{2}{*}{Data (\%)} & \multirow{2}{*}{Images} & \multicolumn{3}{c}{Single instance} & \multicolumn{3}{c}{Multiple instances} \\
        \cmidrule(lr){3-5}\cmidrule(lr){6-8}
         &  & mAP (\%) $\uparrow$ & F1 (\%) $\uparrow$ & gIoU (\%) $\uparrow$ & mAP (\%) $\uparrow$ & F1 (\%) $\uparrow$ & gIoU (\%) $\uparrow$ \\
        \midrule
        0 & 0 & 11.0 & 27.9 & 17.8 & 13.3 & 37.8 & 22.7 \\
        0.1 & 8 & 12.3 [12.1, 12.6] & 33.6 [33.2, 33.8] & 24.8 [23.1, 27.5] & 15.1 [15.0, 15.3] & 42.4 [40.6, 43.4] & 27.9 [26.5, 29.7] \\
        1 & 78 & 14.7 [14.2, 15.0] & 40.9 [39.0, 42.2] & 31.6 [27.9, 36.0] & 16.8 [16.3, 17.1] & 48.3 [45.7, 50.5] & 33.6 [29.8, 37.9] \\
        5 & 389 & 18.3 [18.1, 18.4] & 47.6 [46.6, 48.2] & 35.7 [35.3, 36.1] & 20.5 [20.1, 20.7] & 55.0 [54.1, 55.9] & 39.3 [37.5, 40.8] \\
        10 & 779 & 20.3 [20.1, 20.4] & 51.0 [50.4, 51.5] & 40.1 [39.8, 40.5] & 21.8 [21.5, 22.2] & 57.9 [57.1, 58.8] & 43.4 [43.2, 43.7] \\
        25 & 1,947 & 22.5 [22.3, 22.6] & 52.8 [52.2, 53.7] & 38.6 [38.0, 39.8] & 23.7 [23.3, 24.1] & 59.0 [58.4, 59.8] & 42.1 [41.6, 42.9] \\
        50 & 3,894 & 23.7 [23.3, 24.0] & 54.4 [54.0, 54.6] & 39.3 [39.1, 39.4] & 24.3 [24.1, 24.4] & 60.2 [60.0, 60.3] & 42.8 [42.5, 43.0] \\
        100 & 7,788 & 24.6 & 54.2 & 38.6 & 24.7 & 60.0 & 42.2 \\
        \bottomrule
    \end{tabular*}
    \endgroup
  \par\vspace{2pt}
  {\footnotesize (b) SAM3~\cite{carion2025sam} fine-tuned on fractions of the training images}

\end{table*}
 
\paragraph{Impact of the number of instances.}
Tables~\ref{tab:supp_instance_results} and~\ref{tab:supp_instance_analysis} separate the image--subpart pairs with one instance from those with multiple instances. Fine-tuning raises the F1 of SAM3~\cite{carion2025sam} from 27.9\% to 54.2\% on pairs with one instance and from 37.8\% to 60.0\% on pairs with multiple instances (Table~\ref{tab:supp_multi_instance_models}).

Table~\ref{tab:supp_instance_results}(a) divides the 7,889 pairs with the subpart present by number of instances: 5,809 pairs have one instance, 1,615 two, 267 three, and 198 four or more. Because mAP is averaged over the categories present in each group, we compare instance recognition across groups with F1. The F1 of the SAM3-based models~\cite{carion2025sam,meta_sam31,li2025sam3i} rises with the number of instances, e.g., from 27.9\% with one instance to 52.9\% with four or more for SAM3~\cite{carion2025sam}, and SAM3-FT~\cite{carion2025sam} follows the same trend, from 54.2\% to 67.8\%. The four instruction-following models without confidence scores instead score lower with four or more instances than with one, e.g., 2.2\% versus 11.0\% F1 for Sa2VA~\cite{sa2va} and 2.9\% versus 10.1\% for GLaMM~\cite{rasheed2024glamm}.

Table~\ref{tab:supp_instance_results}(b) instead groups the 165 subpart categories with at least 20 released semantic masks by how often they have multiple instances per semantic mask: never (36 categories), in fewer than half of their semantic masks (82), or in at least half (47). The F1 of SAM3~\cite{carion2025sam} rises from 19.4\% on categories that never repeat to 36.0\% on categories that repeat frequently, and the F1 of SAM3-FT~\cite{carion2025sam} from 48.4\% to 60.6\%. Both groupings contain different categories, which also differ in instance size, so these differences in F1 do not show that repetition itself makes instances easier to recognize. The instruction-following models other than Qwen3-VL$\rightarrow$SAM3~\cite{bai2025qwen3vltechnicalreport,carion2025sam} all score highest on categories with occasional repeats, e.g., 13.3\% F1 for InstructSAM~\cite{yuan2026instructsam}, against 10.9\% with no repeats and 5.7\% with frequent repeats.

Table~\ref{tab:supp_instance_analysis}(a) analyzes the 2,080 pairs with multiple instances, which have 2.54 instances per pair on average. SAM3~\cite{carion2025sam} finds the subparts in only 23.0\% of these pairs, and fine-tuning raises this share to 47.9\%. On the pairs found by both models, instance recall is 84.1\% before and 85.0\% after fine-tuning, so the gain comes mainly from locating more subparts; recall on each model's own found pairs is similarly close (83.1\% for SAM3~\cite{carion2025sam} and 82.7\% for SAM3-FT~\cite{carion2025sam}). The two models return 1.62 and 1.76 masks per pair, fewer masks than instances in 62.7\% and 52.7\% of the pairs, and their masks rarely cover at least half of two or more instances (merged: 3.6\% and 2.7\%). The instruction-following models other than Qwen3-VL$\rightarrow$SAM3~\cite{bai2025qwen3vltechnicalreport,carion2025sam} find the subparts in at most 8.8\% of the pairs, and Sa2VA~\cite{sa2va}, GLaMM~\cite{rasheed2024glamm}, and LISA~\cite{lai2024lisa} return fewer masks than instances in all of them. For the SAM3-based models~\cite{carion2025sam,meta_sam31,li2025sam3i}, these measures point to locating subparts as the main difficulty, in line with Section~4.1 of the main paper.

Table~\ref{tab:supp_instance_analysis}(b) splits the training-fraction results of SAM3~\cite{carion2025sam} by number of instances. F1 on pairs with multiple instances stays above F1 on pairs with one instance at every fraction, e.g., 55.0\% versus 47.6\% with 5\% of the images, and both groups gain most within the first 5\% (from 37.8\% and 27.9\% zero-shot). On these pairs with the subpart present, gIoU rises above its zero-shot value at every fraction, to 38.6\% with one instance and 42.2\% with multiple instances (from 17.8\% and 22.7\%), whereas gIoU on all pairs falls (Table~\ref{tab:supp_training_fraction_sam3}). The drop in gIoU after fine-tuning therefore comes from the pairs in which the subpart is absent, for which SAM3-FT~\cite{carion2025sam} returns more masks.

\section{Object decomposition}\label{sec:supp_object_decomposition}
We give the models and metrics of Section~4.2 of the main paper, results with gIoU at every level, and the per-category, size, and training-data results of PartGLEE~\cite{li2024partglee} after fine-tuning.

\begin{table}[tbp]
  \caption{Object decomposition models and SAM3~\cite{carion2025sam}: whether training used PartImageNet~\cite{he2022partimagenet} (PIN), category names per forward pass, and score threshold $\tau$ at the object / part / subpart level.}\label{tab:supp_models_object_decomposition}
  \centering
  \begingroup
  \scriptsize
  \setlength{\tabcolsep}{2pt}
  \renewcommand{\arraystretch}{1.10}
  \begin{tabular*}{\columnwidth}{@{\extracolsep{\fill}}lclc@{}}
    \toprule
    Method & PIN & Names per pass & $\tau$ \\
    \midrule
    VLPart~\cite{sun2023going} & \cmark & All names of a level & 0.6 / 0.7 / 0.5 \\
    \quad w/o PartImageNet~\cite{sun2023going} & \xmark & All names of a level & 0.4 / 0.3 / 0.5 \\
    PartGLEE~\cite{li2024partglee} & \cmark & Parent names, then child names & 0.3 / 0.3 / 0.3 \\
    LangHOPS~\cite{miao2025langhops} & \cmark & Parent names, then child names & 0.4 / 0.3 / 0.3 \\
    SAM3~\cite{carion2025sam} & --- & One name & 0.4 / 0.4 / 0.4 \\
    \midrule
    PartGLEE-FT~\cite{li2024partglee} & \cmark & Parent names, then child names & 0.4 / 0.3 / 0.3 \\
    SAM3-FT~\cite{carion2025sam} & --- & One name & 0.6 / 0.6 / 0.6 \\
    \bottomrule
  \end{tabular*}
  \endgroup
\end{table}
 
\paragraph{Models.}
Table~\ref{tab:supp_models_object_decomposition} lists the models. PartGLEE~\cite{li2024partglee} and LangHOPS~\cite{miao2025langhops} receive the object name and the subpart names for Object$\rightarrow$Subpart, and the part names and the subpart names for Part$\rightarrow$Subpart. VLPart~\cite{sun2023going} receives all names of a level in one forward pass, PartGLEE~\cite{li2024partglee} and LangHOPS~\cite{miao2025langhops} receive the parent names and then the child names, and SAM3~\cite{carion2025sam} receives one name per pass. Score thresholds range from 0.3 to 0.7: PartGLEE~\cite{li2024partglee} uses 0.3 at every level, whereas VLPart~\cite{sun2023going} uses 0.6, 0.7, and 0.5 at the object, part, and subpart levels.

\begin{table*}[tp]
  \caption{Object decomposition models prompted with PartImageNet~\cite{he2022partimagenet} category names (as in the main paper) and with common nouns, on all 920 test images and on the 318 test images outside PartImageNet training. Cells: mAP / F1 (\%).}\label{tab:supp_overlap_partimagenet}
  \centering
  \begingroup
  \footnotesize
  \setlength{\tabcolsep}{3pt}
  \renewcommand{\arraystretch}{1.10}
  \begin{tabular*}{\textwidth}{@{\extracolsep{\fill}}llcccccccc@{}}
    \toprule
     & & \multicolumn{4}{c}{All 920 test images} & \multicolumn{4}{c}{318 test images outside PartImageNet training} \\
    \cmidrule(lr){3-6}\cmidrule(l){7-10}
    Method & Names & Object & Part & O$\rightarrow$S & P$\rightarrow$S & Object & Part & O$\rightarrow$S & P$\rightarrow$S \\
    \midrule
    VLPart~\cite{sun2023going} & PartImageNet & 31.0 / 51.9 & 45.2 / 73.1 & 3.7 / 10.9 & --- & 34.8 / 54.2 & 37.5 / 66.6 & 4.6 / 13.1 & --- \\
     & Common nouns & 32.3 / 54.5 & 43.1 / 62.3 & 3.8 / 11.0 & --- & 35.2 / 56.4 & 35.2 / 57.9 & 4.6 / 13.4 & --- \\
    \quad w/o PartImageNet~\cite{sun2023going} & PartImageNet & 42.8 / 51.4 & 14.1 / 25.8 & 3.3 / 10.1 & --- & 43.6 / 50.3 & 13.8 / 28.9 & 4.2 / 11.9 & --- \\
     & Common nouns & 44.8 / 55.8 & 15.2 / 29.0 & 3.3 / 10.1 & --- & 45.4 / 54.0 & 15.5 / 32.0 & 4.3 / 12.0 & --- \\
    PartGLEE~\cite{li2024partglee} & PartImageNet & 76.5 / 93.4 & 51.1 / 78.2 & 6.7 / 17.8 & 7.0 / 18.3 & 75.2 / 92.1 & 46.1 / 73.4 & 7.6 / 18.1 & 8.2 / 18.4 \\
     & Common nouns & 69.1 / 86.6 & 46.9 / 72.2 & 6.7 / 17.6 & 6.9 / 18.2 & 67.4 / 86.3 & 42.1 / 68.9 & 7.5 / 17.9 & 7.9 / 18.6 \\
    LangHOPS~\cite{miao2025langhops} & PartImageNet & 68.4 / 88.0 & 39.2 / 68.5 & 3.1 / 9.6 & 3.0 / 8.7 & 66.4 / 85.5 & 34.5 / 64.5 & 3.5 / 11.1 & 3.4 / 10.2 \\
     & Common nouns & 68.4 / 88.0 & 40.0 / 66.2 & 3.2 / 9.6 & 3.0 / 8.7 & 66.4 / 85.5 & 35.6 / 62.9 & 3.7 / 11.0 & 3.5 / 10.0 \\
    \midrule
    SAM3~\cite{carion2025sam} & Noun phrases & 64.8 / 75.7 & 28.7 / 50.1 & 9.0 / 29.6 & --- & 65.1 / 67.7 & 26.3 / 50.4 & 10.4 / 30.1 & --- \\
    \bottomrule
  \end{tabular*}
  \endgroup
\end{table*}
 
We prompt the object decomposition models with PartImageNet~\cite{he2022partimagenet} category names (e.g., ``biped''), with which three of the four checkpoints were trained. PartImageNet's training images include 602 of the 920 test images, so Table~\ref{tab:supp_overlap_partimagenet} also reports results on the other 318 test images, and with common nouns as category names; the comparisons of the main paper hold in both cases. On the 318 images, part mAP is lower for every model prompted with PartImageNet names, e.g., 37.5\% versus 45.2\% for VLPart~\cite{sun2023going}, and for SAM3~\cite{carion2025sam} (26.3\% versus 28.7\%), but the ranking of the models by mAP at each level with these names is unchanged. Adding PartImageNet to the training of VLPart~\cite{sun2023going} still raises part mAP on these images from 13.8\% to 37.5\% but subpart mAP only from 4.2\% to 4.6\%, and SAM3~\cite{carion2025sam} keeps the highest subpart mAP (10.4\%, against 7.6\% for PartGLEE~\cite{li2024partglee} with Object$\rightarrow$Subpart). Common nouns lower the object mAP of PartGLEE~\cite{li2024partglee} from 76.5\% to 69.1\% but leave its Object$\rightarrow$Subpart mAP unchanged at 6.7\%.

\begin{table}[b]
  \caption{PartGLEE~\cite{li2024partglee} fine-tuned on fractions of the training images (\%). 0\%: zero-shot; one image subset per fraction.}\label{tab:supp_training_fraction_partglee}
  \centering
  \begingroup
  \footnotesize
  \setlength{\tabcolsep}{2pt}
  \renewcommand{\arraystretch}{1.10}
  \begin{tabular*}{\columnwidth}{@{\extracolsep{\fill}}rrrrrrrrr@{}}
    \toprule
     & & \multicolumn{3}{c}{Subpart} & \multicolumn{2}{c}{Part} & \multicolumn{2}{c}{Object} \\
    \cmidrule(lr){3-5}\cmidrule(lr){6-7}\cmidrule(l){8-9}
    Data (\%) & Images & mAP & F1 & gIoU & mAP & F1 & mAP & F1 \\
    \midrule
    0 & 0 & 6.7 & 17.8 & 51.5 & 51.1 & 78.2 & 76.5 & 93.4 \\
    0.1 & 8 & 6.5 & 23.4 & 54.3 & 45.7 & 73.9 & 73.0 & 90.5 \\
    1 & 78 & 9.2 & 33.4 & 57.2 & 45.8 & 78.1 & 76.1 & 95.9 \\
    5 & 389 & 12.3 & 38.7 & 59.8 & 47.7 & 79.0 & 78.0 & 98.5 \\
    10 & 779 & 13.2 & 40.3 & 60.6 & 49.1 & 80.5 & 79.8 & 98.2 \\
    25 & 1,947 & 14.8 & 43.5 & 61.5 & 52.9 & 82.1 & 81.8 & 98.0 \\
    50 & 3,894 & 14.5 & 44.2 & 61.6 & 53.5 & 81.9 & 81.6 & 97.7 \\
    100 & 7,788 & 15.1 & 44.1 & 61.6 & 53.5 & 82.6 & 81.6 & 97.7 \\
    \bottomrule
  \end{tabular*}
  \endgroup
\end{table}
 
\paragraph{Evaluation metrics.}
We use the metrics of Section~\ref{sec:supp_open_vocab} on 920 image--object pairs, 3,380 image--part pairs, and the 16,247 image--subpart pairs. Part masks are the part instances inherited from PartImageNet~\cite{he2022partimagenet}, and each object mask is the union of its parts; unlike the subparts, they did not go through our verification and correction.

\begin{table*}[tp]
  \caption{Object, part, and subpart results (\%), with gIoU. O/P$\rightarrow$S: Object/Part$\rightarrow$Subpart.}\label{tab:supp_object_decomposition_levels}
  \centering
  \begingroup
  \footnotesize
  \setlength{\tabcolsep}{4pt}
  \renewcommand{\arraystretch}{1.10}
  \begin{tabular*}{\textwidth}{@{\extracolsep{\fill}}lrrrrrrrrr@{}}
    \toprule
     & \multicolumn{3}{c}{Object} & \multicolumn{3}{c}{Part} & \multicolumn{3}{c}{Subpart} \\
    \cmidrule(lr){2-4}\cmidrule(lr){5-7}\cmidrule(l){8-10}
    Method & mAP & F1 & gIoU & mAP & F1 & gIoU & mAP & F1 & gIoU \\
    \midrule
    VLPart~\cite{sun2023going} & 31.0 & 51.9 & 48.9 & 45.2 & 73.1 & 67.6 & 3.7 & 10.9 & 41.9 \\
    \quad w/o PartImageNet~\cite{sun2023going} & 42.8 & 51.4 & 44.0 & 14.1 & 25.8 & 26.6 & 3.3 & 10.1 & 50.4 \\
    PartGLEE~\cite{li2024partglee}, O$\rightarrow$S & \multirow{2}{*}{\textbf{76.5}} & \multirow{2}{*}{\textbf{93.4}} & \multirow{2}{*}{\textbf{84.5}} & \multirow{2}{*}{\textbf{51.1}} & \multirow{2}{*}{\textbf{78.2}} & \multirow{2}{*}{\textbf{71.8}} & 6.7 & 17.8 & 51.5 \\
    PartGLEE~\cite{li2024partglee}, P$\rightarrow$S & & & & & & & 7.0 & 18.3 & 52.0 \\
    LangHOPS~\cite{miao2025langhops}, O$\rightarrow$S & \multirow{2}{*}{68.4} & \multirow{2}{*}{88.0} & \multirow{2}{*}{73.4} & \multirow{2}{*}{39.2} & \multirow{2}{*}{68.5} & \multirow{2}{*}{59.4} & 3.1 & 9.6 & 47.1 \\
    LangHOPS~\cite{miao2025langhops}, P$\rightarrow$S & & & & & & & 3.0 & 8.7 & 48.3 \\
    SAM3~\cite{carion2025sam} & 64.8 & 75.7 & 71.8 & 28.7 & 50.1 & 44.4 & \textbf{9.0} & \textbf{29.6} & \textbf{54.9} \\
    \midrule
    PartGLEE-FT~\cite{li2024partglee}, O$\rightarrow$S & \multirow{2}{*}{\textbf{81.6}} & \multirow{2}{*}{\textbf{97.7}} & \multirow{2}{*}{\textbf{88.4}} & \multirow{2}{*}{\textbf{53.5}} & \multirow{2}{*}{\textbf{82.6}} & \multirow{2}{*}{\textbf{73.7}} & 15.1 & 44.1 & 61.6 \\
    PartGLEE-FT~\cite{li2024partglee}, P$\rightarrow$S & & & & & & & 14.4 & 43.5 & \textbf{61.7} \\
    SAM3-FT~\cite{carion2025sam} & 57.7 & 81.5 & 71.9 & 30.7 & 57.6 & 49.4 & \textbf{18.1} & \textbf{46.7} & 51.5 \\
    \bottomrule
  \end{tabular*}
  \endgroup
\end{table*}
 
\paragraph{Overall results.}
Results with gIoU are in Table~\ref{tab:supp_object_decomposition_levels}. gIoU follows the same pattern as mAP and F1: PartGLEE~\cite{li2024partglee} reaches 84.5\% gIoU on objects and 71.8\% on parts but 51.5\% on all subpart pairs, close to the 51.4\% of a model that never returns a mask and below the 54.9\% of SAM3~\cite{carion2025sam}. Adding PartImageNet to the training of VLPart~\cite{sun2023going} raises its part gIoU from 26.6\% to 67.6\% but lowers its subpart gIoU from 50.4\% to 41.9\%.

\begin{table}[t]
  \caption{Subpart mAP (\%) by instance (a) area and (b) thickness for the object decomposition models. O/P$\rightarrow$S: Object/Part$\rightarrow$Subpart.}
  \label{tab:supp_size_object_decomposition}
  \centering
  \footnotesize
  \setlength{\tabcolsep}{2.5pt}
  \begin{tabular*}{\columnwidth}{@{\extracolsep{\fill}}lrrrrr@{}}
    \toprule
    Area (px) & $<$$8^2$ & $8^2$\textendash{}$16^2$ & $16^2$\textendash{}$32^2$ & $32^2$\textendash{}$64^2$ & $\geq$$64^2$ \\
    \midrule
    Instances & 1,297 & 2,403 & 3,272 & 2,662 & 1,449 \\
    \midrule
    VLPart~\cite{sun2023going} & 0.9 & 1.9 & 3.4 & 6.4 & 8.9 \\
    \quad w/o PartImageNet~\cite{sun2023going} & 0.5 & 1.5 & 3.5 & 5.8 & 6.9 \\
    PartGLEE~\cite{li2024partglee}, O$\rightarrow$S & 1.4 & 3.0 & 6.2 & 10.5 & 13.3 \\
    PartGLEE~\cite{li2024partglee}, P$\rightarrow$S & 1.2 & 3.4 & 6.2 & 10.6 & 13.8 \\
    LangHOPS~\cite{miao2025langhops}, O$\rightarrow$S & 0.8 & 1.2 & 3.1 & 4.4 & 8.1 \\
    LangHOPS~\cite{miao2025langhops}, P$\rightarrow$S & 0.9 & 1.1 & 2.7 & 4.4 & 8.3 \\
    SAM3~\cite{carion2025sam} & 2.3 & 4.6 & 8.6 & 14.0 & 18.8 \\
    \cmidrule{1-6}
    PartGLEE-FT~\cite{li2024partglee}, O$\rightarrow$S & 4.9 & 7.9 & 14.7 & 22.4 & 28.1 \\
    PartGLEE-FT~\cite{li2024partglee}, P$\rightarrow$S & 5.5 & 7.8 & 14.3 & 21.8 & 28.7 \\
    SAM3-FT~\cite{carion2025sam} & 6.8 & 10.3 & 17.1 & 26.3 & 34.1 \\
    \bottomrule
  \end{tabular*}
  \par\vspace{2pt}
  {\footnotesize (a) Subpart size}
  \par\vspace{9pt}
  \begin{tabular*}{\columnwidth}{@{\extracolsep{\fill}}lrrrrr@{}}
    \toprule
    Thickness (px) & $<$8 & 8\textendash{}16 & 16\textendash{}32 & 32\textendash{}64 & $\geq$64 \\
    \midrule
    Instances & 2,045 & 2,888 & 3,018 & 2,040 & 1,092 \\
    \midrule
    VLPart~\cite{sun2023going} & 1.6 & 3.6 & 4.4 & 8.1 & 8.2 \\
    \quad w/o PartImageNet~\cite{sun2023going} & 1.1 & 2.8 & 4.6 & 6.5 & 5.7 \\
    PartGLEE~\cite{li2024partglee}, O$\rightarrow$S & 1.9 & 4.9 & 7.6 & 12.1 & 13.4 \\
    PartGLEE~\cite{li2024partglee}, P$\rightarrow$S & 2.0 & 5.4 & 8.0 & 12.3 & 13.6 \\
    LangHOPS~\cite{miao2025langhops}, O$\rightarrow$S & 0.8 & 2.5 & 3.9 & 5.6 & 7.1 \\
    LangHOPS~\cite{miao2025langhops}, P$\rightarrow$S & 0.8 & 2.5 & 3.7 & 5.5 & 7.0 \\
    SAM3~\cite{carion2025sam} & 2.5 & 7.2 & 11.1 & 17.1 & 17.2 \\
    \cmidrule{1-6}
    PartGLEE-FT~\cite{li2024partglee}, O$\rightarrow$S & 5.6 & 12.0 & 16.6 & 25.8 & 25.9 \\
    PartGLEE-FT~\cite{li2024partglee}, P$\rightarrow$S & 6.0 & 11.9 & 16.6 & 24.8 & 26.1 \\
    SAM3-FT~\cite{carion2025sam} & 7.3 & 14.9 & 20.8 & 29.3 & 32.2 \\
    \bottomrule
  \end{tabular*}
  \par\vspace{2pt}
  {\footnotesize (b) Subpart thickness}
\end{table}
 
\paragraph{Impact of fine-tuning.}
Section~\ref{sec:supp_open_vocab} gives the fine-tuning settings (Table~\ref{tab:supp_finetuning_settings}), and Table~\ref{tab:supp_training_fraction_partglee} the values behind the training-data figure of the main paper. Each fraction uses one image subset, so results can dip between neighboring fractions, e.g., subpart mAP is 14.8\% with 25\% of the images and 14.5\% with 50\%. Subpart F1 rises from 17.8\% zero-shot to 33.4\% with 78 images (1\%) and 43.5\% with 25\%, close to the 44.1\% with all images. Unlike for SAM3~\cite{carion2025sam}, subpart gIoU stays above its zero-shot value of 51.5\% at every fraction and reaches 61.6\% with all images. Object and part mAP first fall with 8 images, to 73.0\% and 45.7\%, and exceed their zero-shot values of 76.5\% and 51.1\% from 5\% and 25\% of the images, respectively.

Table~\ref{tab:supp_size_object_decomposition} gives results by subpart size and thickness: after fine-tuning, the mAP of PartGLEE~\cite{li2024partglee} rises from 4.9\% below $8^2$ pixels to 28.1\% above $64^2$, compared with 1.4\% and 13.3\% before. In relative terms, fine-tuning raises mAP 3.5 times on the smallest subparts but 2.1 times on the largest, and 2.9 times on subparts thinner than 8 pixels (1.9\% to 5.6\%) but 1.9 times on those of at least 64 pixels (13.4\% to 25.9\%), consistent with the main paper's finding that smaller and thinner subparts benefit most. Like SAM3~\cite{carion2025sam}, PartGLEE-FT~\cite{li2024partglee} with Object$\rightarrow$Subpart levels off above 32 pixels of thickness (25.8\% and 25.9\%), whereas SAM3-FT~\cite{carion2025sam} continues to rise, to 32.2\%, and scores above PartGLEE-FT~\cite{li2024partglee} in every size and thickness range. Object$\rightarrow$Subpart and Part$\rightarrow$Subpart give similar results in every range, e.g., 28.1\% and 28.7\% above $64^2$ pixels after fine-tuning.

On subparts, PartGLEE-FT~\cite{li2024partglee} still trails SAM3-FT~\cite{carion2025sam} (15.1\% versus 18.1\% mAP), but the F1 gap between the two models shrinks from 11.8 points before fine-tuning to 2.7 points (Table~\ref{tab:supp_paired_differences}). This comparison is not fully controlled, because PartGLEE-FT~\cite{li2024partglee} also trains on object and part masks. Still, these results support the value of subpart supervision; separating its contribution from that of the architecture would require a controlled comparison. PartGLEE-FT~\cite{li2024partglee} returns a mask for 9.3\% of the pairs in which the subpart is absent, compared with 37.2\% for SAM3-FT~\cite{carion2025sam}, which is why its gIoU improves.

\begin{figure*}[tp]
  \centering
  \includegraphics[width=\textwidth]{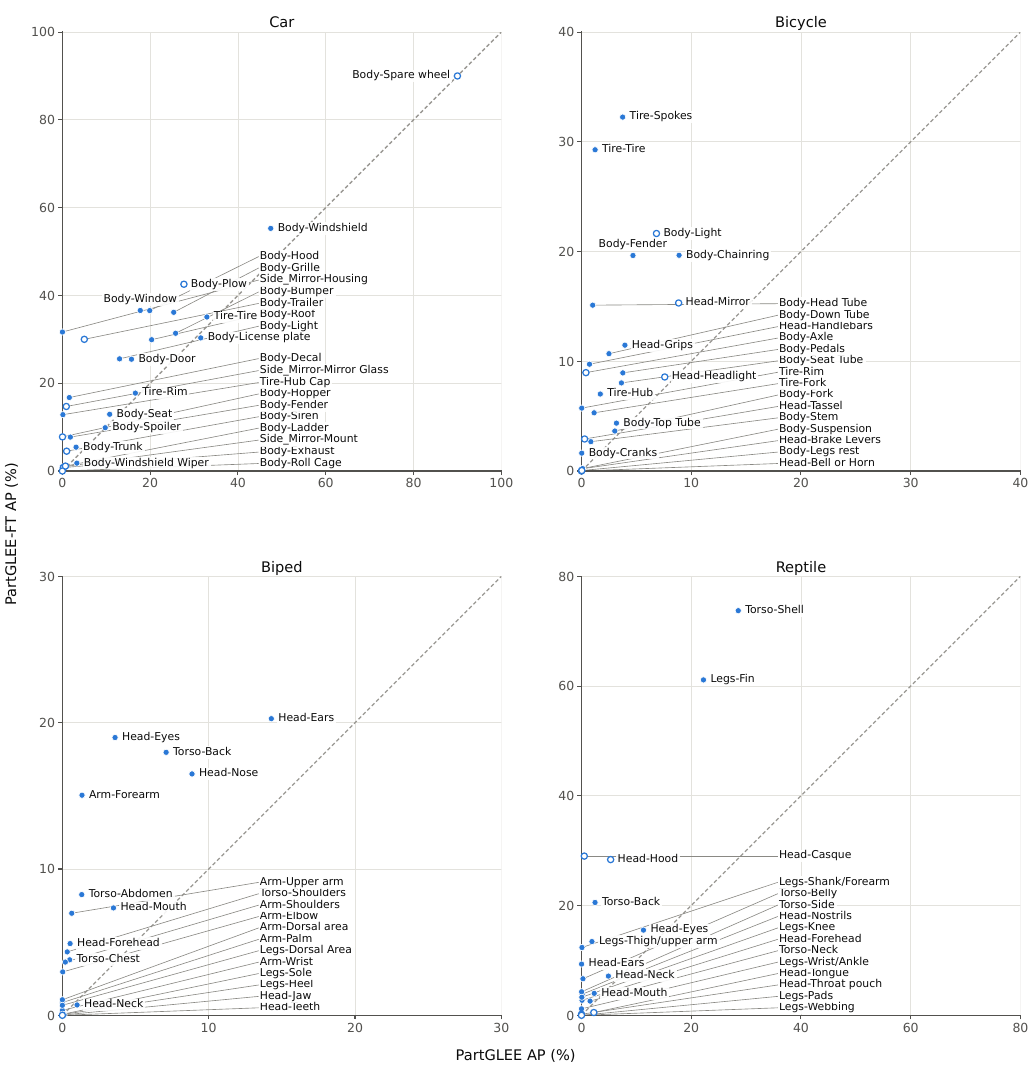}
  \caption{\textbf{Per-category AP of PartGLEE~\cite{li2024partglee} before and after fine-tuning}, for Car, Bicycle, Biped, and Reptile. Points above the diagonal improve; hollow points have fewer than 10 test instances.}\label{fig:supp_per_category_partglee_a}
\end{figure*}
\begin{figure*}[tp]
  \centering
  \includegraphics[width=\textwidth]{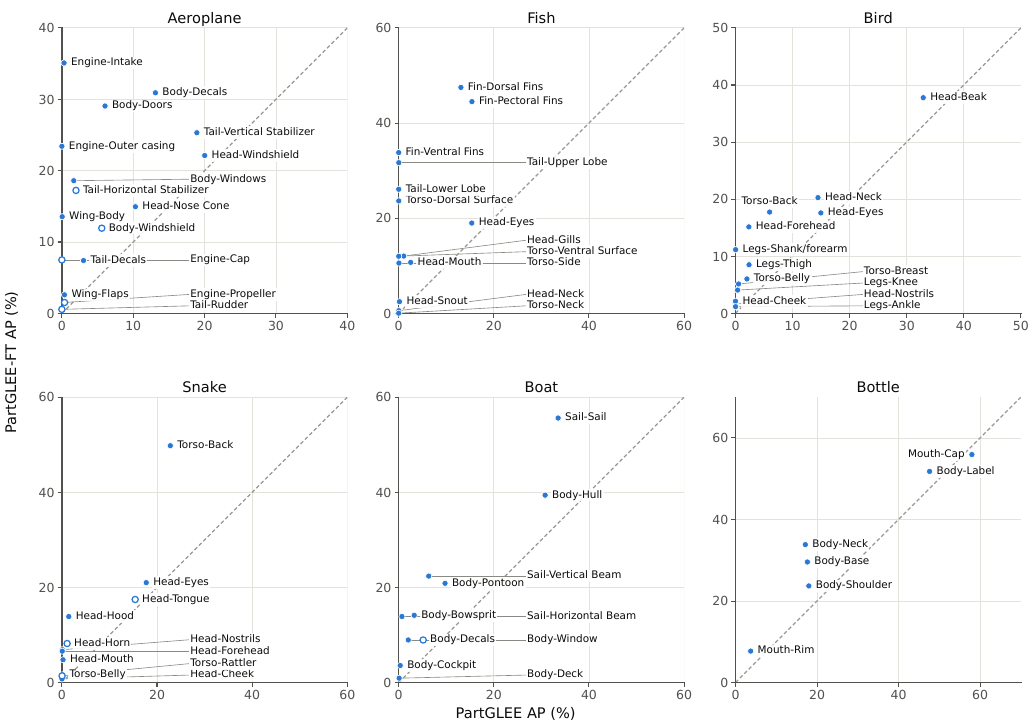}
  \caption{\textbf{Per-category AP of PartGLEE~\cite{li2024partglee} before and after fine-tuning} (continued), for Aeroplane, Fish, Bird, Snake, Boat, and Bottle.}\label{fig:supp_per_category_partglee_b}
\end{figure*}

Figures~\ref{fig:supp_per_category_partglee_a} and~\ref{fig:supp_per_category_partglee_b} show the per-category AP of PartGLEE~\cite{li2024partglee} before and after fine-tuning, and Table~\ref{tab:supp_category_reference} lists the values. Fine-tuning raises AP in 157 of the 171 subpart categories with test instances, with a median gain of 5.3 points. Among the categories with at least 10 test instances, the largest gains are for Reptile-Torso-Shell ($+$45.2 points) and Reptile-Legs-Fin ($+$38.9), and no category loses more than 2.1 points.

\section{Interactive segmentation}\label{sec:supp_interactive}
We give the models of Section~4.3 of the main paper, their inference times, results at every level, the reference values cited in the main paper, and the fully-automated variants.

\begin{table}[tbp]
  \caption{Interactive segmentation models: prompts tested, and the output kept for a point prompt at the object / part / subpart level, selected on the validation split.}\label{tab:supp_models_interactive}
  \centering
  \begingroup
  \scriptsize
  \setlength{\tabcolsep}{2pt}
  \renewcommand{\arraystretch}{1.10}
  \begin{tabular*}{\columnwidth}{@{\extracolsep{\fill}}lll@{}}
    \toprule
    Method & Prompts & Output kept (object / part / subpart) \\
    \midrule
    SAM3~\cite{carion2025sam} & Centroid, box & 3rd smallest / 1st / smallest \\
    SAM2.1-L~\cite{ravi2024sam} & Centroid, box & 3rd smallest / 1st / 1st \\
    SAM2.1-S~\cite{ravi2024sam} & Centroid, box & 3rd smallest / 1st / smallest \\
    SAM-H~\cite{kirillov2023segment} & Centroid, box & 3rd / 1st / 1st \\
    HQ-SAM-H~\cite{ke2023segment} & Centroid, box & Single output \\
    Semantic-SAM-L~\cite{li2023semantic} & Centroid & 5th smallest / 2nd / 2nd \\
    UnSAMv2+~\cite{yu2025unsamv2} & Centroid & 10th smallest / 3rd smallest / 2nd \\
    \bottomrule
  \end{tabular*}
  \endgroup
\end{table}
 
\paragraph{Models.}
Table~\ref{tab:supp_models_interactive} lists the models, their prompts, and the output we keep when a model returns several masks for a point. The released checkpoint of Semantic-SAM~\cite{li2023semantic} does not accept box prompts, and UnSAMv2+~\cite{yu2025unsamv2} takes a point with a granularity value, so we test both with points only. A point prompt is the centroid of the instance mask, and a box prompt is its bounding box.

\begin{table*}[tp]
  \caption{Inference time of interactive segmentation on one NVIDIA A100 (40\,GB) for the 920 test images, with all object, part, and subpart prompts of each image. s/image: seconds per test image. Box: the ground-truth box, except for GPT-6 Astra$\rightarrow$SAM3~\cite{openai2026gpt6astra,carion2025sam}, whose boxes come from the predictions of GPT-6 Astra~\cite{openai2026gpt6astra}. $^\ast$Estimated from the time measured on one V100 (32\,GB) and reported in the main paper, scaled by 0.71, the ratio of the times per query of SAM3~\cite{carion2025sam} with noun-phrase prompts on the two GPUs (A100: subpart queries; V100: queries at all levels), an approximation. $^\diamond$Queried only on subparts present in the image. $^\dagger$API time plus SAM3 measured on the A100.}\label{tab:supp_interactive_runtime}
  \centering
  \begingroup
  \footnotesize
  \setlength{\tabcolsep}{2pt}
  \renewcommand{\arraystretch}{1.10}
  \begin{tabular*}{\textwidth}{@{\extracolsep{\fill}}lrrrr@{}}
    \toprule
     & \multicolumn{2}{c}{Centroid} & \multicolumn{2}{c}{Box} \\
    \cmidrule(lr){2-3}\cmidrule(l){4-5}
    Method & s/image $\downarrow$ & Hours $\downarrow$ & s/image $\downarrow$ & Hours $\downarrow$ \\
    \midrule
    \multicolumn{5}{@{}l}{\textcolor{black!65}{\emph{Estimated$^\ast$}}} \\
    SAM3~\cite{carion2025sam} & 0.95 & 0.24 & 0.53 & 0.14 \\
    SAM2.1-L~\cite{ravi2024sam} & 0.45 & 0.11 & 0.34 & 0.09 \\
    SAM2.1-S~\cite{ravi2024sam} & 0.35 & 0.09 & 0.18 & 0.05 \\
    SAM-H~\cite{kirillov2023segment} & 1.27 & 0.33 & 1.09 & 0.28 \\
    HQ-SAM-H~\cite{ke2023segment} & 1.34 & 0.34 & 0.80 & 0.21 \\
    Semantic-SAM-L~\cite{li2023semantic} & 0.47 & 0.12 & --- & --- \\
    UnSAMv2+~\cite{yu2025unsamv2} & 0.77 & 0.20 & --- & --- \\
    \midrule
    \multicolumn{5}{@{}l}{\textcolor{black!65}{\emph{Measured}}} \\
    GPT-6 Astra$^\diamond$$\rightarrow$SAM3$^\dagger$~\cite{openai2026gpt6astra,carion2025sam} & --- & --- & 255.2 & 65.2 \\
    \bottomrule
  \end{tabular*}
  \endgroup
\end{table*}
 
\paragraph{Evaluation metrics.}
We use the metrics of Section~\ref{sec:supp_open_vocab} on the 7,889 image--subpart pairs in which the subpart is present, with one prompt and one predicted mask per instance. Table~\ref{tab:supp_interactive_runtime} gives inference times on one A100 GPU, which we estimate from the V100 timings in Table~5 of the main paper; they range from 0.18 seconds per test image for SAM2.1-S~\cite{ravi2024sam} with boxes to 1.34 seconds for HQ-SAM-H~\cite{ke2023segment} with points.

\begin{table*}[tp]
  \caption{Interactive segmentation (\%) at the object, part, and subpart levels with one prompt per instance.}\label{tab:supp_interactive_levels}
  \centering
  \begingroup
  \footnotesize
  \setlength{\tabcolsep}{2pt}
  \renewcommand{\arraystretch}{1.10}
  \begin{tabular*}{\textwidth}{@{\extracolsep{\fill}}llrrrrrrrrr@{}}
    \toprule
     & & \multicolumn{3}{c}{Object} & \multicolumn{3}{c}{Part} & \multicolumn{3}{c}{Subpart} \\
    \cmidrule(lr){3-5}\cmidrule(lr){6-8}\cmidrule(l){9-11}
    Method & Cue & mAP & F1 & gIoU & mAP & F1 & gIoU & mAP & F1 & gIoU \\
    \midrule
    \multirow{2}{*}{SAM3~\cite{carion2025sam}} & Centroid & \textbf{64.5} & \textbf{88.5} & \textbf{80.3} & 18.4 & 58.6 & 48.2 & 9.2 & 29.7 & 31.1 \\
     & GT box & \textbf{81.9} & \textbf{99.0} & \textbf{90.0} & \textbf{59.6} & \textbf{94.9} & \textbf{79.3} & \textbf{38.7} & \textbf{84.2} & \textbf{65.9} \\
    \multirow{2}{*}{SAM2.1-L~\cite{ravi2024sam}} & Centroid & 59.5 & 82.7 & 76.3 & \textbf{21.5} & \textbf{60.9} & \textbf{49.4} & \textbf{11.1} & \textbf{30.7} & \textbf{32.5} \\
     & GT box & 79.5 & 98.5 & 89.1 & 57.9 & 93.5 & 78.4 & 35.2 & 80.9 & 63.6 \\
    \multirow{2}{*}{SAM2.1-S~\cite{ravi2024sam}} & Centroid & 54.3 & 81.5 & 73.2 & 17.4 & 55.6 & 46.2 & 10.0 & 29.9 & 31.7 \\
     & GT box & 77.6 & 98.6 & 88.1 & 57.5 & 93.7 & 78.3 & 36.4 & 81.5 & 63.9 \\
    \multirow{2}{*}{SAM-H~\cite{kirillov2023segment}} & Centroid & 46.3 & 72.6 & 67.8 & 17.2 & 51.9 & 44.4 & 10.9 & 28.6 & 29.0 \\
     & GT box & 76.9 & 97.3 & 87.7 & 50.9 & 89.5 & 74.5 & 29.4 & 74.0 & 58.8 \\
    \multirow{2}{*}{HQ-SAM-H~\cite{ke2023segment}} & Centroid & 31.0 & 62.1 & 57.9 & 15.0 & 47.3 & 42.3 & 8.7 & 24.7 & 23.1 \\
     & GT box & 79.1 & 98.2 & 88.8 & 53.1 & 90.2 & 75.9 & 29.6 & 73.4 & 58.8 \\
    Semantic-SAM-L~\cite{li2023semantic} & Centroid & 49.3 & 83.8 & 73.9 & 17.0 & 50.5 & 42.1 & 10.1 & 26.8 & 26.9 \\
    UnSAMv2+~\cite{yu2025unsamv2} & Centroid & 36.9 & 80.3 & 69.4 & 8.0 & 38.5 & 38.4 & 4.5 & 24.9 & 31.6 \\
    \bottomrule
  \end{tabular*}
  \endgroup
\end{table*}
 \begin{table*}[tp]
  \begin{minipage}[t]{\columnwidth}
  \caption{Reference values for interactive subpart segmentation with SAM3~\cite{carion2025sam} (\%).}\label{tab:supp_interactive_references}
  \centering
  \begingroup
  \footnotesize
  \setlength{\tabcolsep}{2pt}
  \renewcommand{\arraystretch}{1.10}
  \begin{tabular*}{\columnwidth}{@{\extracolsep{\fill}}lrr@{}}
    \toprule
    Setting & F1 & gIoU \\
    \midrule
    \multicolumn{3}{@{}l}{\textcolor{black!65}{\emph{Centroid}}} \\
    SAM3~\cite{carion2025sam}, candidate selected on validation & 29.7 & 31.1 \\
    SAM3~\cite{carion2025sam}, oracle choice among three candidates & 33.9 & 34.6 \\
    \multicolumn{3}{@{}l}{\textcolor{black!65}{\emph{Ground-truth box}}} \\
    Box used directly as the mask & 71.0 & 56.8 \\
    SAM3~\cite{carion2025sam} & 84.2 & 65.9 \\
    \midrule
    Centroid prompts with no candidate of mask IoU $\geq 0.5$ & \multicolumn{2}{r}{66.1} \\
    \bottomrule
  \end{tabular*}
  \endgroup

   \end{minipage}\hfill
  \begin{minipage}[t]{\columnwidth}
  \caption{Fully-automated variants (\%): each model's own subpart predictions, and SAM3~\cite{carion2025sam} prompted with boxes derived from them, on the 7,889 test image--subpart pairs in which the subpart is present. $^\diamond$Queried only on subparts present in the image.}\label{tab:supp_automated_boxes}
  \centering
  \begingroup
  \footnotesize
  \setlength{\tabcolsep}{2pt}
  \renewcommand{\arraystretch}{1.10}
  \begin{tabular*}{\columnwidth}{@{\extracolsep{\fill}}lrrrrrr@{}}
    \toprule
     & \multicolumn{3}{c}{Own predictions} & \multicolumn{3}{c}{Boxes$\rightarrow$SAM3~\cite{carion2025sam}} \\
    \cmidrule(lr){2-4}\cmidrule(l){5-7}
    Box source & mAP & F1 & gIoU & mAP & F1 & gIoU \\
    \midrule
    GPT-6 Astra$^\diamond$~\cite{openai2026gpt6astra} & 12.8 & 32.1 & 37.0 & 15.5 & 34.3 & 38.2 \\
    SAM3-FT~\cite{carion2025sam} & 25.1 & 56.9 & 39.6 & 20.7 & 50.1 & 35.9 \\
    PartGLEE-FT~\cite{li2024partglee} & 18.5 & 46.6 & 30.8 & 16.4 & 42.3 & 28.9 \\
    \midrule
    Ground-truth boxes & --- & --- & --- & 38.7 & 84.2 & 65.9 \\
    \bottomrule
  \end{tabular*}
  \endgroup

   \end{minipage}
\end{table*}

\paragraph{Overall results.}
Results at the object, part, and subpart levels are in Table~\ref{tab:supp_interactive_levels}. A point suffices for objects but not for subparts: with a point, SAM3~\cite{carion2025sam} reaches 88.5\% F1 on objects but no model exceeds 30.7\% on subparts, whereas a box raises subpart F1 to between 73.4\% and 84.2\%. Table~\ref{tab:supp_interactive_references} gives the reference values that the main paper cites for SAM3: an oracle choice among its three candidate masks raises F1 only to 33.9\%, and treating each ground-truth box as the mask already reaches 71.0\% F1.

\begin{figure*}[tp]
  \centering
  \includegraphics[width=\textwidth]{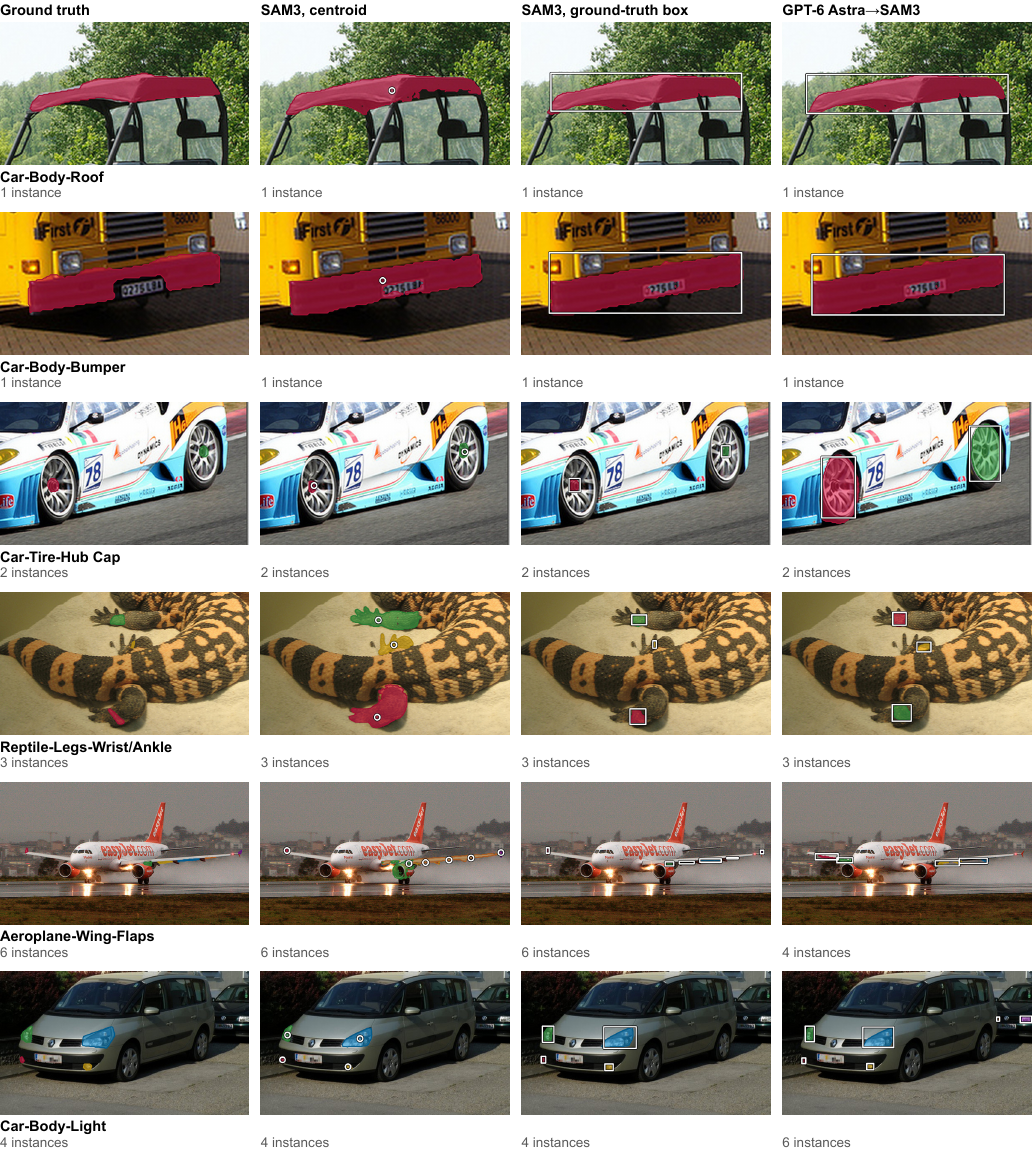}
  \caption{\textbf{Predictions of SAM3~\cite{carion2025sam} for point and box prompts}, with the prompts drawn on each panel.}\label{fig:supp_examples_predictions_prompts}
\end{figure*}

Figure~\ref{fig:supp_examples_predictions_prompts} shows SAM3~\cite{carion2025sam} with point and box prompts on six other pairs, sampled in the same way. Each point or box gives one mask, so SAM3 returns as many masks as there are instances, whereas boxes from GPT-6 Astra~\cite{openai2026gpt6astra} miss two of the six flaps of the aeroplane wing and add two lights to the car.

\paragraph{Fully-automated variants.}
Results are in Table~\ref{tab:supp_automated_boxes}. For each model, we take the bounding box of every predicted instance and prompt SAM3~\cite{carion2025sam} with it. Boxes from GPT-6 Astra~\cite{openai2026gpt6astra} improve on its own masks by 2.2 F1 points, whereas boxes from SAM3-FT~\cite{carion2025sam} and PartGLEE-FT~\cite{li2024partglee} lower F1 by 6.8 and 4.3 points relative to their own masks (Table~\ref{tab:supp_paired_differences}).

\section{Segmentation-free instance recognition}\label{sec:supp_counting}
We give the models and prompts of Section~4.4 of the main paper and point and count accuracy on pairs in which the subpart is present, absent, and on all pairs.

\begin{table*}[tbp]
  \caption{Models and prompts for segmentation-free instance recognition, chosen on the validation split. [subparts], [part], and [object] are category names. Decoding is greedy, with at most 64 points; Qwen3.5-9B~\cite{qwen2026qwen35} runs without thinking. $^\ast$Followed by an instruction to answer with a JSON list of points, one inside each instance, or an empty list.}\label{tab:supp_models_counting}
  \centering
  \begingroup
  \footnotesize
  \setlength{\tabcolsep}{4pt}
  \renewcommand{\arraystretch}{1.10}
  \begin{tabularx}{\textwidth}{@{}l >{\raggedright\arraybackslash}X >{\raggedright\arraybackslash}X@{}}
    \toprule
    Method & Pointing prompt & Counting prompt \\
    \midrule
    MolmoPoint-8B~\cite{clark2026molmopoint} & ``How many [subparts] does this [object]'s [part] have? Point to each one.'' & ``How many [subparts] does this [object]'s [part] have? Answer with a number.'' \\
    Molmo2-8B~\cite{clark2026molmo2} & ``How many [subparts] does this [object]'s [part] have? Point to each one.'' & ``How many [subparts] does this [object]'s [part] have? Answer with a number.'' \\
    Qwen3.5-9B~\cite{qwen2026qwen35} & ``How many [subparts] does this [object]'s [part] have? Point to each one.''$^\ast$ & ``Count the [subparts] on the [object]'s [part]. Reply with only the number.'' \\
    Qwen3-VL-8B~\cite{bai2025qwen3vltechnicalreport} & ``Point to all the [subparts] on the [part] of the [object].''$^\ast$ & ``Count the [subparts] on the [object]'s [part]. Reply with only the number.'' \\
    SAM3~\cite{carion2025sam} & Noun phrase, $\tau=0.4$; one point per predicted mask & --- \\
    \bottomrule
  \end{tabularx}
  \endgroup

 \vspace{10pt}
  \caption{Point and count accuracy (\%) on the 7,889 test image--subpart pairs in which the subpart is present, the 8,358 in which it is absent, and all 16,247 pairs. Off-mode: the 1,530 pairs with the subpart present whose number of instances differs from the category's most common training count.}\label{tab:supp_counting_pointing_results}
  \centering
  \begingroup
  \footnotesize
  \setlength{\tabcolsep}{2pt}
  \renewcommand{\arraystretch}{1.10}
  \begin{tabular*}{\textwidth}{@{\extracolsep{\fill}}lrrrrrrr@{}}
    \toprule
    Method & \multicolumn{3}{c}{Point accuracy $\uparrow$} & \multicolumn{4}{c}{Count accuracy $\uparrow$} \\
    \cmidrule(lr){2-4}\cmidrule(lr){5-8}
     & Present & Absent & All & Present & Absent & All & Off-mode \\
    \midrule
    MolmoPoint-8B~\cite{clark2026molmopoint} & 32.0 & 37.8 & 35.0 & 53.8 & 36.1 & 44.7 & 40.7 \\
    Molmo2-8B~\cite{clark2026molmo2} & 30.2 & 41.3 & 35.9 & 51.6 & 45.4 & 48.4 & 39.6 \\
    Qwen3.5-9B~\cite{qwen2026qwen35} & 24.0 & 21.9 & 22.9 & 55.7 & 58.3 & 57.0 & 39.5 \\
    Qwen3-VL-8B~\cite{bai2025qwen3vltechnicalreport} & 6.6 & 97.6 & 53.4 & 59.7 & 46.2 & 52.8 & 42.6 \\
    SAM3~\cite{carion2025sam} & 17.8 & 88.7 & 54.2 & --- & --- & --- & --- \\
    \midrule
    No points / count of zero & 0.0 & 100.0 & 51.4 & 0.0 & 100.0 & 51.4 & 0.0 \\
    Most common training count & --- & --- & --- & 80.6 & 0.0 & 39.1 & 0.0 \\
    \quad with oracle presence & --- & --- & --- & 80.6 & 100.0 & 90.6 & 0.0 \\
    \bottomrule
  \end{tabular*}
  \endgroup

 \end{table*}

\paragraph{Models.}
Table~\ref{tab:supp_models_counting} lists the models and their prompts. For SAM3~\cite{carion2025sam}, we take one point inside each predicted instance mask.

\paragraph{Evaluation metrics.}
We match predicted points to instances one-to-one, and a point is correct when it lies inside its instance mask. \emph{Point accuracy} is the share of image--subpart pairs with exactly one correct point in every instance and no other point. \emph{Count accuracy} is the share of pairs for which the count that the model states equals the number of instances. For a pair in which the subpart is absent, the correct output is no point and a count of zero.

\paragraph{Overall results.}
Results on the pairs in which the subpart is present, absent, and on all pairs are in Table~\ref{tab:supp_counting_pointing_results}, together with the baseline that predicts each category's most common training count. MolmoPoint-8B~\cite{clark2026molmopoint} has the highest point accuracy on pairs with the subpart present (32.0\%) and Qwen3-VL-8B~\cite{bai2025qwen3vltechnicalreport} the highest count accuracy (59.7\%), yet no model reaches the 80.6\% of the baseline. On the 1,530 pairs whose count differs from the most common training count, count accuracy falls to between 39.5\% and 42.6\%. Qwen3.5-9B~\cite{qwen2026qwen35} returns no parseable list of points for 16.8\% of the pairs, which we score as no point.

\begin{figure*}[tbp]
  \centering
  \includegraphics[width=\textwidth]{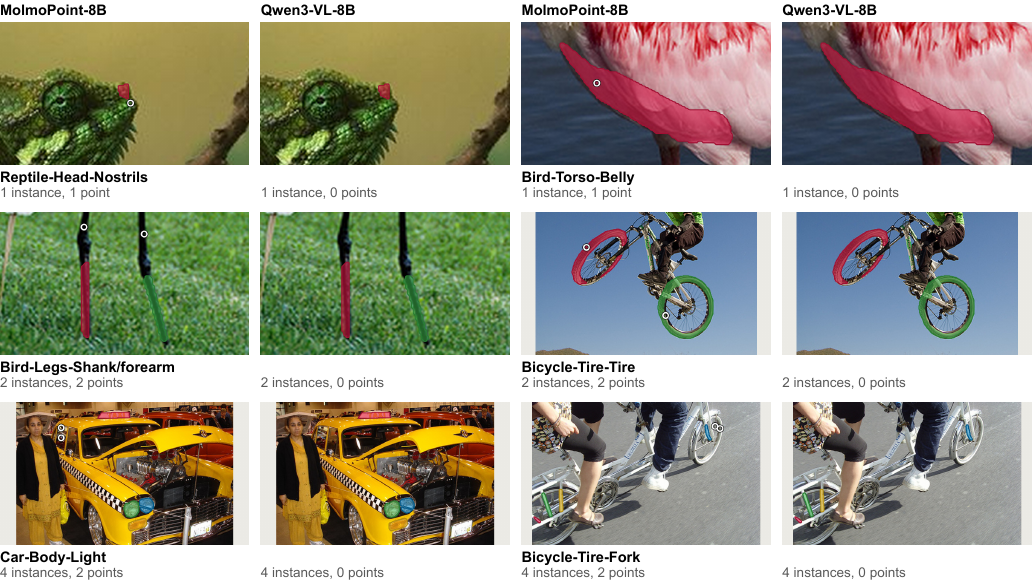}
  \caption{\textbf{Points of MolmoPoint-8B~\cite{clark2026molmopoint} and Qwen3-VL-8B~\cite{bai2025qwen3vltechnicalreport} over the ground-truth instances.}}\label{fig:supp_examples_pointing}
\end{figure*}

Figure~\ref{fig:supp_examples_pointing} shows the points of MolmoPoint-8B~\cite{clark2026molmopoint} and Qwen3-VL-8B~\cite{bai2025qwen3vltechnicalreport} on six further pairs, sampled in the same way. MolmoPoint-8B returns as many points as instances for the pairs with one or two instances but only two points for the pairs with four, and Qwen3-VL-8B returns no point.

\onecolumn
\section{Per-category statistics and results}\label{sec:supp_reference}
Table~\ref{tab:supp_category_reference} lists, for each of the 171 subpart categories, the annotation statistics of Section~\ref{sec:supp_dataset_analysis} and the subpart AP of SAM3~\cite{carion2025sam} and PartGLEE~\cite{li2024partglee} before and after fine-tuning (Sections~\ref{sec:supp_open_vocab} and~\ref{sec:supp_object_decomposition}). Bicycle-Body-Parental Control Handle and Reptile-Torso-Dorsal fin have no test instances.

\begingroup
\scriptsize
\setlength{\tabcolsep}{4.6pt}
\renewcommand{\arraystretch}{0.96}
\setlength{\LTpre}{8pt}
\setlength{\LTcapwidth}{\textwidth}
\begin{longtable}{@{}lrrrrrrrrrrrrr@{}}
  \caption{\textbf{Per-category statistics and results.} Annotation statistics over all splits, and test-split subpart AP (\%) of the zero-shot (ZS) and fine-tuned (FT) models; object rows give totals, and means for AP. $^\dagger$Kept as one candidate in Stage~1.}\label{tab:supp_category_reference} \\
  \toprule
    & Semantic & & \multicolumn{3}{c}{Instances per semantic mask} & Median area & \multicolumn{3}{c}{Instances per split} & \multicolumn{2}{c}{SAM3~\cite{carion2025sam}} & \multicolumn{2}{c}{PartGLEE~\cite{li2024partglee}} \\
    \cmidrule(lr){4-6}\cmidrule(lr){8-10}\cmidrule(lr){11-12}\cmidrule(l){13-14}
    Subpart category & masks & Instances & Mean & Max & $>$1 (\%) & (pixels) & Train & Val & Test & ZS & FT & ZS & FT \\
      \midrule
  \endfirsthead
  \caption[]{\textbf{Per-category statistics and results} (continued).} \\
  \toprule
    & Semantic & & \multicolumn{3}{c}{Instances per semantic mask} & Median area & \multicolumn{3}{c}{Instances per split} & \multicolumn{2}{c}{SAM3~\cite{carion2025sam}} & \multicolumn{2}{c}{PartGLEE~\cite{li2024partglee}} \\
    \cmidrule(lr){4-6}\cmidrule(lr){8-10}\cmidrule(lr){11-12}\cmidrule(l){13-14}
    Subpart category & masks & Instances & Mean & Max & $>$1 (\%) & (pixels) & Train & Val & Test & ZS & FT & ZS & FT \\
      \midrule
  \endhead
  \bottomrule
  \endfoot
  \bottomrule
  \endlastfoot
    \multicolumn{14}{@{}l}{\textcolor{black!65}{\emph{Aeroplane}}} \\*
    Aeroplane-Body-Decals & 207 & 445 & 2.15 & 15 & 59.9 & 386 & 378 & 17 & 50 & 7.8 & 37.2 & 13.1 & 30.9 \\
    Aeroplane-Body-Doors & 114 & 265 & 2.32 & 6 & 71.9 & 198 & 230 & 7 & 28 & 19.1 & 27.7 & 6.0 & 29.1 \\
    Aeroplane-Body-Windows & 85 & 168 & 1.98 & 14 & 45.9 & 335 & 130 & 9 & 29 & 5.0 & 26.7 & 1.7 & 18.6 \\
    Aeroplane-Body-Windshield & 48 & 60 & 1.25 & 5 & 10.4 & 693 & 49 & 4 & 7 & 13.1 & 29.8 & 5.6 & 11.9 \\
    \addlinespace[1.5pt]
    Aeroplane-Engine-Cap\smash{$^\dagger$} & 58 & 98 & 1.69 & 4 & 50.0 & 77 & 90 & 0 & 8 & 0.0 & 7.5 & 0.0 & 7.5 \\
    Aeroplane-Engine-Intake & 111 & 221 & 1.99 & 4 & 69.4 & 258 & 191 & 13 & 17 & 0.0 & 43.4 & 0.3 & 35.1 \\
    Aeroplane-Engine-Outer casing & 196 & 333 & 1.70 & 4 & 50.5 & 628 & 272 & 18 & 43 & 6.6 & 37.1 & 0.0 & 23.4 \\
    Aeroplane-Engine-Propeller & 38 & 104 & 2.74 & 6 & 71.1 & 310 & 97 & 2 & 5 & 0.9 & 1.1 & 0.4 & 1.5 \\
    \addlinespace[1.5pt]
    Aeroplane-Head-Nose Cone\smash{$^\dagger$} & 265 & 265 & 1.00 & 1 & 0.0 & 473 & 228 & 11 & 26 & 11.9 & 17.8 & 10.3 & 14.9 \\
    Aeroplane-Head-Windshield & 212 & 239 & 1.13 & 8 & 5.7 & 246 & 203 & 15 & 21 & 5.8 & 24.0 & 20.0 & 22.1 \\
    \addlinespace[1.5pt]
    Aeroplane-Tail-Decals & 131 & 196 & 1.50 & 5 & 30.5 & 383 & 142 & 11 & 43 & 3.9 & 29.2 & 3.0 & 7.4 \\
    Aeroplane-Tail-Horizontal Stabilizer & 47 & 69 & 1.47 & 2 & 46.8 & 386 & 57 & 6 & 6 & 6.9 & 5.7 & 2.0 & 17.2 \\
    Aeroplane-Tail-Rudder\smash{$^\dagger$} & 35 & 35 & 1.00 & 1 & 0.0 & 778 & 27 & 3 & 5 & 0.3 & 6.1 & 0.0 & 0.6 \\
    Aeroplane-Tail-Vertical Stabilizer & 232 & 250 & 1.08 & 2 & 7.8 & 1,334 & 213 & 12 & 25 & 15.3 & 26.2 & 18.9 & 25.3 \\
    \addlinespace[1.5pt]
    Aeroplane-Wing-Body & 227 & 528 & 2.33 & 8 & 76.2 & 1,362 & 454 & 17 & 57 & 0.1 & 27.5 & 0.0 & 13.5 \\
    Aeroplane-Wing-Flaps & 125 & 373 & 2.98 & 10 & 84.8 & 321 & 298 & 4 & 71 & 1.3 & 4.4 & 0.4 & 2.6 \\
    \addlinespace[1.5pt]
    \emph{Aeroplane (16 categories)} & 2,131 & 3,649 & 1.71 & 15 & 40.0 & 438 & 3,059 & 149 & 441 & 6.1 & 22.0 & 5.1 & 16.4 \\
    \midrule
    \multicolumn{14}{@{}l}{\textcolor{black!65}{\emph{Bicycle}}} \\*
    Bicycle-Body-Axle & 113 & 116 & 1.03 & 2 & 2.7 & 774 & 101 & 6 & 9 & 3.2 & 23.3 & 0.4 & 9.0 \\
    Bicycle-Body-Chainring\smash{$^\dagger$} & 233 & 364 & 1.56 & 5 & 37.3 & 372 & 344 & 9 & 11 & 5.5 & 11.9 & 8.9 & 19.7 \\
    Bicycle-Body-Cranks & 270 & 575 & 2.13 & 5 & 70.7 & 99 & 499 & 28 & 48 & 0.3 & 7.3 & 0.0 & 1.6 \\
    Bicycle-Body-Down Tube & 362 & 590 & 1.63 & 5 & 42.8 & 514 & 506 & 33 & 51 & 7.9 & 16.1 & 2.5 & 10.7 \\
    Bicycle-Body-Fender & 175 & 252 & 1.44 & 3 & 40.6 & 895 & 218 & 8 & 26 & 30.7 & 29.3 & 4.7 & 19.6 \\
    Bicycle-Body-Fork & 324 & 331 & 1.02 & 2 & 2.2 & 904 & 279 & 17 & 35 & 1.7 & 17.2 & 3.0 & 3.6 \\
    Bicycle-Body-Head Tube\smash{$^\dagger$} & 363 & 364 & 1.00 & 2 & 0.3 & 226 & 312 & 19 & 33 & 1.3 & 21.4 & 1.0 & 15.1 \\
    Bicycle-Body-Legs rest & 42 & 47 & 1.12 & 2 & 11.9 & 969 & 41 & 3 & 3 & 0.1 & 7.0 & 0.0 & 0.0 \\
    Bicycle-Body-Light & 40 & 86 & 2.15 & 6 & 60.0 & 210 & 76 & 1 & 9 & 27.7 & 13.1 & 6.8 & 21.6 \\
    Bicycle-Body-Parental Control Handle\smash{$^\dagger$} & 8 & 8 & 1.00 & 1 & 0.0 & 2,485 & 8 & 0 & 0 & --- & --- & --- & --- \\
    Bicycle-Body-Pedals & 276 & 498 & 1.80 & 5 & 59.1 & 140 & 431 & 19 & 48 & 14.5 & 19.2 & 3.8 & 8.9 \\
    Bicycle-Body-Seat Tube & 414 & 537 & 1.30 & 3 & 29.0 & 301 & 462 & 22 & 53 & 4.1 & 15.3 & 3.6 & 8.0 \\
    Bicycle-Body-Stem\smash{$^\dagger$} & 221 & 221 & 1.00 & 1 & 0.0 & 101 & 184 & 12 & 25 & 0.2 & 5.9 & 0.9 & 2.7 \\
    Bicycle-Body-Suspension & 109 & 139 & 1.28 & 2 & 27.5 & 363 & 120 & 5 & 14 & 2.1 & 0.6 & 0.1 & 0.2 \\
    Bicycle-Body-Top Tube\smash{$^\dagger$} & 316 & 332 & 1.05 & 3 & 4.7 & 569 & 289 & 11 & 32 & 1.1 & 9.8 & 3.2 & 4.4 \\
    \addlinespace[1.5pt]
    Bicycle-Head-Bell or Horn & 37 & 40 & 1.08 & 3 & 5.4 & 164 & 38 & 1 & 1 & 0.0 & 0.1 & 0.0 & 0.0 \\
    Bicycle-Head-Brake Levers & 214 & 348 & 1.63 & 5 & 57.5 & 128 & 312 & 10 & 26 & 0.4 & 0.3 & 0.0 & 0.2 \\
    Bicycle-Head-Grips & 336 & 746 & 2.22 & 6 & 84.2 & 173 & 658 & 30 & 58 & 17.4 & 19.3 & 4.0 & 11.5 \\
    Bicycle-Head-Handlebars & 415 & 591 & 1.42 & 4 & 36.9 & 341 & 508 & 23 & 60 & 2.4 & 14.5 & 0.7 & 9.7 \\
    Bicycle-Head-Headlight & 45 & 61 & 1.36 & 5 & 13.3 & 333 & 54 & 1 & 6 & 7.2 & 15.3 & 7.6 & 8.6 \\
    Bicycle-Head-Mirror & 35 & 60 & 1.71 & 3 & 62.9 & 685 & 51 & 2 & 7 & 21.2 & 11.9 & 8.9 & 15.3 \\
    Bicycle-Head-Tassel\smash{$^\dagger$} & 13 & 20 & 1.54 & 2 & 53.8 & 900 & 16 & 1 & 3 & 20.0 & 9.2 & 0.3 & 2.9 \\
    \addlinespace[1.5pt]
    Bicycle-Tire-Fork & 393 & 436 & 1.11 & 4 & 9.4 & 545 & 370 & 22 & 44 & 0.4 & 8.8 & 1.2 & 5.3 \\
    Bicycle-Tire-Hub & 447 & 761 & 1.70 & 4 & 60.4 & 140 & 651 & 34 & 76 & 4.3 & 9.3 & 1.7 & 7.0 \\
    Bicycle-Tire-Rim & 493 & 921 & 1.87 & 8 & 71.0 & 752 & 783 & 44 & 94 & 0.7 & 19.0 & 0.0 & 5.7 \\
    Bicycle-Tire-Spokes & 517 & 935 & 1.81 & 3 & 67.9 & 2,253 & 811 & 39 & 85 & 2.1 & 46.9 & 3.8 & 32.3 \\
    Bicycle-Tire-Tire & 574 & 1,127 & 1.96 & 5 & 73.5 & 1,467 & 966 & 50 & 111 & 1.6 & 32.8 & 1.2 & 29.3 \\
    \addlinespace[1.5pt]
    \emph{Bicycle (27 categories)} & 6,785 & 10,506 & 1.55 & 8 & 42.7 & 414 & 9,088 & 450 & 968 & 6.9 & 14.8 & 2.6 & 9.7 \\
    \midrule
    \multicolumn{14}{@{}l}{\textcolor{black!65}{\emph{Biped}}} \\*
    Biped-Arm-Dorsal area & 743 & 1,045 & 1.41 & 2 & 40.6 & 305 & 885 & 46 & 114 & 0.0 & 3.6 & 0.0 & 1.1 \\
    Biped-Arm-Elbow & 823 & 1,238 & 1.50 & 3 & 50.3 & 476 & 1,053 & 59 & 126 & 0.6 & 3.1 & 0.0 & 3.0 \\
    Biped-Arm-Forearm & 998 & 1,624 & 1.63 & 3 & 62.6 & 1,379 & 1,385 & 72 & 167 & 5.1 & 22.4 & 1.3 & 15.0 \\
    Biped-Arm-Palm & 125 & 152 & 1.22 & 2 & 21.6 & 224 & 130 & 5 & 17 & 3.4 & 1.6 & 0.0 & 0.9 \\
    Biped-Arm-Shoulders & 579 & 861 & 1.49 & 2 & 48.7 & 1,112 & 740 & 46 & 75 & 1.2 & 6.9 & 0.2 & 3.6 \\
    Biped-Arm-Upper arm & 885 & 1,425 & 1.61 & 3 & 60.7 & 1,418 & 1,221 & 72 & 132 & 2.2 & 9.7 & 0.6 & 7.0 \\
    Biped-Arm-Wrist & 815 & 1,247 & 1.53 & 4 & 51.8 & 206 & 1,052 & 53 & 142 & 0.0 & 1.8 & 0.0 & 0.3 \\
    \addlinespace[1.5pt]
    Biped-Head-Ears & 822 & 1,127 & 1.37 & 2 & 37.1 & 238 & 950 & 59 & 118 & 17.1 & 23.2 & 14.3 & 20.3 \\
    Biped-Head-Eyes & 1,127 & 2,099 & 1.86 & 4 & 85.9 & 82 & 1,787 & 106 & 206 & 16.5 & 20.9 & 3.6 & 19.0 \\
    Biped-Head-Forehead & 1,132 & 1,133 & 1.00 & 2 & 0.1 & 499 & 966 & 58 & 109 & 1.7 & 7.9 & 0.5 & 4.9 \\
    Biped-Head-Jaw\smash{$^\dagger$} & 1,043 & 1,043 & 1.00 & 1 & 0.0 & 388 & 886 & 52 & 105 & 0.1 & 0.3 & 0.1 & 0.0 \\
    Biped-Head-Mouth & 1,016 & 1,017 & 1.00 & 2 & 0.1 & 197 & 874 & 53 & 90 & 6.4 & 13.7 & 3.5 & 7.3 \\
    Biped-Head-Neck & 820 & 835 & 1.02 & 3 & 1.6 & 704 & 712 & 41 & 82 & 0.4 & 2.0 & 1.0 & 0.7 \\
    Biped-Head-Nose\smash{$^\dagger$} & 1,085 & 1,085 & 1.00 & 1 & 0.0 & 165 & 927 & 53 & 105 & 10.0 & 22.9 & 8.9 & 16.5 \\
    Biped-Head-Teeth & 6 & 6 & 1.00 & 1 & 0.0 & 94 & 2 & 1 & 3 & 0.1 & 0.0 & 0.0 & 0.0 \\
    \addlinespace[1.5pt]
    Biped-Legs-Dorsal Area & 488 & 670 & 1.37 & 2 & 37.3 & 564 & 563 & 30 & 77 & 0.0 & 2.9 & 0.0 & 0.7 \\
    Biped-Legs-Heel & 250 & 315 & 1.26 & 2 & 26.0 & 354 & 270 & 10 & 35 & 0.0 & 0.6 & 0.0 & 0.1 \\
    Biped-Legs-Sole & 128 & 156 & 1.22 & 4 & 19.5 & 237 & 140 & 4 & 12 & 0.0 & 0.1 & 0.0 & 0.1 \\
    \addlinespace[1.5pt]
    Biped-Torso-Abdomen\smash{$^\dagger$} & 761 & 761 & 1.00 & 1 & 0.0 & 2,066 & 642 & 35 & 84 & 5.5 & 11.2 & 1.3 & 8.2 \\
    Biped-Torso-Back\smash{$^\dagger$} & 822 & 822 & 1.00 & 1 & 0.0 & 3,891 & 699 & 43 & 80 & 7.3 & 16.4 & 7.1 & 18.0 \\
    Biped-Torso-Chest\smash{$^\dagger$} & 842 & 844 & 1.00 & 2 & 0.2 & 1,969 & 725 & 37 & 82 & 3.2 & 7.5 & 0.5 & 3.8 \\
    Biped-Torso-Shoulders & 712 & 978 & 1.37 & 3 & 36.7 & 1,504 & 837 & 48 & 93 & 0.8 & 4.3 & 0.3 & 4.3 \\
    \addlinespace[1.5pt]
    \emph{Biped (22 categories)} & 16,022 & 20,483 & 1.28 & 4 & 27.7 & 480 & 17,446 & 983 & 2,054 & 3.7 & 8.3 & 2.0 & 6.1 \\
        \midrule
    \multicolumn{14}{@{}l}{\textcolor{black!65}{\emph{Bird}}} \\*
    Bird-Head-Beak\smash{$^\dagger$} & 977 & 979 & 1.00 & 2 & 0.2 & 475 & 837 & 49 & 93 & 35.9 & 41.6 & 32.9 & 37.8 \\
    Bird-Head-Cheek & 920 & 974 & 1.06 & 2 & 5.9 & 193 & 834 & 48 & 92 & 0.3 & 3.6 & 0.0 & 2.1 \\
    Bird-Head-Eyes & 1,063 & 1,139 & 1.07 & 6 & 6.3 & 62 & 965 & 55 & 119 & 17.9 & 20.8 & 15.0 & 17.6 \\
    Bird-Head-Forehead\smash{$^\dagger$} & 1,071 & 1,073 & 1.00 & 2 & 0.2 & 329 & 909 & 55 & 109 & 8.1 & 16.6 & 2.3 & 15.1 \\
    Bird-Head-Neck\smash{$^\dagger$} & 1,105 & 1,105 & 1.00 & 1 & 0.0 & 1,321 & 944 & 54 & 107 & 14.3 & 22.8 & 14.4 & 20.3 \\
    Bird-Head-Nostrils\smash{$^\dagger$} & 599 & 629 & 1.05 & 2 & 5.0 & 28 & 530 & 33 & 66 & 2.7 & 6.3 & 0.0 & 1.6 \\
    \addlinespace[1.5pt]
    Bird-Legs-Ankle & 314 & 517 & 1.65 & 3 & 64.0 & 48 & 445 & 31 & 41 & 0.0 & 3.5 & 0.0 & 1.2 \\
    Bird-Legs-Knee & 344 & 550 & 1.60 & 2 & 59.9 & 93 & 476 & 22 & 52 & 3.5 & 4.5 & 0.4 & 4.1 \\
    Bird-Legs-Shank/forearm & 466 & 824 & 1.77 & 2 & 76.8 & 213 & 715 & 46 & 63 & 0.1 & 15.2 & 0.0 & 11.2 \\
    Bird-Legs-Thigh & 423 & 754 & 1.78 & 4 & 77.1 & 203 & 647 & 46 & 61 & 0.0 & 8.9 & 2.4 & 8.5 \\
    \addlinespace[1.5pt]
    Bird-Torso-Back\smash{$^\dagger$} & 802 & 802 & 1.00 & 1 & 0.0 & 3,597 & 682 & 40 & 80 & 6.1 & 17.0 & 6.0 & 17.7 \\
    Bird-Torso-Belly\smash{$^\dagger$} & 978 & 980 & 1.00 & 2 & 0.2 & 1,583 & 831 & 53 & 96 & 3.5 & 11.7 & 2.0 & 6.0 \\
    Bird-Torso-Breast\smash{$^\dagger$} & 865 & 865 & 1.00 & 1 & 0.0 & 1,543 & 740 & 43 & 82 & 0.6 & 8.6 & 0.5 & 5.1 \\
    \addlinespace[1.5pt]
    \emph{Bird (13 categories)} & 9,927 & 11,191 & 1.13 & 6 & 12.6 & 320 & 9,555 & 575 & 1,061 & 7.2 & 13.9 & 5.8 & 11.4 \\
    \midrule
    \multicolumn{14}{@{}l}{\textcolor{black!65}{\emph{Boat}}} \\*
    Boat-Body-Bowsprit\smash{$^\dagger$} & 220 & 222 & 1.01 & 2 & 0.9 & 414 & 194 & 8 & 20 & 0.0 & 21.7 & 3.3 & 14.1 \\
    Boat-Body-Cockpit\smash{$^\dagger$} & 165 & 165 & 1.00 & 1 & 0.0 & 938 & 138 & 7 & 20 & 1.2 & 4.5 & 0.3 & 3.6 \\
    Boat-Body-Decals & 83 & 106 & 1.28 & 4 & 20.5 & 433 & 97 & 5 & 4 & 0.2 & 3.3 & 5.1 & 9.0 \\
    Boat-Body-Deck\smash{$^\dagger$} & 294 & 303 & 1.03 & 4 & 1.7 & 1,229 & 252 & 14 & 37 & 1.6 & 9.3 & 0.1 & 0.9 \\
    Boat-Body-Hull & 498 & 504 & 1.01 & 3 & 1.0 & 5,420 & 436 & 25 & 43 & 35.4 & 48.2 & 30.8 & 39.4 \\
    Boat-Body-Pontoon & 105 & 224 & 2.13 & 4 & 84.8 & 2,717 & 189 & 13 & 22 & 0.0 & 23.2 & 9.7 & 20.9 \\
    Boat-Body-Window & 143 & 1,007 & 7.04 & 42 & 85.3 & 68 & 884 & 49 & 74 & 5.3 & 6.3 & 2.0 & 9.0 \\
    \addlinespace[1.5pt]
    Boat-Sail-Horizontal Beam & 31 & 60 & 1.94 & 6 & 45.2 & 447 & 49 & 1 & 10 & 20.8 & 29.2 & 0.7 & 13.9 \\
    Boat-Sail-Sail & 384 & 1,167 & 3.04 & 14 & 72.9 & 4,236 & 986 & 47 & 134 & 60.4 & 60.7 & 33.5 & 55.6 \\
    Boat-Sail-Vertical Beam & 310 & 608 & 1.96 & 5 & 76.8 & 1,005 & 516 & 29 & 63 & 11.8 & 22.5 & 6.3 & 22.4 \\
    \addlinespace[1.5pt]
    \emph{Boat (10 categories)} & 2,233 & 4,366 & 1.96 & 42 & 34.6 & 1,087 & 3,741 & 198 & 427 & 13.7 & 22.9 & 9.2 & 18.9 \\
    \midrule
    \multicolumn{14}{@{}l}{\textcolor{black!65}{\emph{Bottle}}} \\*
    Bottle-Body-Base\smash{$^\dagger$} & 316 & 316 & 1.00 & 1 & 0.0 & 2,505 & 269 & 16 & 31 & 9.6 & 20.5 & 17.6 & 29.6 \\
    Bottle-Body-Label & 338 & 402 & 1.19 & 8 & 14.2 & 9,950 & 339 & 15 & 48 & 55.8 & 61.6 & 47.6 & 51.8 \\
    Bottle-Body-Neck\smash{$^\dagger$} & 286 & 286 & 1.00 & 1 & 0.0 & 4,031 & 241 & 17 & 28 & 16.1 & 44.7 & 17.1 & 33.8 \\
    Bottle-Body-Shoulder\smash{$^\dagger$} & 304 & 304 & 1.00 & 1 & 0.0 & 5,725 & 258 & 16 & 30 & 0.0 & 19.3 & 18.0 & 23.7 \\
    \addlinespace[1.5pt]
    Bottle-Mouth-Cap\smash{$^\dagger$} & 226 & 226 & 1.00 & 1 & 0.0 & 2,054 & 189 & 12 & 25 & 54.2 & 56.2 & 58.0 & 55.9 \\
    Bottle-Mouth-Rim & 256 & 256 & 1.00 & 1 & 0.0 & 1,334 & 223 & 14 & 19 & 3.9 & 11.4 & 3.7 & 7.7 \\
    \addlinespace[1.5pt]
    \emph{Bottle (6 categories)} & 1,726 & 1,790 & 1.04 & 8 & 2.8 & 3,857 & 1,519 & 90 & 181 & 23.3 & 35.6 & 27.0 & 33.8 \\
    \midrule
    \multicolumn{14}{@{}l}{\textcolor{black!65}{\emph{Car}}} \\*
    Car-Body-Bumper & 823 & 1,029 & 1.25 & 4 & 23.6 & 2,591 & 885 & 45 & 99 & 30.5 & 33.0 & 25.8 & 31.4 \\
    Car-Body-Decal & 817 & 2,990 & 3.66 & 23 & 74.5 & 457 & 2,544 & 152 & 294 & 9.6 & 27.4 & 1.6 & 16.7 \\
    Car-Body-Door & 409 & 501 & 1.22 & 4 & 20.5 & 4,182 & 424 & 25 & 52 & 8.8 & 29.9 & 15.7 & 25.5 \\
    Car-Body-Exhaust & 89 & 112 & 1.26 & 3 & 23.6 & 507 & 109 & 0 & 3 & 0.0 & 0.0 & 0.2 & 0.8 \\
    Car-Body-Fender & 733 & 1,297 & 1.77 & 5 & 71.4 & 595 & 1,091 & 73 & 133 & 6.9 & 10.0 & 1.8 & 7.7 \\
    Car-Body-Grille\smash{$^\dagger$} & 580 & 707 & 1.22 & 6 & 12.6 & 1,547 & 611 & 31 & 65 & 31.0 & 32.8 & 25.4 & 36.2 \\
    Car-Body-Hood\smash{$^\dagger$} & 710 & 713 & 1.00 & 2 & 0.4 & 3,407 & 608 & 34 & 71 & 33.9 & 41.8 & 19.9 & 36.5 \\
    Car-Body-Hopper\smash{$^\dagger$} & 64 & 64 & 1.00 & 1 & 0.0 & 9,686 & 55 & 3 & 6 & 0.0 & 20.4 & 0.0 & 7.8 \\
    Car-Body-Ladder\smash{$^\dagger$} & 24 & 25 & 1.04 & 2 & 4.2 & 1,385 & 23 & 0 & 2 & 2.9 & 2.2 & 0.7 & 1.1 \\
    Car-Body-License plate & 370 & 372 & 1.01 & 2 & 0.5 & 532 & 323 & 15 & 34 & 37.9 & 35.0 & 31.5 & 30.3 \\
    Car-Body-Light & 924 & 4,246 & 4.60 & 29 & 90.2 & 165 & 3,507 & 236 & 503 & 23.9 & 31.3 & 13.0 & 25.6 \\
    Car-Body-Plow\smash{$^\dagger$} & 54 & 54 & 1.00 & 1 & 0.0 & 7,126 & 45 & 0 & 9 & 14.6 & 30.7 & 27.7 & 42.6 \\
    Car-Body-Roll Cage\smash{$^\dagger$} & 45 & 45 & 1.00 & 1 & 0.0 & 2,578 & 36 & 0 & 9 & 0.0 & 0.0 & 0.0 & 0.0 \\
    Car-Body-Roof\smash{$^\dagger$} & 727 & 729 & 1.00 & 2 & 0.3 & 2,712 & 621 & 35 & 73 & 13.5 & 31.2 & 20.3 & 29.9 \\
    Car-Body-Seat & 196 & 261 & 1.33 & 7 & 25.0 & 1,050 & 236 & 13 & 12 & 7.6 & 14.3 & 10.8 & 12.9 \\
    Car-Body-Siren\smash{$^\dagger$} & 51 & 76 & 1.49 & 4 & 39.2 & 468 & 66 & 3 & 7 & 3.0 & 2.5 & 1.0 & 4.5 \\
    Car-Body-Spare wheel & 23 & 26 & 1.13 & 2 & 13.0 & 1,529 & 22 & 3 & 1 & 90.0 & 90.0 & 90.0 & 90.0 \\
    Car-Body-Spoiler\smash{$^\dagger$} & 61 & 61 & 1.00 & 1 & 0.0 & 1,373 & 51 & 0 & 10 & 30.3 & 8.1 & 9.8 & 9.9 \\
    Car-Body-Trailer & 18 & 18 & 1.00 & 1 & 0.0 & 10,030 & 17 & 0 & 1 & 2.5 & 4.4 & 5.0 & 30.0 \\
    Car-Body-Trunk\smash{$^\dagger$} & 129 & 129 & 1.00 & 1 & 0.0 & 2,901 & 109 & 8 & 12 & 0.2 & 9.0 & 3.1 & 5.4 \\
    Car-Body-Window & 781 & 2,269 & 2.91 & 22 & 71.6 & 1,257 & 1,930 & 91 & 248 & 27.8 & 42.8 & 17.8 & 36.6 \\
    Car-Body-Windshield & 766 & 770 & 1.01 & 2 & 0.5 & 4,355 & 657 & 34 & 79 & 51.0 & 54.2 & 47.5 & 55.3 \\
    Car-Body-Windshield Wiper & 435 & 797 & 1.83 & 3 & 81.6 & 292 & 687 & 32 & 78 & 3.7 & 1.8 & 3.3 & 1.8 \\
    \addlinespace[1.5pt]
    Car-Side\_Mirror-Housing & 474 & 900 & 1.90 & 8 & 65.2 & 285 & 778 & 43 & 79 & 0.0 & 30.0 & 0.0 & 31.7 \\
    Car-Side\_Mirror-Mirror Glass & 56 & 61 & 1.09 & 2 & 8.9 & 193 & 47 & 6 & 8 & 3.7 & 1.4 & 0.9 & 14.7 \\
    Car-Side\_Mirror-Mount & 103 & 130 & 1.26 & 5 & 22.3 & 69 & 106 & 6 & 18 & 0.0 & 2.7 & 0.0 & 0.9 \\
    \addlinespace[1.5pt]
    Car-Tire-Hub Cap & 860 & 1,565 & 1.82 & 4 & 76.6 & 151 & 1,328 & 80 & 157 & 0.7 & 21.4 & 0.1 & 12.8 \\
    Car-Tire-Rim & 436 & 883 & 2.03 & 6 & 84.6 & 682 & 770 & 21 & 92 & 26.0 & 22.3 & 16.6 & 17.7 \\
    Car-Tire-Tire & 762 & 1,712 & 2.25 & 6 & 89.8 & 1,558 & 1,453 & 90 & 169 & 32.7 & 38.9 & 32.9 & 35.1 \\
    \addlinespace[1.5pt]
    \emph{Car (29 categories)} & 11,520 & 22,542 & 1.96 & 29 & 46.7 & 613 & 19,139 & 1,079 & 2,324 & 17.0 & 23.1 & 14.6 & 22.5 \\
        \midrule
    \multicolumn{14}{@{}l}{\textcolor{black!65}{\emph{Fish}}} \\*
    Fish-Fin-Dorsal Fins & 842 & 1,018 & 1.21 & 4 & 20.1 & 760 & 855 & 52 & 111 & 42.1 & 52.0 & 13.1 & 47.5 \\
    Fish-Fin-Pectoral Fins & 582 & 801 & 1.38 & 3 & 37.5 & 1,058 & 665 & 49 & 87 & 28.9 & 51.5 & 15.4 & 44.5 \\
    Fish-Fin-Ventral Fins & 623 & 1,171 & 1.88 & 5 & 63.6 & 410 & 1,026 & 43 & 102 & 12.5 & 36.5 & 0.0 & 33.8 \\
    \addlinespace[1.5pt]
    Fish-Head-Eyes & 1,027 & 1,216 & 1.18 & 3 & 18.2 & 152 & 1,034 & 58 & 124 & 19.7 & 24.8 & 15.4 & 19.0 \\
    Fish-Head-Gills & 585 & 594 & 1.02 & 2 & 1.5 & 937 & 508 & 25 & 61 & 0.4 & 13.6 & 1.1 & 12.0 \\
    Fish-Head-Mouth\smash{$^\dagger$} & 935 & 935 & 1.00 & 1 & 0.0 & 448 & 801 & 42 & 92 & 10.6 & 19.5 & 2.5 & 10.7 \\
    Fish-Head-Neck\smash{$^\dagger$} & 940 & 940 & 1.00 & 1 & 0.0 & 887 & 797 & 47 & 96 & 0.0 & 2.3 & 0.0 & 0.6 \\
    Fish-Head-Snout & 999 & 1,004 & 1.01 & 2 & 0.5 & 457 & 855 & 52 & 97 & 0.2 & 9.3 & 0.2 & 2.5 \\
    \addlinespace[1.5pt]
    Fish-Tail-Lower Lobe & 749 & 751 & 1.00 & 2 & 0.3 & 850 & 639 & 35 & 77 & 0.0 & 35.6 & 0.0 & 26.1 \\
    Fish-Tail-Upper Lobe & 771 & 773 & 1.00 & 2 & 0.3 & 1,098 & 651 & 38 & 84 & 0.0 & 37.8 & 0.0 & 31.7 \\
    \addlinespace[1.5pt]
    Fish-Torso-Dorsal Surface\smash{$^\dagger$} & 1,016 & 1,017 & 1.00 & 2 & 0.1 & 3,604 & 862 & 49 & 106 & 0.0 & 25.0 & 0.0 & 23.6 \\
    Fish-Torso-Neck\smash{$^\dagger$} & 402 & 402 & 1.00 & 1 & 0.0 & 775 & 331 & 24 & 47 & 0.0 & 0.5 & 0.0 & 0.0 \\
    Fish-Torso-Side & 1,025 & 1,056 & 1.03 & 2 & 3.0 & 3,584 & 901 & 47 & 108 & 0.0 & 11.4 & 0.1 & 10.6 \\
    Fish-Torso-Ventral Surface\smash{$^\dagger$} & 975 & 978 & 1.00 & 2 & 0.3 & 2,845 & 837 & 46 & 95 & 0.0 & 14.6 & 0.0 & 12.0 \\
    \addlinespace[1.5pt]
    \emph{Fish (14 categories)} & 11,471 & 12,656 & 1.10 & 5 & 8.9 & 887 & 10,762 & 607 & 1,287 & 8.2 & 23.9 & 3.4 & 19.6 \\
    \midrule
    \multicolumn{14}{@{}l}{\textcolor{black!65}{\emph{Reptile}}} \\*
    Reptile-Head-Casque\smash{$^\dagger$} & 58 & 58 & 1.00 & 1 & 0.0 & 1,373 & 47 & 4 & 7 & 0.0 & 13.2 & 0.5 & 29.0 \\
    Reptile-Head-Ears & 463 & 475 & 1.03 & 2 & 2.6 & 154 & 385 & 30 & 60 & 0.3 & 16.7 & 0.0 & 9.3 \\
    Reptile-Head-Eyes & 984 & 1,390 & 1.41 & 2 & 41.3 & 229 & 1,200 & 75 & 115 & 14.3 & 17.4 & 11.3 & 15.5 \\
    Reptile-Head-Forehead\smash{$^\dagger$} & 1,039 & 1,039 & 1.00 & 1 & 0.0 & 578 & 890 & 45 & 104 & 0.8 & 4.4 & 0.1 & 2.7 \\
    Reptile-Head-Hood\smash{$^\dagger$} & 43 & 43 & 1.00 & 1 & 0.0 & 25,332 & 33 & 2 & 8 & 2.3 & 44.0 & 5.3 & 28.4 \\
    Reptile-Head-Mouth & 910 & 921 & 1.01 & 2 & 1.2 & 691 & 774 & 51 & 96 & 3.5 & 6.3 & 2.3 & 4.0 \\
    Reptile-Head-Neck\smash{$^\dagger$} & 965 & 966 & 1.00 & 2 & 0.1 & 1,677 & 810 & 54 & 102 & 0.5 & 10.5 & 4.9 & 7.2 \\
    Reptile-Head-Nostrils & 759 & 1,011 & 1.33 & 3 & 33.1 & 37 & 861 & 50 & 100 & 0.9 & 4.9 & 0.1 & 3.8 \\
    Reptile-Head-Throat pouch & 66 & 67 & 1.02 & 2 & 1.5 & 1,686 & 60 & 2 & 5 & 0.0 & 0.7 & 0.0 & 0.2 \\
    Reptile-Head-Tongue\smash{$^\dagger$} & 35 & 35 & 1.00 & 1 & 0.0 & 518 & 28 & 1 & 6 & 3.7 & 7.3 & 2.2 & 0.5 \\
    \addlinespace[1.5pt]
    Reptile-Legs-Fin & 126 & 317 & 2.52 & 5 & 85.7 & 1,990 & 285 & 0 & 32 & 52.7 & 46.2 & 22.2 & 61.1 \\
    Reptile-Legs-Knee & 820 & 2,004 & 2.44 & 4 & 83.2 & 226 & 1,736 & 86 & 182 & 0.5 & 4.9 & 0.1 & 3.3 \\
    Reptile-Legs-Pads & 17 & 83 & 4.88 & 12 & 82.4 & 158 & 70 & 4 & 9 & 0.0 & 7.9 & 0.0 & 0.0 \\
    Reptile-Legs-Shank/Forearm & 967 & 2,174 & 2.25 & 5 & 78.2 & 485 & 1,855 & 113 & 206 & 0.1 & 14.9 & 0.1 & 12.4 \\
    Reptile-Legs-Thigh/upper arm & 869 & 2,189 & 2.52 & 5 & 84.5 & 617 & 1,896 & 99 & 194 & 0.8 & 17.4 & 1.9 & 13.4 \\
    Reptile-Legs-Webbing & 62 & 178 & 2.87 & 8 & 82.3 & 81 & 154 & 8 & 16 & 0.0 & 0.0 & 0.0 & 0.0 \\
    Reptile-Legs-Wrist/Ankle & 788 & 1,719 & 2.18 & 5 & 75.9 & 134 & 1,468 & 83 & 168 & 0.0 & 1.4 & 0.0 & 1.2 \\
    \addlinespace[1.5pt]
    Reptile-Torso-Back\smash{$^\dagger$} & 868 & 868 & 1.00 & 1 & 0.0 & 4,861 & 737 & 46 & 85 & 1.2 & 16.8 & 2.5 & 20.6 \\
    Reptile-Torso-Belly\smash{$^\dagger$} & 608 & 608 & 1.00 & 1 & 0.0 & 1,594 & 522 & 36 & 50 & 6.2 & 7.9 & 0.3 & 6.7 \\
    Reptile-Torso-Dorsal fin & 19 & 19 & 1.00 & 1 & 0.0 & 3,334 & 19 & 0 & 0 & --- & --- & --- & --- \\
    Reptile-Torso-Neck\smash{$^\dagger$} & 314 & 314 & 1.00 & 1 & 0.0 & 1,930 & 269 & 13 & 32 & 0.6 & 3.2 & 1.6 & 2.6 \\
    Reptile-Torso-Shell\smash{$^\dagger$} & 280 & 288 & 1.03 & 3 & 2.5 & 25,552 & 245 & 13 & 30 & 64.3 & 75.1 & 28.6 & 73.7 \\
    Reptile-Torso-Side & 836 & 963 & 1.15 & 3 & 15.1 & 2,423 & 815 & 50 & 98 & 0.0 & 6.6 & 0.0 & 4.3 \\
    \addlinespace[1.5pt]
    \emph{Reptile (23 categories)} & 11,896 & 17,729 & 1.49 & 12 & 31.6 & 487 & 15,159 & 865 & 1,705 & 6.9 & 14.9 & 3.8 & 13.6 \\
    \midrule
    \multicolumn{14}{@{}l}{\textcolor{black!65}{\emph{Snake}}} \\*
    Snake-Head-Cheek & 803 & 910 & 1.13 & 2 & 13.3 & 213 & 769 & 49 & 92 & 0.1 & 2.5 & 0.0 & 0.8 \\
    Snake-Head-Eyes & 911 & 1,187 & 1.30 & 3 & 29.9 & 105 & 1,000 & 61 & 126 & 20.2 & 24.9 & 17.7 & 21.0 \\
    Snake-Head-Forehead\smash{$^\dagger$} & 982 & 983 & 1.00 & 2 & 0.1 & 454 & 843 & 49 & 91 & 0.8 & 6.9 & 0.1 & 6.6 \\
    Snake-Head-Hood\smash{$^\dagger$} & 57 & 57 & 1.00 & 1 & 0.0 & 6,165 & 46 & 1 & 10 & 0.0 & 33.5 & 1.4 & 13.9 \\
    Snake-Head-Horn\smash{$^\dagger$} & 49 & 57 & 1.16 & 2 & 16.3 & 435 & 53 & 2 & 2 & 6.4 & 18.8 & 1.1 & 8.2 \\
    Snake-Head-Mouth\smash{$^\dagger$} & 637 & 637 & 1.00 & 1 & 0.0 & 588 & 550 & 29 & 58 & 1.3 & 5.9 & 0.2 & 4.8 \\
    Snake-Head-Nostrils & 555 & 698 & 1.26 & 2 & 25.8 & 43 & 606 & 34 & 58 & 2.7 & 9.5 & 0.1 & 6.9 \\
    Snake-Head-Tongue\smash{$^\dagger$} & 107 & 107 & 1.00 & 1 & 0.0 & 406 & 95 & 3 & 9 & 4.5 & 11.1 & 15.4 & 17.5 \\
    \addlinespace[1.5pt]
    Snake-Torso-Back\smash{$^\dagger$} & 1,171 & 1,172 & 1.00 & 2 & 0.1 & 25,488 & 998 & 60 & 114 & 1.0 & 58.1 & 22.8 & 49.8 \\
    Snake-Torso-Belly\smash{$^\dagger$} & 677 & 677 & 1.00 & 1 & 0.0 & 4,413 & 572 & 35 & 70 & 0.2 & 9.1 & 0.1 & 1.6 \\
    Snake-Torso-Rattler\smash{$^\dagger$} & 71 & 71 & 1.00 & 1 & 0.0 & 1,116 & 63 & 3 & 5 & 0.2 & 12.6 & 0.0 & 1.4 \\
    \addlinespace[1.5pt]
    \emph{Snake (11 categories)} & 6,020 & 6,556 & 1.09 & 3 & 8.8 & 483 & 5,595 & 326 & 635 & 3.4 & 17.5 & 5.4 & 12.0 \\
    \midrule
    \textbf{Total (171 categories)} & \textbf{79,731} & \textbf{111,468} & \textbf{1.40} & \textbf{42} & \textbf{26.3} & \textbf{546} & \textbf{95,063} & \textbf{5,322} & \textbf{11,083} & \textbf{9.0} & \textbf{18.1} & \textbf{6.7} & \textbf{15.1} \\
    \end{longtable}
\endgroup
 \twocolumn
 
\end{document}